\documentclass[preprint,12pt]{elsarticle}

\usepackage[T1]{fontenc}
\usepackage[utf8]{inputenc}
\usepackage{lmodern}
\usepackage{newunicodechar}
\newunicodechar{−}{\ensuremath{-}}
\newunicodechar{×}{\ensuremath{\times}}
\newunicodechar{→}{\ensuremath{\rightarrow}}
\newunicodechar{ρ}{\ensuremath{\rho}}
\newunicodechar{σ}{\ensuremath{\sigma}}
\newunicodechar{≥}{\ensuremath{\geq}}
\newunicodechar{±}{\ensuremath{\pm}}
\usepackage{graphicx,longtable,booktabs,array,calc,amsmath,amssymb}
\usepackage{xurl}
\usepackage[hidelinks]{hyperref}
\usepackage{caption}

\providecommand{\tightlist}{\setlength{\itemsep}{0pt}\setlength{\parskip}{0pt}}
\journal{Results in Engineering}
\begin{document}
\begin{frontmatter}
\title{Hidden evaluation choices in
high-resolution anomaly localization}
\author[uiu]{Tinon Turja Majumder}
\author[butex]{Mohammad Forhad Hossain}
\author[uiu]{Mohammad Nurul Huda\corref{cor1}}
\ead{mnh@cse.uiu.ac.bd}
\cortext[cor1]{Corresponding author}
\affiliation[uiu]{organization={Department of Computer Science and Engineering, United International University}, city={Dhaka}, country={Bangladesh}}
\affiliation[butex]{organization={Department of Dyes and Chemicals Engineering, Faculty of Textile Chemical Engineering, Bangladesh University of Textiles}, city={Dhaka}, country={Bangladesh}}
\begin{abstract}
Fabric inspection cameras record frames
thousands of pixels wide, while anomaly
detectors take inputs of a few hundred
pixels, so every system decides how to
cut frames and what to fit the
detector's memory bank on. We show that
these choices change measured defect
localization by amounts comparable to
the choice of detector, and give cheap
checks that expose them. The main case
is RAW-FABRID, a whole-roll dataset that
releases original frames, masks and crop
positions. Its released crops leave
7.39\% of the marked defect pixels
outside every crop; restoring that
coverage raised pixel average precision
(AP) by 0.022 to 0.032 for three
detectors, on each of seven held-out
rolls. Cutting frames into 256-pixel
tiles lowered the AP of a Wide-ResNet-50
PatchCore-style detector by 0.024 (95\%
interval 0.016 to 0.035), on every roll
and across five bank refits; the loss
concentrated where tile edges crossed
defects and fell to 0.010 with 512-pixel
tiles. On 21 OLP fabric categories,
tiling lowered AP by 0.011 on average,
on 17 of 21 fabrics (interval including
zero). Fitting each pipeline's bank on
its own layout removed a DINOv2
detector's apparent tiling gain of about
0.2 AP, and the remaining difference
changed sign with how the bank was
built. Tiling saved time only for
DINOv2; for Wide-ResNet-50 it took as
long or 10\% longer. On AITEX and
TSFabrics the effect was small or
unstable. We provide a label-only
coverage audit, rules for when to tile,
and a reporting checklist for crop,
tiling and memory-bank choices.
\end{abstract}
\begin{highlights}
\item Crop, tile and bank choices shifted AP
by amounts comparable to detector choice
\item Released RAW-FABRID crops miss 7.39\% of
defect pixels; restoring them raises AP
\item 256-pixel tiling cost WRN-50 0.024 AP on
all 7 rolls; larger tiles cost less
\item With layout-matched banks, which layout
won depended on how the bank was built
\item We give a label-only coverage audit,
tiling rules and a reporting checklist
\end{highlights}
\end{frontmatter}
\hypertarget{introduction}{%
\section{Introduction}\label{introduction}}

Fabric inspection cameras record frames
thousands of pixels wide. Unsupervised
anomaly detectors, which learn only from
defect-free fabric, usually take inputs
of 224 to 512 pixels. Every inspection
system therefore decides how to cut each
frame (score it whole, tile it, or crop
around regions of interest) and, for
memory-bank detectors such as PatchCore
\cite{r1}, what the bank of normal
features is fitted on. Benchmarks
usually report whatever cut a dataset or
earlier protocol used, and rarely state
the layout the bank was fitted on.

\textbf{Our message is that how you cut
frames and fit the bank changes the
measured localization score by amounts
comparable to the choice of detector,
and that each effect can be checked
cheaply.} On RAW-FABRID \cite{r2}, which
releases the original 1792 × 1024 frames
of seven production rolls with their
pixel masks and the positions of the
crops its authors distributed, missing
crop coverage cost 0.022 to 0.032 AP and
256-pixel tiling cost 0.024 AP, against
0.047 AP between our two WRN-50 scorers
(PatchCore-style and shared Gaussian); a
bank fitted on one layout and used on
another created a difference of about
0.2 AP.

We ask four engineering questions. (1)
Do the released crops cover all marked
defects, and what does missing coverage
cost? (2) How much pixel AP is lost when
frames are tiled rather than scored
whole, and is that loss stable when the
bank is refitted? (3) Where does the
loss occur, and how does it change with
tile size? (4) Does the answer change
when each pipeline's bank is fitted on
its own layout?

The tiling question was tested under a
protocol frozen before scoring, on
RAW-FABRID, AITEX \cite{r3}, TSFabrics
\cite{r4} and VisA \cite{r5}; the refit and
tile-size analyses, and an extension to
21 fabric categories of OLP \cite{r6},
under a second protocol registered at
the Open Science Framework (OSF) before
any of its outputs existed. Table 1
lists every analysis with its status,
datasets and memory bank, so that each
result can be read at its proper weight.

The contributions are (1) a label-only
coverage audit with a controlled repair;
(2) a refit-checked estimate of the
tiling cost on whole-roll frames, where
it arises and how it scales, and its
size on 21 further fabrics; (3) evidence
that bank fitting decides the tiled
versus full-frame comparison; and (4)
practical guidance on when to tile,
compute cost, and an 11-item reporting
checklist. We do not claim that tiling
is always worse or that the results
transfer to every fabric (Section 6).

{\footnotesize\begin{longtable}[]{@{}>{\raggedright\arraybackslash}p{\dimexpr(\linewidth-12\tabcolsep)/6\relax}>{\raggedright\arraybackslash}p{\dimexpr(\linewidth-12\tabcolsep)/6\relax}>{\raggedright\arraybackslash}p{\dimexpr(\linewidth-12\tabcolsep)/6\relax}>{\raggedright\arraybackslash}p{\dimexpr(\linewidth-12\tabcolsep)/6\relax}>{\raggedright\arraybackslash}p{\dimexpr(\linewidth-12\tabcolsep)/6\relax}>{\raggedright\arraybackslash}p{\dimexpr(\linewidth-12\tabcolsep)/6\relax}@{}}
\toprule
\begin{minipage}[b]{0.14\columnwidth}\raggedright
Analysis\strut
\end{minipage} &
\begin{minipage}[b]{0.14\columnwidth}\raggedright
Question\strut
\end{minipage} &
\begin{minipage}[b]{0.14\columnwidth}\raggedright
Status\strut
\end{minipage} &
\begin{minipage}[b]{0.14\columnwidth}\raggedright
Datasets\strut
\end{minipage} &
\begin{minipage}[b]{0.14\columnwidth}\raggedright
Memory bank\strut
\end{minipage} &
\begin{minipage}[b]{0.14\columnwidth}\raggedright
Section\strut
\end{minipage}\tabularnewline
\midrule
\endhead
\begin{minipage}[t]{0.14\columnwidth}\raggedright
Label-only audit\strut
\end{minipage} &
\begin{minipage}[t]{0.14\columnwidth}\raggedright
Do windows cover the defects?\strut
\end{minipage} &
\begin{minipage}[t]{0.14\columnwidth}\raggedright
descriptive, labels only\strut
\end{minipage} &
\begin{minipage}[t]{0.14\columnwidth}\raggedright
RAW-FABRID, AITEX\strut
\end{minipage} &
\begin{minipage}[t]{0.14\columnwidth}\raggedright
none\strut
\end{minipage} &
\begin{minipage}[t]{0.14\columnwidth}\raggedright
5.1\strut
\end{minipage}\tabularnewline
\begin{minipage}[t]{0.14\columnwidth}\raggedright
Coverage repair\strut
\end{minipage} &
\begin{minipage}[t]{0.14\columnwidth}\raggedright
What does missing coverage cost?\strut
\end{minipage} &
\begin{minipage}[t]{0.14\columnwidth}\raggedright
protocols 1 to 4, written after some
results\strut
\end{minipage} &
\begin{minipage}[t]{0.14\columnwidth}\raggedright
RAW-FABRID\strut
\end{minipage} &
\begin{minipage}[t]{0.14\columnwidth}\raggedright
one per detector and held-out roll\strut
\end{minipage} &
\begin{minipage}[t]{0.14\columnwidth}\raggedright
5.2\strut
\end{minipage}\tabularnewline
\begin{minipage}[t]{0.14\columnwidth}\raggedright
Protocol 5 (P5)\strut
\end{minipage} &
\begin{minipage}[t]{0.14\columnwidth}\raggedright
Tiled (R2) against full frame (R1)\strut
\end{minipage} &
\begin{minipage}[t]{0.14\columnwidth}\raggedright
frozen decision rule\strut
\end{minipage} &
\begin{minipage}[t]{0.14\columnwidth}\raggedright
RAW-FABRID, AITEX, TSFabrics, VisA\strut
\end{minipage} &
\begin{minipage}[t]{0.14\columnwidth}\raggedright
256-px tile bank shared by both
layouts\strut
\end{minipage} &
\begin{minipage}[t]{0.14\columnwidth}\raggedright
5.3\strut
\end{minipage}\tabularnewline
\begin{minipage}[t]{0.14\columnwidth}\raggedright
Q1, bank refits\strut
\end{minipage} &
\begin{minipage}[t]{0.14\columnwidth}\raggedright
Is P5 stable to refitting?\strut
\end{minipage} &
\begin{minipage}[t]{0.14\columnwidth}\raggedright
pre-registered, reading rule\strut
\end{minipage} &
\begin{minipage}[t]{0.14\columnwidth}\raggedright
RAW-FABRID, AITEX, TSFabrics\strut
\end{minipage} &
\begin{minipage}[t]{0.14\columnwidth}\raggedright
five rebuilt shared tile banks\strut
\end{minipage} &
\begin{minipage}[t]{0.14\columnwidth}\raggedright
5.3\strut
\end{minipage}\tabularnewline
\begin{minipage}[t]{0.14\columnwidth}\raggedright
Q2, bank × layout\strut
\end{minipage} &
\begin{minipage}[t]{0.14\columnwidth}\raggedright
Do bank and layout interact?\strut
\end{minipage} &
\begin{minipage}[t]{0.14\columnwidth}\raggedright
pre-registered exploratory\strut
\end{minipage} &
\begin{minipage}[t]{0.14\columnwidth}\raggedright
AITEX, TSFabrics\strut
\end{minipage} &
\begin{minipage}[t]{0.14\columnwidth}\raggedright
tile and full-frame banks, random
subsample\strut
\end{minipage} &
\begin{minipage}[t]{0.14\columnwidth}\raggedright
6, S8\strut
\end{minipage}\tabularnewline
\begin{minipage}[t]{0.14\columnwidth}\raggedright
Q3, coreset selection\strut
\end{minipage} &
\begin{minipage}[t]{0.14\columnwidth}\raggedright
Does subsampling matter?\strut
\end{minipage} &
\begin{minipage}[t]{0.14\columnwidth}\raggedright
pre-registered exploratory\strut
\end{minipage} &
\begin{minipage}[t]{0.14\columnwidth}\raggedright
RAW-FABRID\strut
\end{minipage} &
\begin{minipage}[t]{0.14\columnwidth}\raggedright
greedy against random\strut
\end{minipage} &
\begin{minipage}[t]{0.14\columnwidth}\raggedright
5.6\strut
\end{minipage}\tabularnewline
\begin{minipage}[t]{0.14\columnwidth}\raggedright
Q4, tile size\strut
\end{minipage} &
\begin{minipage}[t]{0.14\columnwidth}\raggedright
Does tile size matter?\strut
\end{minipage} &
\begin{minipage}[t]{0.14\columnwidth}\raggedright
pre-registered exploratory\strut
\end{minipage} &
\begin{minipage}[t]{0.14\columnwidth}\raggedright
RAW-FABRID, AITEX\strut
\end{minipage} &
\begin{minipage}[t]{0.14\columnwidth}\raggedright
one bank per tile size and one
full-frame bank, greedy\strut
\end{minipage} &
\begin{minipage}[t]{0.14\columnwidth}\raggedright
5.5\strut
\end{minipage}\tabularnewline
\begin{minipage}[t]{0.14\columnwidth}\raggedright
E1, E2\strut
\end{minipage} &
\begin{minipage}[t]{0.14\columnwidth}\raggedright
Does bank context explain DINOv2's
gain?\strut
\end{minipage} &
\begin{minipage}[t]{0.14\columnwidth}\raggedright
exploratory, hashed before scoring\strut
\end{minipage} &
\begin{minipage}[t]{0.14\columnwidth}\raggedright
VisA; RAW-FABRID (E2)\strut
\end{minipage} &
\begin{minipage}[t]{0.14\columnwidth}\raggedright
tile and full-frame banks\strut
\end{minipage} &
\begin{minipage}[t]{0.14\columnwidth}\raggedright
5.6, S4\strut
\end{minipage}\tabularnewline
\begin{minipage}[t]{0.14\columnwidth}\raggedright
Off-the-shelf PatchCore\strut
\end{minipage} &
\begin{minipage}[t]{0.14\columnwidth}\raggedright
Do findings depend on our code?\strut
\end{minipage} &
\begin{minipage}[t]{0.14\columnwidth}\raggedright
descriptive, unregistered\strut
\end{minipage} &
\begin{minipage}[t]{0.14\columnwidth}\raggedright
RAW-FABRID, AITEX, TSFabrics\strut
\end{minipage} &
\begin{minipage}[t]{0.14\columnwidth}\raggedright
library default\strut
\end{minipage} &
\begin{minipage}[t]{0.14\columnwidth}\raggedright
5.7, S7\strut
\end{minipage}\tabularnewline
\begin{minipage}[t]{0.14\columnwidth}\raggedright
OLP extension\strut
\end{minipage} &
\begin{minipage}[t]{0.14\columnwidth}\raggedright
Does the cost appear on other
fabrics?\strut
\end{minipage} &
\begin{minipage}[t]{0.14\columnwidth}\raggedright
pre-registered exploratory\strut
\end{minipage} &
\begin{minipage}[t]{0.14\columnwidth}\raggedright
OLP, 21 fabrics\strut
\end{minipage} &
\begin{minipage}[t]{0.14\columnwidth}\raggedright
shared tile bank per held-out scan\strut
\end{minipage} &
\begin{minipage}[t]{0.14\columnwidth}\raggedright
5.8\strut
\end{minipage}\tabularnewline
\begin{minipage}[t]{0.14\columnwidth}\raggedright
Tile-edge, contrast, strip
analyses\strut
\end{minipage} &
\begin{minipage}[t]{0.14\columnwidth}\raggedright
Where and why is AP lost?\strut
\end{minipage} &
\begin{minipage}[t]{0.14\columnwidth}\raggedright
exploratory, post hoc\strut
\end{minipage} &
\begin{minipage}[t]{0.14\columnwidth}\raggedright
all fabric datasets\strut
\end{minipage} &
\begin{minipage}[t]{0.14\columnwidth}\raggedright
saved outputs only\strut
\end{minipage} &
\begin{minipage}[t]{0.14\columnwidth}\raggedright
5.4, 6\strut
\end{minipage}\tabularnewline
\bottomrule
\end{longtable}}

\emph{Table 1. Every analysis in this
paper. ``Pre-registered exploratory'':
design fixed in the registered protocol
before any output, but no decision rule.
``Exploratory'': designed after the
results it follows were known. Only
Protocol 5 and Q1 carry a pre-stated
rule.}

\hypertarget{related-work}{%
\section{Related
work}\label{related-work}}

\textbf{Fabric inspection.} A widely
reused AITEX \cite{r3} protocol cuts each
4096 × 256 strip into sixteen 256 × 256
patches relabelled from the mask
\cite{r7,r8,r9}. LUSITANOv2 \cite{r10} works on
downsampled production frames and names
tile-boundary effects as open. On
RAW-FABRID, a public repository \cite{r11}
shows that a physical point scores
differently depending on where it falls
within a tile, but does not audit the
released crops.

\textbf{Feature-memory detectors and
benchmarks.} SPADE \cite{r12} scores a
test patch by its nearest neighbours
among pyramid features of normal images,
PaDiM \cite{r13} fits a Gaussian at each
patch position, and PatchCore \cite{r1}
subsamples the memory bank with a
coreset. Standard benchmarks such as
MVTec AD \cite{r14} and VisA \cite{r5} use
images of about 1,000 to 1,500 pixels or
fewer.

\textbf{High-resolution anomaly
detection.} Rolih et al.~\cite{r15}
compare tiled ensembles with single
models on MVTec AD \cite{r14} and VisA,
including overlap and seam handling.
Slicing of large images for inference is
also standard in small-object detection
\cite{r16}. HiAD \cite{r17} reports that
tiling loses global context and
fragments large anomalies. Rolih et
al.~and HiAD both treat tiling as an
accuracy-memory trade-off; we measure
how much of a difference comes from the
cut and the bank.

\textbf{Evaluation practice.} Baitieva
et al.~\cite{r18} show a gap between
academic benchmarks and production data,
Hönel and Nordqvist \cite{r19} report that
methods that work in the laboratory
often fail on low-quality factory
images, and ISP-AD \cite{r20} offers a
dataset from a factory floor. AUPIMO
\cite{r21} scores per-image recall at low
false-positive rates and recommends
grading at native resolution. MVTec AD 2
\cite{r22} grades at restricted
false-positive rates. Chae et
al.~\cite{r23} show that normal references
computed under altered context improve
localization near defects. We add
released-crop coverage, unique-pixel
grading of tiled output, and controlled
changes of bank fitting. Table S1
compares these studies point by point.

\hypertarget{materials}{%
\section{Materials}\label{materials}}

Table 2 lists the datasets. RAW-FABRID
is the main case; AITEX and TSFabrics
are reported in Section 6; OLP is a
pre-registered exploratory extension
(Section 5.8); VisA \cite{r5} and MVTec AD
2 Fabric \cite{r22} appear in the
Supplementary material. Figure 1 shows
the inspection pipeline; Figure S5 draws
one defective image of each dataset at
the same pixel scale.

{\footnotesize\begin{longtable}[]{@{}>{\raggedright\arraybackslash}p{\dimexpr(\linewidth-10\tabcolsep)/5\relax}>{\raggedright\arraybackslash}p{\dimexpr(\linewidth-10\tabcolsep)/5\relax}>{\raggedright\arraybackslash}p{\dimexpr(\linewidth-10\tabcolsep)/5\relax}>{\raggedright\arraybackslash}p{\dimexpr(\linewidth-10\tabcolsep)/5\relax}>{\raggedright\arraybackslash}p{\dimexpr(\linewidth-10\tabcolsep)/5\relax}@{}}
\toprule
\begin{minipage}[b]{0.17\columnwidth}\raggedright
Dataset\strut
\end{minipage} &
\begin{minipage}[b]{0.17\columnwidth}\raggedright
Test data\strut
\end{minipage} &
\begin{minipage}[b]{0.17\columnwidth}\raggedright
Frame size\strut
\end{minipage} &
\begin{minipage}[b]{0.17\columnwidth}\raggedright
Material\strut
\end{minipage} &
\begin{minipage}[b]{0.17\columnwidth}\raggedright
Role here\strut
\end{minipage}\tabularnewline
\midrule
\endhead
\begin{minipage}[t]{0.17\columnwidth}\raggedright
RAW-FABRID v1 \cite{r2}\strut
\end{minipage} &
\begin{minipage}[t]{0.17\columnwidth}\raggedright
255 frames from 7 rolls (202 defective,
53 clean)\strut
\end{minipage} &
\begin{minipage}[t]{0.17\columnwidth}\raggedright
1792 × 1024, grey\strut
\end{minipage} &
\begin{minipage}[t]{0.17\columnwidth}\raggedright
raw plain-weave cotton\strut
\end{minipage} &
\begin{minipage}[t]{0.17\columnwidth}\raggedright
main case; released crops known\strut
\end{minipage}\tabularnewline
\begin{minipage}[t]{0.17\columnwidth}\raggedright
AITEX \cite{r3}\strut
\end{minipage} &
\begin{minipage}[t]{0.17\columnwidth}\raggedright
103 defective and 31 clean strips; 60
clean bank strips\strut
\end{minipage} &
\begin{minipage}[t]{0.17\columnwidth}\raggedright
4096 × 256\strut
\end{minipage} &
\begin{minipage}[t]{0.17\columnwidth}\raggedright
woven, six types\strut
\end{minipage} &
\begin{minipage}[t]{0.17\columnwidth}\raggedright
scope (Section 6)\strut
\end{minipage}\tabularnewline
\begin{minipage}[t]{0.17\columnwidth}\raggedright
TSFabrics \cite{r4}\strut
\end{minipage} &
\begin{minipage}[t]{0.17\columnwidth}\raggedright
7 recording clusters; 2,678 frames,
1,164 defective\strut
\end{minipage} &
\begin{minipage}[t]{0.17\columnwidth}\raggedright
800 × 640, grey\strut
\end{minipage} &
\begin{minipage}[t]{0.17\columnwidth}\raggedright
knitted\strut
\end{minipage} &
\begin{minipage}[t]{0.17\columnwidth}\raggedright
scope (Section 6)\strut
\end{minipage}\tabularnewline
\begin{minipage}[t]{0.17\columnwidth}\raggedright
OLP \cite{r6}\strut
\end{minipage} &
\begin{minipage}[t]{0.17\columnwidth}\raggedright
21 fabric categories, 77 scans; 5,453
front-light images, 455 with
defects\strut
\end{minipage} &
\begin{minipage}[t]{0.17\columnwidth}\raggedright
2448 × 2050, RGB\strut
\end{minipage} &
\begin{minipage}[t]{0.17\columnwidth}\raggedright
fabric, 21 categories\strut
\end{minipage} &
\begin{minipage}[t]{0.17\columnwidth}\raggedright
descriptive extension (Section
5.8)\strut
\end{minipage}\tabularnewline
\begin{minipage}[t]{0.17\columnwidth}\raggedright
VisA \cite{r5}\strut
\end{minipage} &
\begin{minipage}[t]{0.17\columnwidth}\raggedright
12 categories, official split\strut
\end{minipage} &
\begin{minipage}[t]{0.17\columnwidth}\raggedright
about 1000 to 1500 px\strut
\end{minipage} &
\begin{minipage}[t]{0.17\columnwidth}\raggedright
objects, PCBs\strut
\end{minipage} &
\begin{minipage}[t]{0.17\columnwidth}\raggedright
Supplementary\strut
\end{minipage}\tabularnewline
\bottomrule
\end{longtable}}

\emph{Table 2. Datasets. Masks are
binarised at 128 for RAW-FABRID and
AITEX. RAW-FABRID, AITEX, VisA and OLP
files were checked against frozen
SHA-256 manifests; TSFabrics frames
against recorded counts.}

\begin{figure}
\centering
\includegraphics[width=0.95\textwidth,height=0.45\textheight,keepaspectratio]{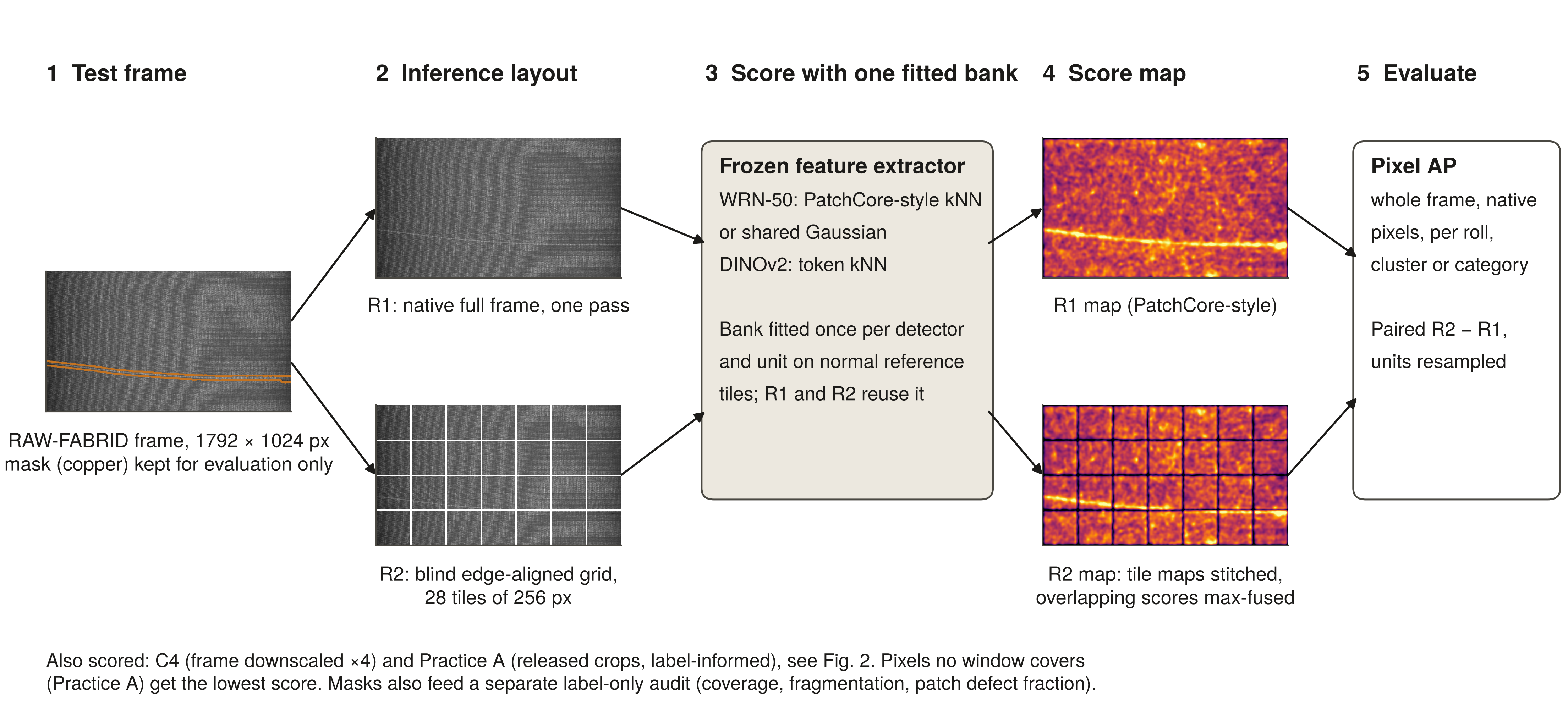}
\caption{The evaluation pipeline on a
RAW-FABRID frame (Rollo7A). (1) Test
frame; the mask is kept for evaluation
only. (2) Inference layout: the native
frame in one pass (R1) or a blind
edge-aligned grid of 28 tiles of 256
pixels (R2). (3) Scoring with a frozen
feature extractor and one bank fitted
per detector and unit; in Protocol 5, R1
and R2 reuse the same bank. (4) Score
maps; tile maps are stitched with one
score per native pixel. (5) Whole-frame
pixel AP per roll, cluster or category,
and the paired R2 − R1 contrast.
PatchCore-style maps from the frozen
Protocol 5 bank.}
\end{figure}

\hypertarget{methods}{%
\section{Methods}\label{methods}}

\hypertarget{registration}{%
\subsection{Registration}\label{registration}}

Protocol 5, which defines the
four-dataset tiling comparison, was
frozen and fingerprinted (SHA-256)
before any of its scores, with the
fingerprints kept in the public
repository. The revision protocol, which
defines Q1 (its one analysis with a
reading rule) and the pre-registered
exploratory analyses Q2 to Q4 and OLP,
was registered on OSF (osf.io/3xhvj) on
1 December 2026, with the registration
recording the protocol's SHA-256, and
frozen with its code on 4 December 2026
before any full run. The frozen file
keeps its pre-freeze header, because
editing it would change the registered
hash; the freeze is recorded by a hash
file and time stamp. The coverage
protocols (1 to 4) were written after
some results of the first author were
known and are confirmatory only relative
to those protocols. Table 1 gives the
status of every analysis.

\hypertarget{detectors}{%
\subsection{Detectors}\label{detectors}}

All detectors use frozen pretrained
features, learn only from defect-free
images, and are our implementations of
published scoring principles.

\begin{itemize}
\tightlist
\item
  \textbf{PatchCore-style (primary).}
  WRN-50 \cite{r24} layers 2 and 3, 3 × 3
  local averaging, 1024 dimensions;
  greedy coreset of 10,240 vectors from
  about 128,000 sampled from normal
  tiles; nearest-neighbour Euclidean
  distance; bilinear upsampling and
  Gaussian smoothing (σ = 4 px).
\item
  \textbf{Shared-Gaussian baseline.} The
  same features scored by Mahalanobis
  distance to one Gaussian.
\item
  \textbf{DINOv2-token kNN.} DINOv2
  ViT-S/14 \cite{r25} last-layer patch
  tokens, cosine distance to the nearest
  of 10,240 normal tokens, following
  AnomalyDINO \cite{r26}.
\item
  \textbf{Off-the-shelf PatchCore
  (descriptive check).} anomalib 2.8.0
  PatchCore \cite{r27} with default
  settings; design hashed before
  scoring.
\end{itemize}

\hypertarget{layouts-and-memory-banks}{%
\subsection{Layouts and memory
banks}\label{layouts-and-memory-banks}}

\begin{itemize}
\tightlist
\item
  \textbf{R1, full frame.} The network
  runs once on the native frame.
\item
  \textbf{R2, tiled.} Each tile of an
  edge-aligned grid is scored
  separately; maps are fused by maximum
  so that each native pixel gets exactly
  one score. RAW-FABRID and AITEX tile
  exactly; TSFabrics, VisA and OLP need
  an overlapping last row or column
  (OLP: 10 × 9 = 90 windows per 2448 ×
  2050 frame, covering about 1.18 times
  the frame area).
\item
  \textbf{Released crops (A).} The 28
  published crop positions per
  RAW-FABRID frame, several moved off
  the grid towards defects.
\item
  \textbf{Gap-fill and controls.} The
  released crops plus every grid tile
  touching an uncovered defect pixel
  (2.05 extra windows per defective
  frame, roll mean). Control N adds as
  many windows near the moved crops but
  away from uncovered pixels; control M
  revisits as many already-seen defect
  pixels without new coverage. Gap-fill
  is a benchmark repair, not a
  deployable scanner.
\end{itemize}

In Protocol 5, Q1 and OLP, R1 and R2
share one bank built from 256-pixel
tiles, so only the inference layout
changes. Q2 to Q4 and E1, E2 also fit
banks on full frames (Table 1).

\hypertarget{metrics-and-statistics}{%
\subsection{Metrics and
statistics}\label{metrics-and-statistics}}

The primary metric is whole-frame pixel
AP over every native pixel, with
uncovered pixels given the lowest score.
On RAW-FABRID, AP is computed per
held-out roll (leave-one-roll-out banks)
and averaged with equal weights.
Intervals are percentile 95\% bootstrap
intervals over rolls (RAW-FABRID),
strips (AITEX) or recording clusters
(TSFabrics); RAW-FABRID also uses an
exact sign-flip test over seven rolls,
whose smallest possible p is 0.016.

\textbf{Protocol 5 rule.} The tiling
claim holds if R2 − R1 for the primary
detector has the same sign on at least
three of four datasets, with
\textbar estimate\textbar{} ≥ 0.01 and
an interval excluding zero on each.

\hypertarget{revision-analyses}{%
\subsection{Revision
analyses}\label{revision-analyses}}

\begin{itemize}
\tightlist
\item
  \textbf{Q1, bank refits.} Five fresh,
  fully rebuilt banks per unit for the
  Protocol 5 primary contrast; two-stage
  interval (units, then fits within
  units). Pre-stated reading: on a
  dataset that met the Protocol 5
  criterion, if the fit-averaged
  estimate lies above −0.01 or its
  interval includes zero, the result is
  declared not stable to bank refitting.
\item
  \textbf{Q2 to Q4.} Q2 crosses bank
  origin (tiles or full frames) with
  layout on AITEX and TSFabrics. Q3
  compares greedy coreset with random
  subsample for DINOv2 on RAW-FABRID. Q4
  uses tiles of 128, 256 and 512 pixels
  on RAW-FABRID (256 × 128, 256 × 256
  and 256 × 512 on AITEX) with three
  contrasts per size \emph{g}: the
  \emph{fixed-bank layout contrast}
  AP(R2\emph{g}, B\emph{g}) − AP(R1,
  B\emph{g}), where only the layout
  changes; the \emph{fixed-bank
  window-size contrast} AP(R2\emph{g},
  B256) − AP(R2 256, B256); and the
  \emph{matched-pipeline contrast}
  AP(R2\emph{g}, B\emph{g}) − AP(R1,
  B-full), which compares two complete
  pipelines, each with a bank fitted on
  its own layout.
\item
  \textbf{OLP extension.} The 21 OLP
  categories with at least two scans and
  at least two scans containing defects.
  For each held-out scan, the bank is
  built from the defect-free images of
  the other scans of the same fabric
  (1,000 windows of 256 pixels; greedy
  coreset of 10,240 of 128,000 WRN-50
  features; shared Gaussian on the same
  candidates), with three fits.
  Estimand: fabric-pooled pixel AP, R2 −
  R1, averaged over fits, then equally
  over fabrics; two-stage bootstrap over
  fabrics, then scans stratified by
  whether they contain defects, then
  fits. DINOv2 was not run: native
  inference on 2448 × 2050 frames (about
  25,700 tokens) was projected to exceed
  the available memory.
\item
  \textbf{Tile-edge analysis (post
  hoc).} Per image, R2 − R1 against the
  share of defect pixels within 16 px
  (one WRN-50 layer-3 cell) of an
  internal tile edge.
\end{itemize}

\hypertarget{results}{%
\section{Results}\label{results}}

\hypertarget{released-crops-leave-defects-unseen}{%
\subsection{Released crops leave defects
unseen}\label{released-crops-leave-defects-unseen}}

All 19,852 released RAW-FABRID crops
matched their recorded rectangles pixel
for pixel, yet together they left
140,701 of 1,904,926 marked defect
pixels (7.39\%) outside every crop. At
least one marked pixel was missed in 69
of 202 defective frames. The cause is
geometric (Figure 2): each frame tiles
exactly into 7 × 4 squares of 256
pixels, so moving one square towards a
defect opens an uncovered strip beside
it. On the worst frame, 25\% of the
marked pixels lay outside every crop
(Figure S6).

\begin{figure}
\centering
\includegraphics[width=0.95\textwidth,height=0.45\textheight,keepaspectratio]{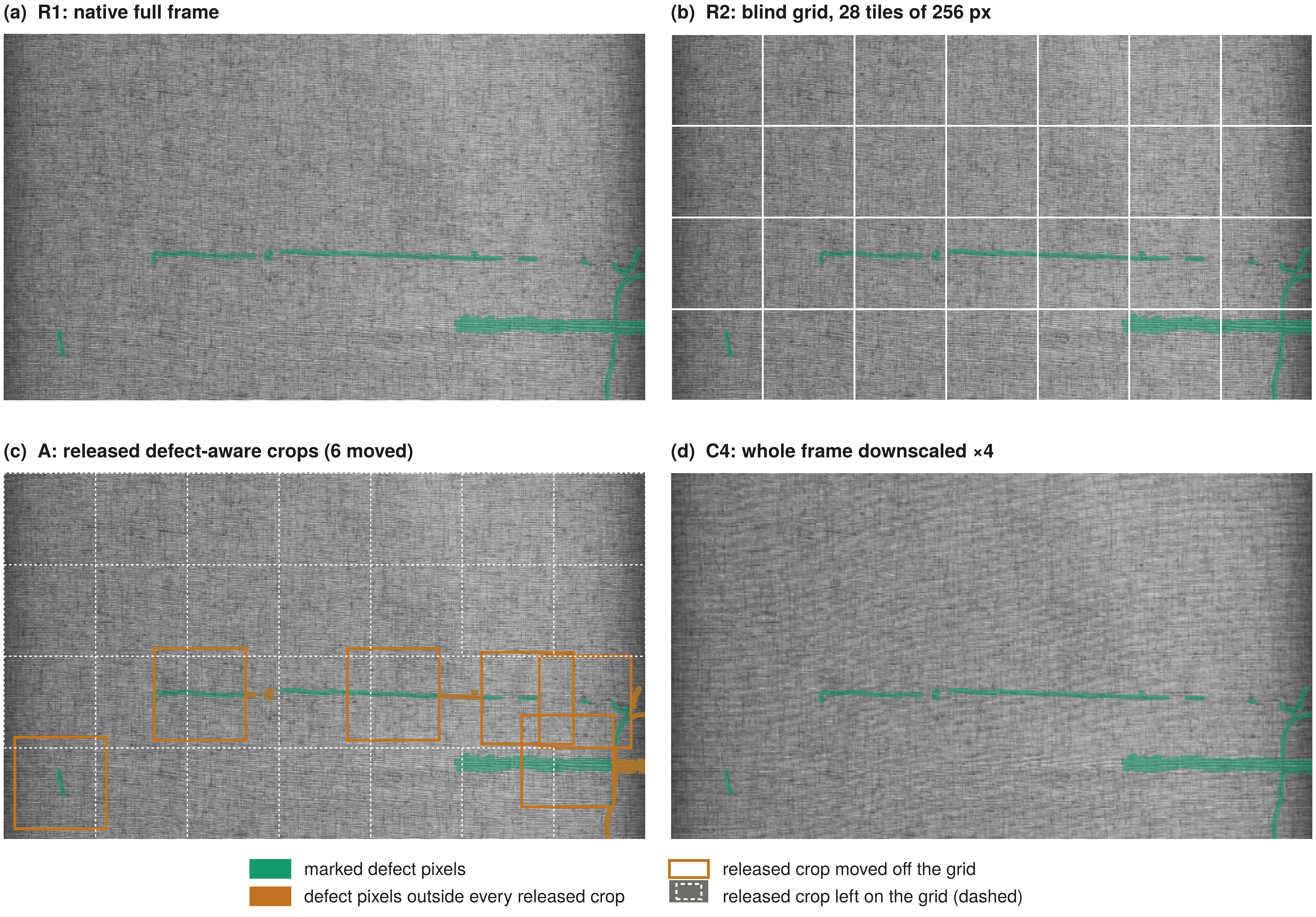}
\caption{Four ways of turning one
RAW-FABRID frame (Rollo2A) into detector
input. (a) R1, the native frame. (b) R2,
edge-aligned 256-pixel tiles. (c) The
released crops: copper boxes are crops
moved off the grid, white dashed squares
crops left on it, copper pixels marked
defect pixels no crop covers. (d) The
frame downscaled four times (C4). The
released crops are labelled A in the
figure. Green: marked defect.}
\end{figure}

Blind grids cause a different problem.
Under the reused AITEX protocol, 53\% of
the patches labelled ``defect'' contain
less than 1\% defect, and the median one
is 99.2\% normal fabric (Figure 3, Table
3). Both checks need only masks and
window positions.

{\footnotesize\begin{longtable}[]{@{}>{\raggedright\arraybackslash}p{\dimexpr(\linewidth-8\tabcolsep)/4\relax}>{\raggedright\arraybackslash}p{\dimexpr(\linewidth-8\tabcolsep)/4\relax}>{\raggedright\arraybackslash}p{\dimexpr(\linewidth-8\tabcolsep)/4\relax}>{\raggedright\arraybackslash}p{\dimexpr(\linewidth-8\tabcolsep)/4\relax}@{}}
\toprule
\begin{minipage}[b]{0.22\columnwidth}\raggedright
Label-only measure\strut
\end{minipage} &
\begin{minipage}[b]{0.22\columnwidth}\raggedright
RAW-FABRID, released crops\strut
\end{minipage} &
\begin{minipage}[b]{0.22\columnwidth}\raggedright
RAW-FABRID, grid\strut
\end{minipage} &
\begin{minipage}[b]{0.22\columnwidth}\raggedright
AITEX, 16-patch grid\strut
\end{minipage}\tabularnewline
\midrule
\endhead
\begin{minipage}[t]{0.22\columnwidth}\raggedright
Marked pixels never inside any
window\strut
\end{minipage} &
\begin{minipage}[t]{0.22\columnwidth}\raggedright
7.39\%\strut
\end{minipage} &
\begin{minipage}[t]{0.22\columnwidth}\raggedright
0\%\strut
\end{minipage} &
\begin{minipage}[t]{0.22\columnwidth}\raggedright
0\%\strut
\end{minipage}\tabularnewline
\begin{minipage}[t]{0.22\columnwidth}\raggedright
Defect regions no window shows
whole\strut
\end{minipage} &
\begin{minipage}[t]{0.22\columnwidth}\raggedright
19.4\%\strut
\end{minipage} &
\begin{minipage}[t]{0.22\columnwidth}\raggedright
41.0\%\strut
\end{minipage} &
\begin{minipage}[t]{0.22\columnwidth}\raggedright
12.0\%\strut
\end{minipage}\tabularnewline
\begin{minipage}[t]{0.22\columnwidth}\raggedright
``Defect'' patches under 1\%
defect\strut
\end{minipage} &
\begin{minipage}[t]{0.22\columnwidth}\raggedright
22.1\%\strut
\end{minipage} &
\begin{minipage}[t]{0.22\columnwidth}\raggedright
24.6\%\strut
\end{minipage} &
\begin{minipage}[t]{0.22\columnwidth}\raggedright
53.0\%\strut
\end{minipage}\tabularnewline
\begin{minipage}[t]{0.22\columnwidth}\raggedright
Median defect share of a ``defect''
patch\strut
\end{minipage} &
\begin{minipage}[t]{0.22\columnwidth}\raggedright
4.0\%\strut
\end{minipage} &
\begin{minipage}[t]{0.22\columnwidth}\raggedright
3.5\%\strut
\end{minipage} &
\begin{minipage}[t]{0.22\columnwidth}\raggedright
0.8\%\strut
\end{minipage}\tabularnewline
\bottomrule
\end{longtable}}

\emph{Table 3. Label-only audit, no
detector involved. A patch is ``defect''
if it holds at least one marked pixel;
regions are 8-connected. VisA and MVTec
AD 2 Fabric columns are in Table S2.}

\begin{figure}
\centering
\includegraphics[width=0.95\textwidth,height=0.45\textheight,keepaspectratio]{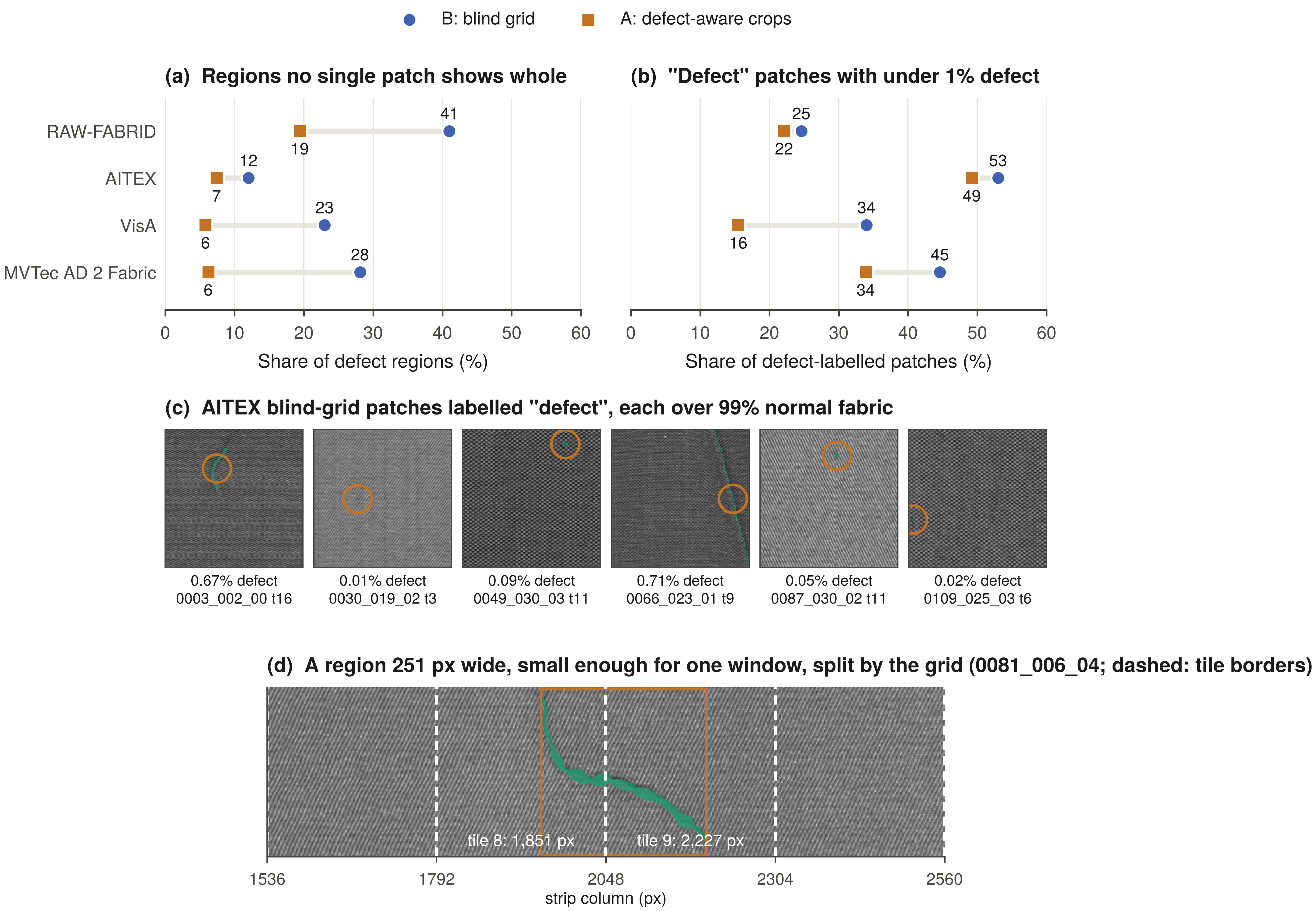}
\caption{Label-only audit, no detector
involved. (a) Share of defect regions
that no single patch shows whole and (b)
share of ``defect'' patches under 1\%
defect, for blind grids (circles) and
defect-aware crops (squares) on four
datasets. (c) Six of the 97 AITEX
blind-grid ``defect'' patches under 1\%
defect, at evenly spaced ranks; circles
mark the defect. (d) The largest
window-fitting AITEX region that the
grid splits (strip 0081\_006\_04, 251 px
wide, 4,078 px), divided between tiles 8
and 9.}
\end{figure}

\hypertarget{missing-coverage-costs-localization-accuracy}{%
\subsection{Missing coverage costs
localization
accuracy}\label{missing-coverage-costs-localization-accuracy}}

Restoring the missing coverage raised
whole-frame AP on every held-out roll
for every detector (Table 4, Figure 4):
gap-fill minus released was +0.0215 for
the original low-resolution ResNet-18,
+0.0322 for a native-resolution
ResNet-18 and +0.0296 for WRN-50 (7 of 7
rolls each, p = 0.016). For the two
stronger detectors, gap-fill also beat
control M, which revisits as many
already-seen defect pixels without
adding coverage, by +0.0207 and +0.0226
(7 of 7, p = 0.016) (aggregate
matching). Released crops scored below
the plain grid for both stronger
detectors (−0.0162, p = 0.016; −0.0106,
p = 0.11): centring a crop helps rank
the pixels it sees, but the uncovered
strips cost more.

{\footnotesize\begin{longtable}[]{@{}>{\raggedright\arraybackslash}p{\dimexpr(\linewidth-8\tabcolsep)/4\relax}>{\raggedright\arraybackslash}p{\dimexpr(\linewidth-8\tabcolsep)/4\relax}>{\raggedright\arraybackslash}p{\dimexpr(\linewidth-8\tabcolsep)/4\relax}>{\raggedright\arraybackslash}p{\dimexpr(\linewidth-8\tabcolsep)/4\relax}@{}}
\toprule
\begin{minipage}[b]{0.22\columnwidth}\raggedright
Layout (windows per frame)\strut
\end{minipage} &
\begin{minipage}[b]{0.22\columnwidth}\raggedright
Original R18\strut
\end{minipage} &
\begin{minipage}[b]{0.22\columnwidth}\raggedright
R18 native\strut
\end{minipage} &
\begin{minipage}[b]{0.22\columnwidth}\raggedright
WRN-50\strut
\end{minipage}\tabularnewline
\midrule
\endhead
\begin{minipage}[t]{0.22\columnwidth}\raggedright
Released (28)\strut
\end{minipage} &
\begin{minipage}[t]{0.22\columnwidth}\raggedright
0.1731\strut
\end{minipage} &
\begin{minipage}[t]{0.22\columnwidth}\raggedright
0.2620\strut
\end{minipage} &
\begin{minipage}[t]{0.22\columnwidth}\raggedright
0.3063\strut
\end{minipage}\tabularnewline
\begin{minipage}[t]{0.22\columnwidth}\raggedright
Fixed grid (28)\strut
\end{minipage} &
\begin{minipage}[t]{0.22\columnwidth}\raggedright
0.1727\strut
\end{minipage} &
\begin{minipage}[t]{0.22\columnwidth}\raggedright
0.2782\strut
\end{minipage} &
\begin{minipage}[t]{0.22\columnwidth}\raggedright
0.3169\strut
\end{minipage}\tabularnewline
\begin{minipage}[t]{0.22\columnwidth}\raggedright
Gap-fill (28 + 2.05)\strut
\end{minipage} &
\begin{minipage}[t]{0.22\columnwidth}\raggedright
0.1947\strut
\end{minipage} &
\begin{minipage}[t]{0.22\columnwidth}\raggedright
0.2941\strut
\end{minipage} &
\begin{minipage}[t]{0.22\columnwidth}\raggedright
0.3359\strut
\end{minipage}\tabularnewline
\begin{minipage}[t]{0.22\columnwidth}\raggedright
N: released + nearby extra windows\strut
\end{minipage} &
\begin{minipage}[t]{0.22\columnwidth}\raggedright
0.1759\strut
\end{minipage} &
\begin{minipage}[t]{0.22\columnwidth}\raggedright
0.2662\strut
\end{minipage} &
\begin{minipage}[t]{0.22\columnwidth}\raggedright
0.3090\strut
\end{minipage}\tabularnewline
\bottomrule
\end{longtable}}

\emph{Table 4. Whole-frame pixel AP on
RAW-FABRID, mean of seven held-out rolls
(202 defective and 53 clean frames).
Control U and the overlapping scan are
in Table S3.}

\begin{figure}
\centering
\includegraphics[width=0.95\textwidth,height=0.45\textheight,keepaspectratio]{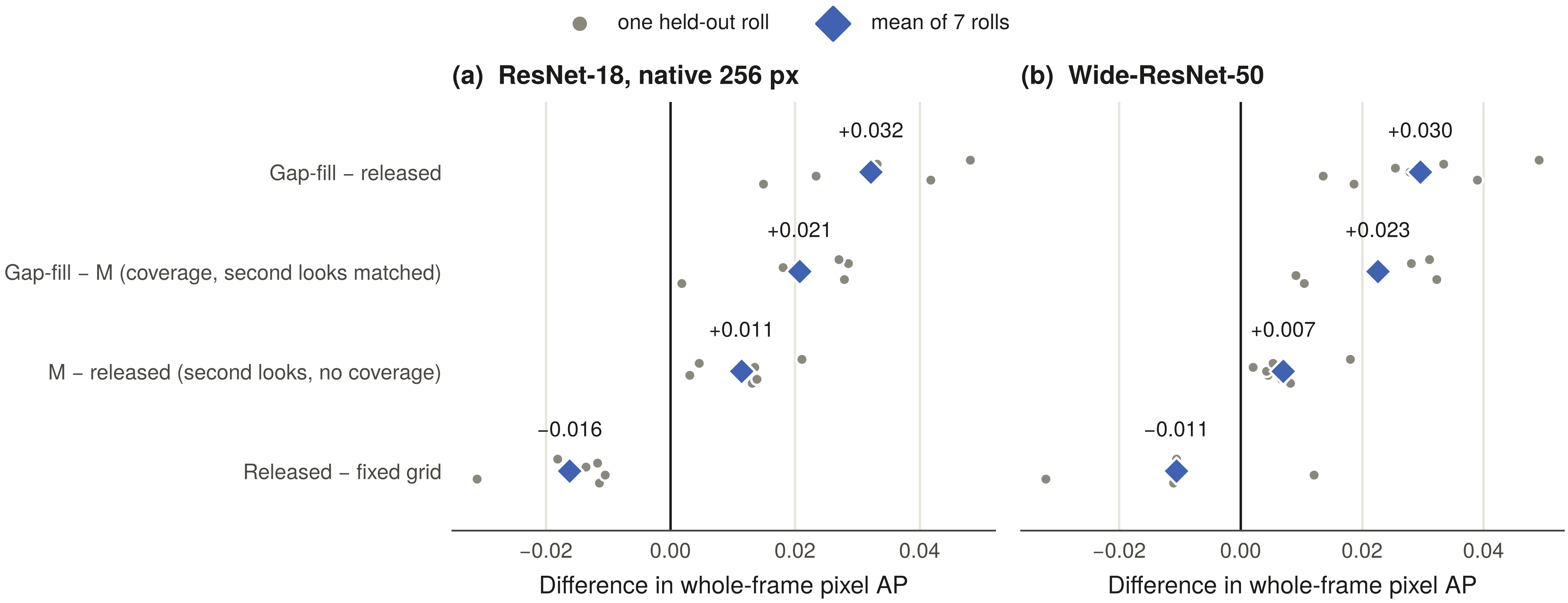}
\caption{Paired differences in
whole-frame pixel AP on RAW-FABRID. Grey
dots: the seven held-out rolls;
diamonds: equal-weight means. Gap-fill
raised AP on every roll and beat the
matched control M on every roll.}
\end{figure}

\hypertarget{tiling-costs-a-small-stable-amount-on-whole-roll-frames}{%
\subsection{Tiling costs a small, stable
amount on whole-roll
frames}\label{tiling-costs-a-small-stable-amount-on-whole-roll-frames}}

Under the frozen Protocol 5 rule, tiling
lowered the primary detector's AP on
RAW-FABRID by 0.0282 (95\% interval
−0.0422 to −0.0185; 7 of 7 rolls), on
VisA by 0.0268 and on TSFabrics by
0.0112, and had no material effect on
AITEX (−0.0003). Three of four datasets
met the criterion, so the rule was met
(Figure 5; VisA and MVTec AD 2 in Table
S4).

The registered refit check (Q1) rebuilt
every bank five times (Table 5). On
RAW-FABRID the fit-averaged contrast was
−0.0238 (−0.0352 to −0.0158), negative
on all seven rolls for both WRN-50
scorers (p = 0.016), and between −0.018
and −0.026 when any one roll was left
out. Fit-to-fit variation within a roll
(SD 0.003) was about five times smaller
than between rolls (SD 0.015). By the
pre-stated reading the RAW-FABRID result
is stable to bank refitting, at a
slightly smaller magnitude than the
single-fit −0.028. On TSFabrics the
estimate rose to −0.0084 with an
interval including zero (−0.0175 to
+0.0017), so the Protocol 5 TSFabrics
result \textbf{is not stable to bank
refitting} (Section 6). AITEX stayed
near zero.

{\footnotesize\begin{longtable}[]{@{}>{\raggedright\arraybackslash}p{\dimexpr(\linewidth-12\tabcolsep)/6\relax}>{\raggedright\arraybackslash}p{\dimexpr(\linewidth-12\tabcolsep)/6\relax}>{\raggedright\arraybackslash}p{\dimexpr(\linewidth-12\tabcolsep)/6\relax}>{\raggedright\arraybackslash}p{\dimexpr(\linewidth-12\tabcolsep)/6\relax}>{\raggedright\arraybackslash}p{\dimexpr(\linewidth-12\tabcolsep)/6\relax}>{\raggedright\arraybackslash}p{\dimexpr(\linewidth-12\tabcolsep)/6\relax}@{}}
\toprule
\begin{minipage}[b]{0.14\columnwidth}\raggedright
Dataset, scorer\strut
\end{minipage} &
\begin{minipage}[b]{0.14\columnwidth}\raggedright
Fit-averaged R2 − R1\strut
\end{minipage} &
\begin{minipage}[b]{0.14\columnwidth}\raggedright
95\% interval (units, then fits)\strut
\end{minipage} &
\begin{minipage}[b]{0.14\columnwidth}\raggedright
Units negative\strut
\end{minipage} &
\begin{minipage}[b]{0.14\columnwidth}\raggedright
Protocol 5 single fit\strut
\end{minipage} &
\begin{minipage}[b]{0.14\columnwidth}\raggedright
Stable by pre-stated reading?\strut
\end{minipage}\tabularnewline
\midrule
\endhead
\begin{minipage}[t]{0.14\columnwidth}\raggedright
RAW-FABRID, PatchCore-style\strut
\end{minipage} &
\begin{minipage}[t]{0.14\columnwidth}\raggedright
−0.0238\strut
\end{minipage} &
\begin{minipage}[t]{0.14\columnwidth}\raggedright
−0.0352 to −0.0158\strut
\end{minipage} &
\begin{minipage}[t]{0.14\columnwidth}\raggedright
7 of 7\strut
\end{minipage} &
\begin{minipage}[t]{0.14\columnwidth}\raggedright
−0.0282\strut
\end{minipage} &
\begin{minipage}[t]{0.14\columnwidth}\raggedright
yes\strut
\end{minipage}\tabularnewline
\begin{minipage}[t]{0.14\columnwidth}\raggedright
RAW-FABRID, shared Gaussian\strut
\end{minipage} &
\begin{minipage}[t]{0.14\columnwidth}\raggedright
−0.0195\strut
\end{minipage} &
\begin{minipage}[t]{0.14\columnwidth}\raggedright
−0.0292 to −0.0113\strut
\end{minipage} &
\begin{minipage}[t]{0.14\columnwidth}\raggedright
7 of 7\strut
\end{minipage} &
\begin{minipage}[t]{0.14\columnwidth}\raggedright
−0.0195\strut
\end{minipage} &
\begin{minipage}[t]{0.14\columnwidth}\raggedright
yes\strut
\end{minipage}\tabularnewline
\begin{minipage}[t]{0.14\columnwidth}\raggedright
TSFabrics, PatchCore-style\strut
\end{minipage} &
\begin{minipage}[t]{0.14\columnwidth}\raggedright
−0.0084\strut
\end{minipage} &
\begin{minipage}[t]{0.14\columnwidth}\raggedright
−0.0175 to +0.0017\strut
\end{minipage} &
\begin{minipage}[t]{0.14\columnwidth}\raggedright
6 of 7\strut
\end{minipage} &
\begin{minipage}[t]{0.14\columnwidth}\raggedright
−0.0112\strut
\end{minipage} &
\begin{minipage}[t]{0.14\columnwidth}\raggedright
\textbf{no}\strut
\end{minipage}\tabularnewline
\begin{minipage}[t]{0.14\columnwidth}\raggedright
AITEX, PatchCore-style\strut
\end{minipage} &
\begin{minipage}[t]{0.14\columnwidth}\raggedright
−0.0005\strut
\end{minipage} &
\begin{minipage}[t]{0.14\columnwidth}\raggedright
−0.0031 to +0.0010\strut
\end{minipage} &
\begin{minipage}[t]{0.14\columnwidth}\raggedright
(one unit)\strut
\end{minipage} &
\begin{minipage}[t]{0.14\columnwidth}\raggedright
−0.0003\strut
\end{minipage} &
\begin{minipage}[t]{0.14\columnwidth}\raggedright
not applicable\strut
\end{minipage}\tabularnewline
\bottomrule
\end{longtable}}

\emph{Table 5. Q1: the Protocol 5
primary contrast under five independent
bank refits. Per-fit and per-unit
values, and the shared-Gaussian rows for
TSFabrics and AITEX, are in Table S5.}

\begin{figure}
\centering
\includegraphics[width=0.95\textwidth,height=0.45\textheight,keepaspectratio]{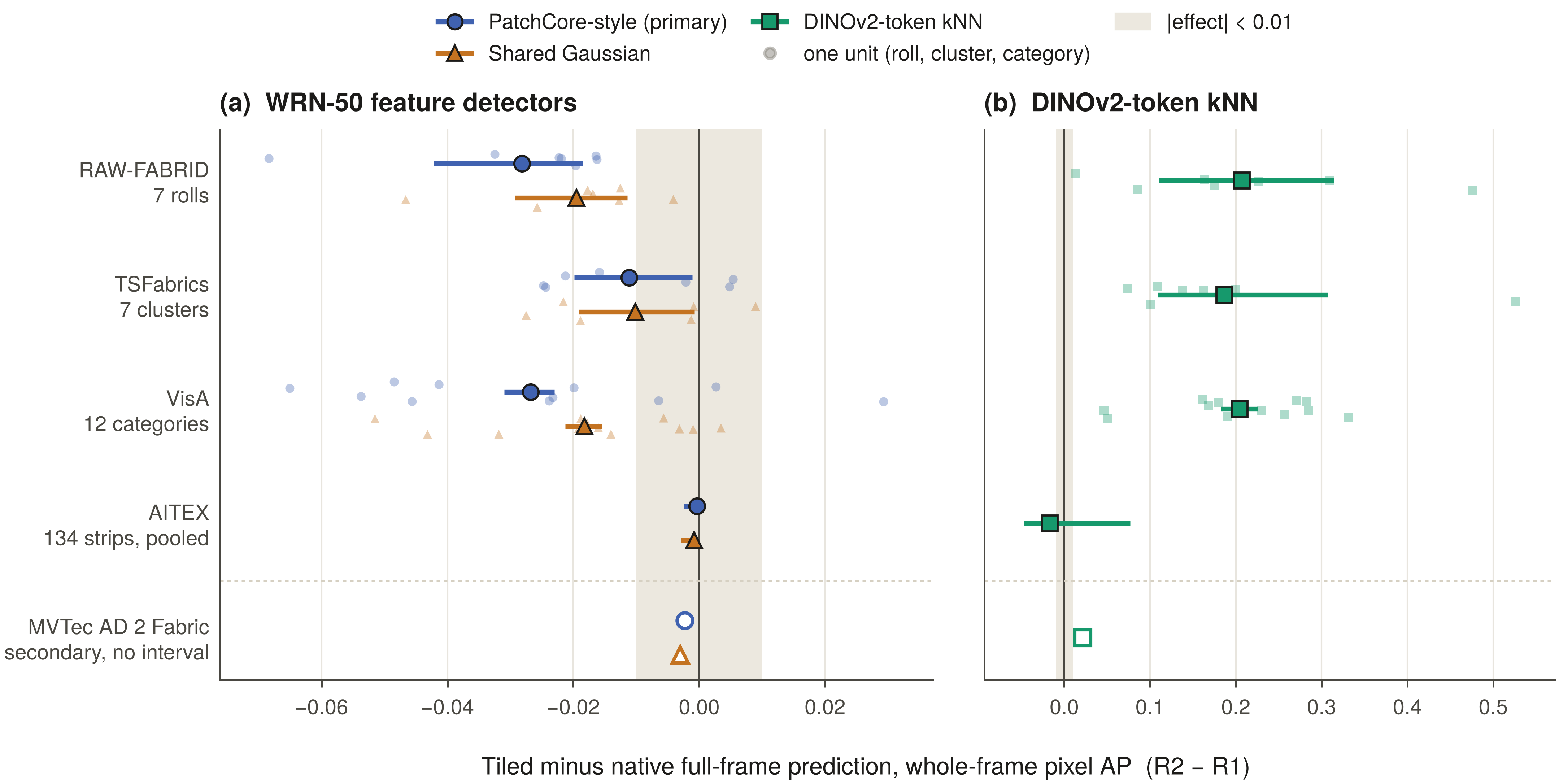}
\caption{Tiled minus full-frame pixel AP
(R2 − R1) under Protocol 5, per dataset
and detector, with every unit plotted
(rolls, clusters, categories). Markers:
decision-rule estimates with 95\%
intervals. Grey band:
\textbar effect\textbar{} \textless{}
0.01. The DINOv2 panel uses a different
axis range.}
\end{figure}

\hypertarget{where-the-loss-occurs-exploratory}{%
\subsection{Where the loss occurs
(exploratory)}\label{where-the-loss-occurs-exploratory}}

On the frames drawn, the tiled map loses
response along tile borders, and defects
that cross a border are split into
weaker pieces (Figure 6). The three
RAW-FABRID frames with the lowest tiled
AP are all from Rollo7A, the roll with
the largest loss (Figure S7). A post hoc
analysis of the saved per-image results
supports this reading: per image, R2 −
R1 correlated with the share of defect
pixels within one feature cell of an
internal tile edge (Spearman ρ = −0.55
on 202 RAW-FABRID frames; −0.53 after
controlling for defect area). When a
tile edge cut a defect region, the mean
per-image R2 − R1 was −0.065, against
−0.009 when it did not, and the gap held
within each defect-area tercile where
both groups existed. A tile edge cut a
defect in 61\% of RAW-FABRID defective
frames. This is a correlation found
after the results were known, not a
tested cause.

\begin{figure}
\centering
\includegraphics[width=0.95\textwidth,height=0.45\textheight,keepaspectratio]{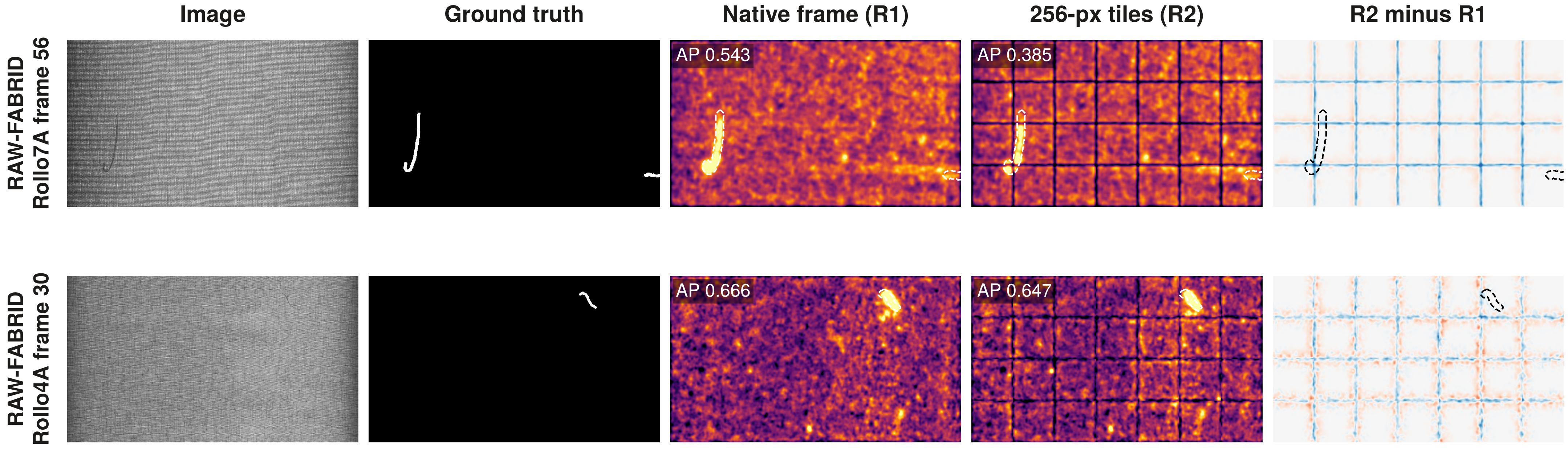}
\caption{Q1 score maps (PatchCore-style,
fit f0) for two RAW-FABRID frames chosen
by a rule fixed before any map was
drawn: the median-R1-AP defective frame
of the rolls with the largest (Rollo7A,
frame 56) and median (Rollo4A, frame 30)
tiling loss. Columns: image, mask, R1,
R2, R2 − R1. Printed AP values are the
saved Q1 values (Rollo7A: R1 0.543, R2
0.385; Rollo4A: 0.666, 0.647).}
\end{figure}

\hypertarget{larger-tiles-cost-less-matched-pipelines-depend-on-the-bank}{%
\subsection{Larger tiles cost less;
matched-pipeline results depend on the
bank}\label{larger-tiles-cost-less-matched-pipelines-depend-on-the-bank}}

With the bank held fixed, the WRN-50
layout loss fell steadily with tile size
(Table 6): −0.050 at 128 pixels, −0.024
at 256 and −0.010 at 512, each negative
on all seven rolls, as expected if the
loss comes from tile edges.

For a deployed system, the comparison
that matters is between complete
pipelines, each with its own bank. For
WRN-50 these matched-pipeline contrasts
were −0.019, +0.017 and +0.030 at the
three sizes, and for DINOv2 −0.000,
+0.036 and −0.016; \textbf{every 95\%
interval included zero}. The sign also
depends on how the full-frame bank is
built: in E2 (random subsample from the
same reference windows), WRN-50 favoured
the full frame by +0.024 (0.017 to
0.035). Elsewhere, matched-pipeline
differences with intervals excluding
zero went both ways (full frame better
for WRN-50 in E2 on VisA, +0.083, and Q2
on TSFabrics, +0.011; tiles better for
DINOv2 in Q2 on TSFabrics, by 0.123, and
WRN-50 in Q4 on AITEX, +0.016 and
+0.014), and in Q3 the selection method
alone moved the DINOv2 matched contrast
by −0.015. We make no claim about which
complete pipeline is better. In short,
whether tiles or the whole image wins
depends on the dataset and on how the
memory bank is built, so a fair
comparison must report both.

{\footnotesize\begin{longtable}[]{@{}>{\raggedright\arraybackslash}p{\dimexpr(\linewidth-8\tabcolsep)/4\relax}>{\raggedright\arraybackslash}p{\dimexpr(\linewidth-8\tabcolsep)/4\relax}>{\raggedright\arraybackslash}p{\dimexpr(\linewidth-8\tabcolsep)/4\relax}>{\raggedright\arraybackslash}p{\dimexpr(\linewidth-8\tabcolsep)/4\relax}@{}}
\toprule
\begin{minipage}[b]{0.22\columnwidth}\raggedright
RAW-FABRID, 7 rolls × 3 fits\strut
\end{minipage} &
\begin{minipage}[b]{0.22\columnwidth}\raggedright
Tile 128\strut
\end{minipage} &
\begin{minipage}[b]{0.22\columnwidth}\raggedright
Tile 256\strut
\end{minipage} &
\begin{minipage}[b]{0.22\columnwidth}\raggedright
Tile 512\strut
\end{minipage}\tabularnewline
\midrule
\endhead
\begin{minipage}[t]{0.22\columnwidth}\raggedright
WRN-50, fixed-bank layout\strut
\end{minipage} &
\begin{minipage}[t]{0.22\columnwidth}\raggedright
−0.050 (−0.070, −0.031); 7/7 neg.\strut
\end{minipage} &
\begin{minipage}[t]{0.22\columnwidth}\raggedright
−0.024 (−0.035, −0.016); 7/7\strut
\end{minipage} &
\begin{minipage}[t]{0.22\columnwidth}\raggedright
−0.010 (−0.015, −0.007); 7/7\strut
\end{minipage}\tabularnewline
\begin{minipage}[t]{0.22\columnwidth}\raggedright
WRN-50, matched pipelines\strut
\end{minipage} &
\begin{minipage}[t]{0.22\columnwidth}\raggedright
−0.019 (−0.064, +0.019); 4/7\strut
\end{minipage} &
\begin{minipage}[t]{0.22\columnwidth}\raggedright
+0.017 (−0.027, +0.057); 2/7\strut
\end{minipage} &
\begin{minipage}[t]{0.22\columnwidth}\raggedright
+0.030 (−0.006, +0.065); 2/7\strut
\end{minipage}\tabularnewline
\begin{minipage}[t]{0.22\columnwidth}\raggedright
DINOv2, fixed-bank layout\strut
\end{minipage} &
\begin{minipage}[t]{0.22\columnwidth}\raggedright
+0.279 (+0.210, +0.347); 0/7\strut
\end{minipage} &
\begin{minipage}[t]{0.22\columnwidth}\raggedright
+0.207 (+0.126, +0.298); 0/7\strut
\end{minipage} &
\begin{minipage}[t]{0.22\columnwidth}\raggedright
+0.092 (+0.021, +0.170); 1/7\strut
\end{minipage}\tabularnewline
\begin{minipage}[t]{0.22\columnwidth}\raggedright
DINOv2, matched pipelines\strut
\end{minipage} &
\begin{minipage}[t]{0.22\columnwidth}\raggedright
−0.000 (−0.080, +0.078); 3/7\strut
\end{minipage} &
\begin{minipage}[t]{0.22\columnwidth}\raggedright
+0.036 (−0.041, +0.133); 3/7\strut
\end{minipage} &
\begin{minipage}[t]{0.22\columnwidth}\raggedright
−0.016 (−0.096, +0.064); 4/7\strut
\end{minipage}\tabularnewline
\bottomrule
\end{longtable}}

\emph{Table 6. Q4 (pre-registered
exploratory): R2 − R1 pixel AP,
fit-averaged, with two-stage 95\%
intervals and the number of rolls with a
negative contrast. Fixed-bank layout:
both arms use the bank fitted on tiles
of that size. Matched pipelines: tiles
with a tile bank against the full frame
with a full-frame bank. Window-size
contrasts and AITEX are in Table S6. The
number of bank windows differs between
sizes under a fixed candidate budget.}

\hypertarget{a-transformer-detectors-tiling-gain-was-a-bank-mismatch}{%
\subsection{A transformer detector's
tiling gain was a bank
mismatch}\label{a-transformer-detectors-tiling-gain-was-a-bank-mismatch}}

With the Protocol 5 tile-fitted bank,
tiling raised DINOv2's AP on RAW-FABRID
by 0.207 (0.110 to 0.314), reversing its
order against WRN-50. With the native
frame and that bank, DINOv2 scores much
of the normal background as high as the
defect (Figure 7). Three results tie
this to the bank rather than the layout.
In Q4 the gain fell from 0.279 to 0.092
as tiles grew and vanished in matched
pipelines (Table 6). In E2, a bank
fitted on whole frames raised DINOv2's
native-frame AP by 0.131 (0.106 to
0.160; 7 of 7 rolls), and with matched
banks DINOv2 led WRN-50 under both
layouts. In Q3 the bank effect was the
same with greedy (+0.124, 0.096 to
0.155) and random selection (+0.133).
These analyses do not separate image
context from token position or border
padding.

\begin{figure}
\centering
\includegraphics[width=0.95\textwidth,height=0.45\textheight,keepaspectratio]{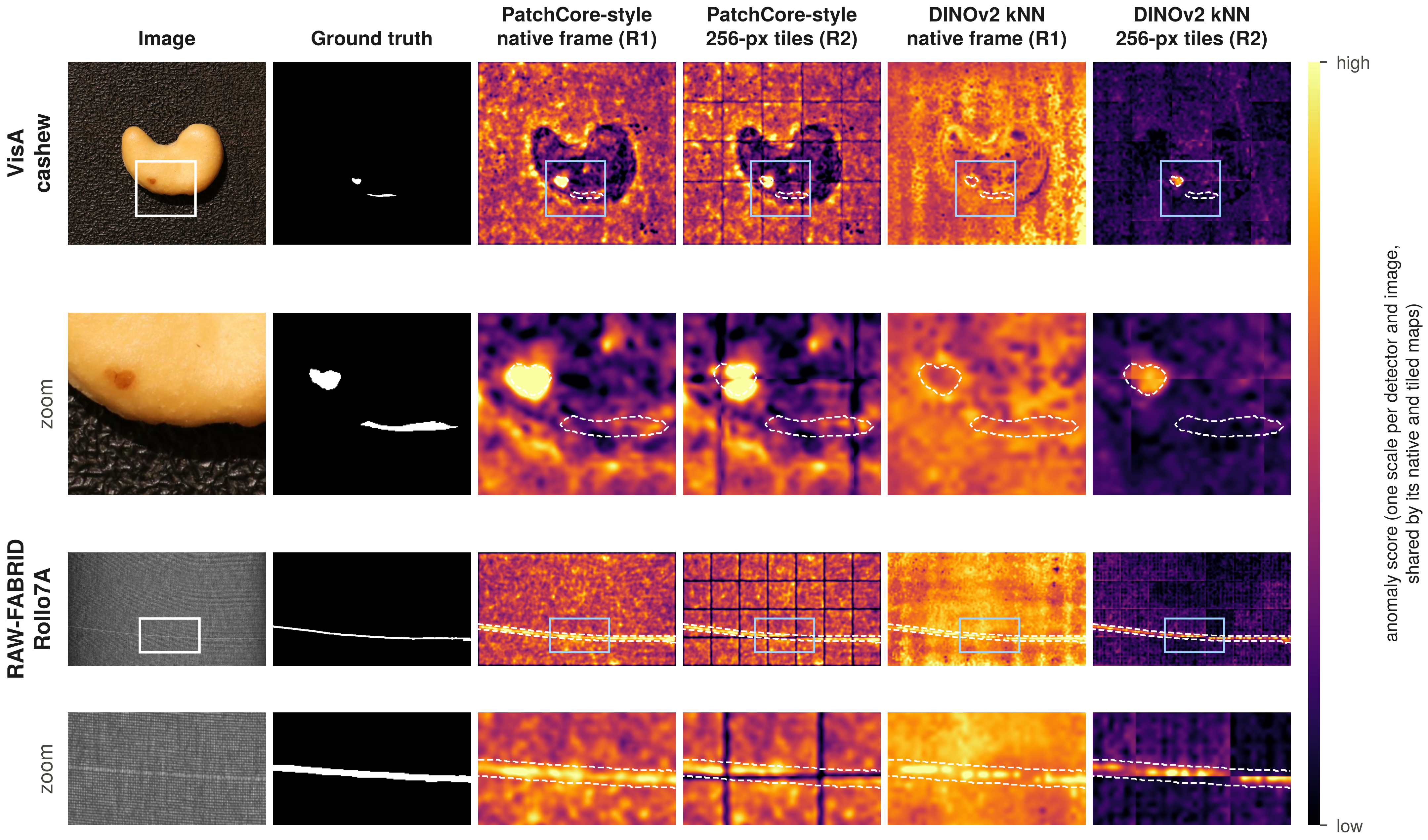}
\caption{Score maps from the frozen
Protocol 5 banks for the unit with the
largest DINOv2 tiling gain in each
dataset (VisA cashew, RAW-FABRID
Rollo7A), first defective image in
sorted order. Columns: image, ground
truth, full-frame and tiled maps for
each detector, with a zoom row centred
on the mask centroid (30\% of image
width). Each detector's pair shares one
colour scale (1st to 99.5th
percentile).}
\end{figure}

\hypertarget{check-with-an-off-the-shelf-patchcore-descriptive}{%
\subsection{Check with an off-the-shelf
PatchCore
(descriptive)}\label{check-with-an-off-the-shelf-patchcore-descriptive}}

anomalib PatchCore with default settings
was run in two arms: its default 256 ×
256 resize of the whole frame, and
native-resolution 256-pixel tiles (Table
7). On RAW-FABRID, tiles beat the
default resize by +0.162 AP (roll
bootstrap 0.110 to 0.212; 7 of 7 rolls),
because resizing a 1792 × 1024 frame
erases thin defects. Our PatchCore-style
scorer at full frame (0.339) was above
both library arms on six of seven rolls.
This check was added after the main
results, run once, and enters no
decision rule.

{\footnotesize\begin{longtable}[]{@{}>{\raggedright\arraybackslash}p{\dimexpr(\linewidth-8\tabcolsep)/4\relax}>{\raggedright\arraybackslash}p{\dimexpr(\linewidth-8\tabcolsep)/4\relax}>{\raggedright\arraybackslash}p{\dimexpr(\linewidth-8\tabcolsep)/4\relax}>{\raggedright\arraybackslash}p{\dimexpr(\linewidth-8\tabcolsep)/4\relax}@{}}
\toprule
\begin{minipage}[b]{0.22\columnwidth}\raggedright
RAW-FABRID, mean of 7 rolls\strut
\end{minipage} &
\begin{minipage}[b]{0.22\columnwidth}\raggedright
anomalib default (resize)\strut
\end{minipage} &
\begin{minipage}[b]{0.22\columnwidth}\raggedright
anomalib tiled\strut
\end{minipage} &
\begin{minipage}[b]{0.22\columnwidth}\raggedright
Our PatchCore-style, R1 (Q1 fit
mean)\strut
\end{minipage}\tabularnewline
\midrule
\endhead
\begin{minipage}[t]{0.22\columnwidth}\raggedright
Pixel AP\strut
\end{minipage} &
\begin{minipage}[t]{0.22\columnwidth}\raggedright
0.125\strut
\end{minipage} &
\begin{minipage}[t]{0.22\columnwidth}\raggedright
0.287\strut
\end{minipage} &
\begin{minipage}[t]{0.22\columnwidth}\raggedright
0.339\strut
\end{minipage}\tabularnewline
\begin{minipage}[t]{0.22\columnwidth}\raggedright
Frame AUROC\strut
\end{minipage} &
\begin{minipage}[t]{0.22\columnwidth}\raggedright
0.873\strut
\end{minipage} &
\begin{minipage}[t]{0.22\columnwidth}\raggedright
0.906\strut
\end{minipage} &
\begin{minipage}[t]{0.22\columnwidth}\raggedright
not computed here\strut
\end{minipage}\tabularnewline
\bottomrule
\end{longtable}}

\emph{Table 7. Off-the-shelf PatchCore
on the same test frames as Q1
(descriptive, unregistered). Per-roll
values and the AITEX and TSFabrics arms
are in Table S7.}

\hypertarget{a-further-fabric-dataset-olp-pre-registered-exploratory}{%
\subsection{A further fabric dataset:
OLP (pre-registered
exploratory)}\label{a-further-fabric-dataset-olp-pre-registered-exploratory}}

All 77 OLP scans passed the frozen
validation checks before any contrast
was computed. Tiling lowered AP slightly
on most fabrics (Table 8, Figure 8). For
the primary scorer the mean contrast was
−0.0109 (95\% interval −0.0165 to
+0.0003), negative on 17 of 21 fabrics;
for the shared Gaussian it was −0.0093
(−0.0155 to −0.0021), negative on 18.
Leaving out any one fabric kept the
primary estimate between −0.0118 and
−0.0089. The largest losses were on
Textile 3 (−0.051) and Textile 9
(−0.050); tiling raised AP by more than
0.002 on only one fabric (Textile 2,
+0.007). Absolute AP was low on many
fabrics (mean 0.199 at full frame; 11 of
21 below 0.10).

{\footnotesize\begin{longtable}[]{@{}>{\raggedright\arraybackslash}p{\dimexpr(\linewidth-12\tabcolsep)/6\relax}>{\raggedright\arraybackslash}p{\dimexpr(\linewidth-12\tabcolsep)/6\relax}>{\raggedright\arraybackslash}p{\dimexpr(\linewidth-12\tabcolsep)/6\relax}>{\raggedright\arraybackslash}p{\dimexpr(\linewidth-12\tabcolsep)/6\relax}>{\raggedright\arraybackslash}p{\dimexpr(\linewidth-12\tabcolsep)/6\relax}>{\raggedright\arraybackslash}p{\dimexpr(\linewidth-12\tabcolsep)/6\relax}@{}}
\toprule
\begin{minipage}[b]{0.14\columnwidth}\raggedright
OLP, 21 fabrics, 3 fits\strut
\end{minipage} &
\begin{minipage}[b]{0.14\columnwidth}\raggedright
Mean R2 − R1\strut
\end{minipage} &
\begin{minipage}[b]{0.14\columnwidth}\raggedright
95\% interval (fabrics, scans,
fits)\strut
\end{minipage} &
\begin{minipage}[b]{0.14\columnwidth}\raggedright
Fabrics negative\strut
\end{minipage} &
\begin{minipage}[b]{0.14\columnwidth}\raggedright
Leave one fabric out\strut
\end{minipage} &
\begin{minipage}[b]{0.14\columnwidth}\raggedright
Mean AP, R1 / R2\strut
\end{minipage}\tabularnewline
\midrule
\endhead
\begin{minipage}[t]{0.14\columnwidth}\raggedright
PatchCore-style (primary)\strut
\end{minipage} &
\begin{minipage}[t]{0.14\columnwidth}\raggedright
−0.0109\strut
\end{minipage} &
\begin{minipage}[t]{0.14\columnwidth}\raggedright
−0.0165 to +0.0003\strut
\end{minipage} &
\begin{minipage}[t]{0.14\columnwidth}\raggedright
17 of 21\strut
\end{minipage} &
\begin{minipage}[t]{0.14\columnwidth}\raggedright
−0.0118 to −0.0089\strut
\end{minipage} &
\begin{minipage}[t]{0.14\columnwidth}\raggedright
0.199 / 0.188\strut
\end{minipage}\tabularnewline
\begin{minipage}[t]{0.14\columnwidth}\raggedright
Shared Gaussian (secondary)\strut
\end{minipage} &
\begin{minipage}[t]{0.14\columnwidth}\raggedright
−0.0093\strut
\end{minipage} &
\begin{minipage}[t]{0.14\columnwidth}\raggedright
−0.0155 to −0.0021\strut
\end{minipage} &
\begin{minipage}[t]{0.14\columnwidth}\raggedright
18 of 21\strut
\end{minipage} &
\begin{minipage}[t]{0.14\columnwidth}\raggedright
−0.0098 to −0.0076\strut
\end{minipage} &
\begin{minipage}[t]{0.14\columnwidth}\raggedright
0.137 / 0.127\strut
\end{minipage}\tabularnewline
\bottomrule
\end{longtable}}

\emph{Table 8. OLP extension
(pre-registered exploratory, separate
from every decision rule). Fabric-pooled
pixel AP with leave-one-scan-out banks
fitted on 256-pixel tiles and shared by
both layouts. Per-fabric values are in
Table S10.}

\begin{figure}
\centering
\includegraphics[width=0.95\textwidth,height=0.45\textheight,keepaspectratio]{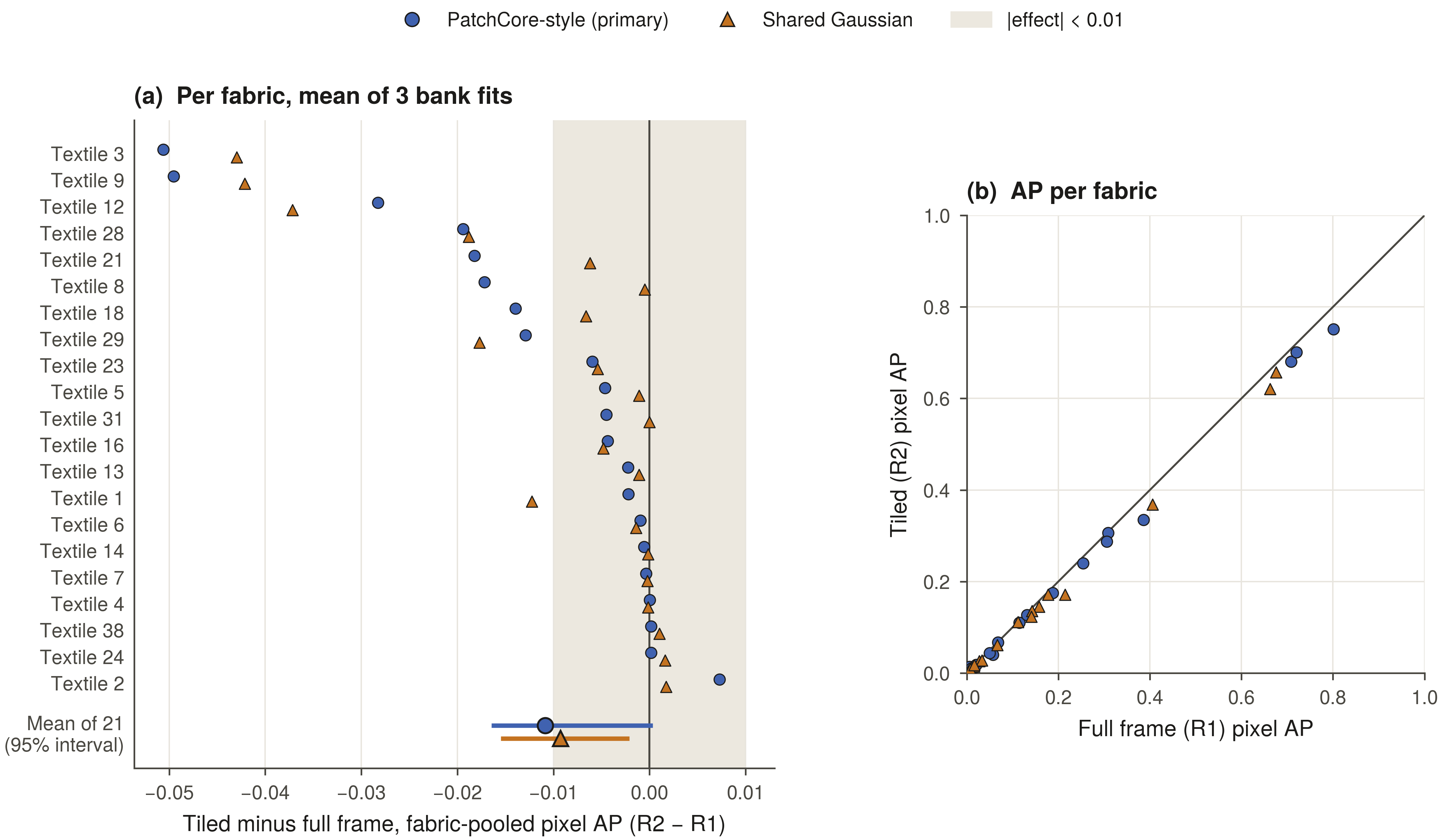}
\caption{OLP extension (pre-registered
exploratory). (a) Tiled minus full-frame
pixel AP per fabric (fabric-pooled, mean
of three bank fits), sorted by the
primary contrast; bottom: mean over 21
fabrics with its two-stage 95\%
interval. Grey band:
\textbar effect\textbar{} \textless{}
0.01. (b) Full-frame against tiled AP
per fabric; points below the diagonal
lost AP when tiled. OLP score maps were
not stored, so this figure is a chart.}
\end{figure}

The 21 categories are parts of one
dataset, not shown to be independent
acquisitions. The result runs in the
same direction as the RAW-FABRID
fixed-bank result at about half its
size, with a primary interval that just
includes zero, and is adverse for tiling
as a default: no fabric gained more than
the 0.01 margin of Protocol 5. Because
each scan has its own bank,
fabric-pooled AP mixes ranking within
scans with calibration between them. Per
scan (descriptive), tiling lowered AP on
50 of the 74 scans with defects and
raised it on 24, and averaging per-scan
contrasts instead of pooling
(exploratory) gives −0.0063, negative on
13 of 21 fabrics; the registered
estimand is the pooled one. OLP does not
test matched pipelines or DINOv2.

\textbf{A hypothesis for future tests
(exploratory, post hoc).} On the 10
fabrics where the primary scorer reached
a full-frame AP of at least 0.10, tiling
lowered AP on all 10; on the 11 below
0.10 it lowered AP on 7, and no contrast
there was larger than 0.018 in size. The
cut-off was chosen after seeing the
data, so this is only a hypothesis to
test: where a memory-bank detector
already localizes defects, tiling with a
shared bank costs accuracy; where it
does not, the layout hardly matters.

\hypertarget{scope-and-limits-aitex-and-tsfabrics}{%
\section{Scope and limits: AITEX and
TSFabrics}\label{scope-and-limits-aitex-and-tsfabrics}}

Both datasets were registered in
Protocol 5 and the revision protocol;
full results are in Tables S5 to S9.

\textbf{AITEX.} Tiling made no material
difference under Protocol 5 (−0.0003) or
five refits (−0.0005, −0.0031 to
+0.0010). The tile-edge mechanism is
present (per-image ρ = −0.39,
exploratory), but AITEX defects are tiny
(median 95 px, against 3,185 px on
RAW-FABRID), and a tile edge cuts a
defect in only 20\% of strips. Pooled
AITEX AP is dominated by one strip,
0080\_036\_01, which holds 48\% of all
defect pixels; detector order changes
between pooled and per-image AP (Section
S9), so we make no AITEX detector
comparison (Figure 9). In Q4, two of
three AITEX WRN-50 matched-pipeline
contrasts were small and positive with
intervals just excluding zero (+0.016
and +0.014; Table S6).

\textbf{TSFabrics.} The Protocol 5
contrast (−0.011) passed the per-dataset
criterion narrowly and was not stable to
refitting (−0.0084, interval including
zero; Table 5). The tile-edge mechanism
operates here too (ρ = −0.56,
exploratory), but overlapping tiles
leave fewer defect pixels near an edge
(mean exposed share 0.088, against 0.208
on RAW-FABRID). In clusters C2 and C9
every native-resolution WRN-50 scorer,
tiled or not, scored poorly (Q1 R1 AP
0.048 and 0.020), as did the tiled
anomalib arm (0.008 and 0.046). A
four-times downscaled frame (0.232 and
0.211), DINOv2 features and the anomalib
default resize (0.349 and 0.403) did
much better, so the failure is specific
to native-resolution WRN-50 features.
Low defect contrast and large defect
size are competing post hoc
descriptions, neither a demonstrated
cause (Section S9).

\textbf{Reading.} The tiling penalty
should be expected where defects are
large relative to the tile and tiles do
not overlap, as on RAW-FABRID; it is
small or unstable where defects are tiny
(AITEX) or tiles overlap (TSFabrics),
and smaller but of the same sign on most
OLP fabrics.

\begin{figure}
\centering
\includegraphics[width=0.95\textwidth,height=0.45\textheight,keepaspectratio]{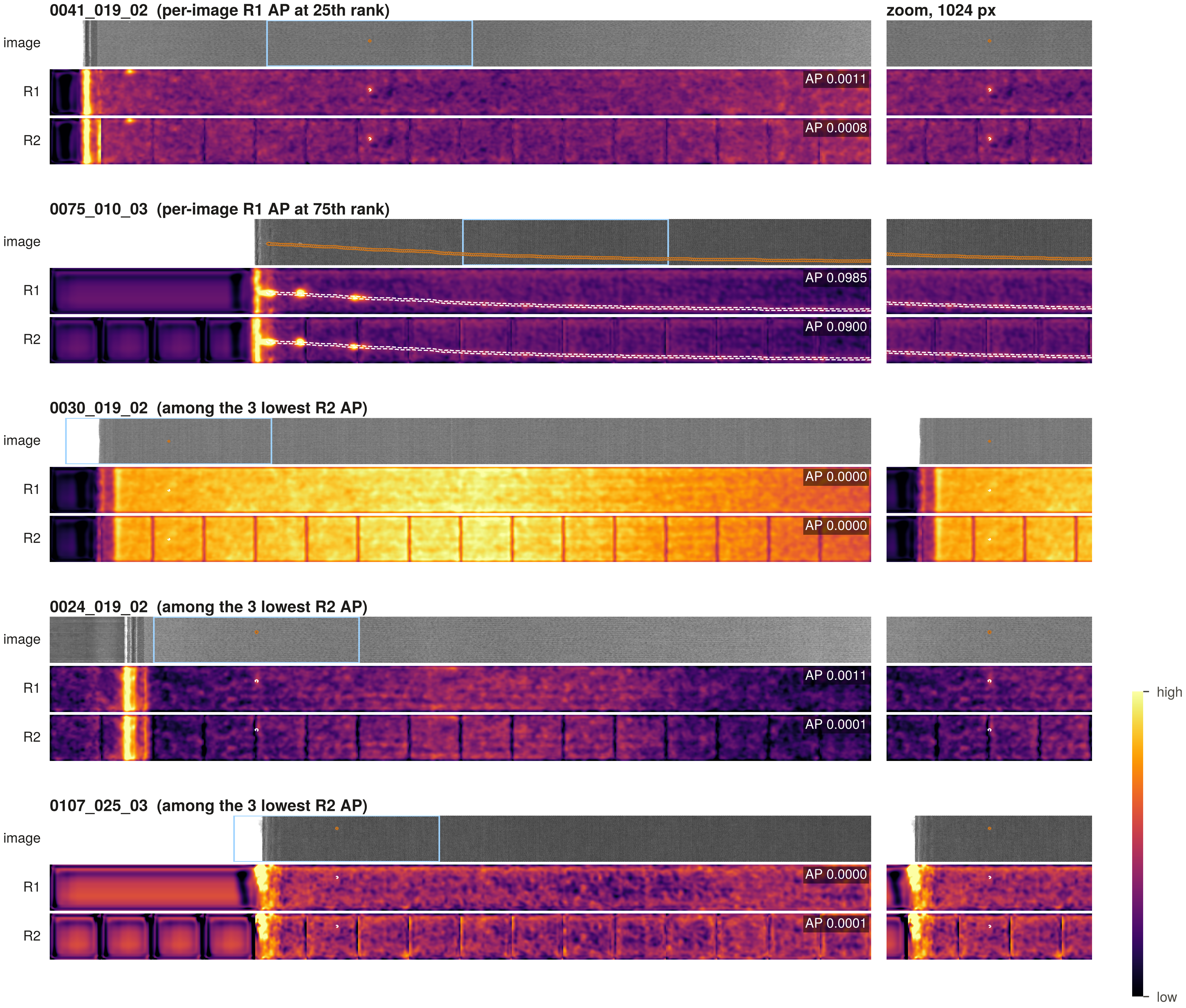}
\caption{Five AITEX strips at native
4096 × 256 resolution with a 1,024-pixel
zoom: two typical strips (25th and 75th
percentile of per-image R1 AP) and three
failures (lowest per-image R2 AP). Rows:
image with mask, R1 map, R2 map. Bright
bands at strip ends are saturated parts
of the original images. Q1 fit f0 banks
rebuilt on Kaggle; every printed AP is
the saved Q1 value and matched the
rebuilt value.}
\end{figure}

\hypertarget{practical-guidance-when-to-tile-what-it-costs-and-what-to-report}{%
\section{Practical guidance: when to
tile, what it costs, and what to
report}\label{practical-guidance-when-to-tile-what-it-costs-and-what-to-report}}

\hypertarget{when-tiling-helps-and-when-it-hurts}{%
\subsection{When tiling helps and when
it
hurts}\label{when-tiling-helps-and-when-it-hurts}}

Table 9 sets the RAW-FABRID results
beside OLP and the two scope datasets.
With one bank shared by both layouts,
tiling never raised WRN-50 accuracy at
dataset level by more than the 0.01
margin of Protocol 5; the one large
``gain'', for DINOv2, came from a
tile-fitted bank used on whole frames.

{\footnotesize\begin{longtable}[]{@{}>{\raggedright\arraybackslash}p{\dimexpr(\linewidth-8\tabcolsep)/4\relax}>{\raggedright\arraybackslash}p{\dimexpr(\linewidth-8\tabcolsep)/4\relax}>{\raggedright\arraybackslash}p{\dimexpr(\linewidth-8\tabcolsep)/4\relax}>{\raggedright\arraybackslash}p{\dimexpr(\linewidth-8\tabcolsep)/4\relax}@{}}
\toprule
\begin{minipage}[b]{0.22\columnwidth}\raggedright
Situation\strut
\end{minipage} &
\begin{minipage}[b]{0.22\columnwidth}\raggedright
What we measured\strut
\end{minipage} &
\begin{minipage}[b]{0.22\columnwidth}\raggedright
Effect of tiling\strut
\end{minipage} &
\begin{minipage}[b]{0.22\columnwidth}\raggedright
Evidence\strut
\end{minipage}\tabularnewline
\midrule
\endhead
\begin{minipage}[t]{0.22\columnwidth}\raggedright
RAW-FABRID: non-overlapping 256-px
tiles, large defects, shared bank\strut
\end{minipage} &
\begin{minipage}[t]{0.22\columnwidth}\raggedright
−0.024, all 7 rolls, stable over 5
refits\strut
\end{minipage} &
\begin{minipage}[t]{0.22\columnwidth}\raggedright
hurts\strut
\end{minipage} &
\begin{minipage}[t]{0.22\columnwidth}\raggedright
registered (Q1)\strut
\end{minipage}\tabularnewline
\begin{minipage}[t]{0.22\columnwidth}\raggedright
OLP: same design, 21 fabrics, slightly
overlapping grid\strut
\end{minipage} &
\begin{minipage}[t]{0.22\columnwidth}\raggedright
−0.011, 17 of 21 fabrics; never above
+0.007\strut
\end{minipage} &
\begin{minipage}[t]{0.22\columnwidth}\raggedright
hurts slightly or neutral\strut
\end{minipage} &
\begin{minipage}[t]{0.22\columnwidth}\raggedright
pre-registered exploratory\strut
\end{minipage}\tabularnewline
\begin{minipage}[t]{0.22\columnwidth}\raggedright
AITEX: tiny defects (median 95 px)\strut
\end{minipage} &
\begin{minipage}[t]{0.22\columnwidth}\raggedright
−0.0005\strut
\end{minipage} &
\begin{minipage}[t]{0.22\columnwidth}\raggedright
neutral\strut
\end{minipage} &
\begin{minipage}[t]{0.22\columnwidth}\raggedright
registered (Q1)\strut
\end{minipage}\tabularnewline
\begin{minipage}[t]{0.22\columnwidth}\raggedright
TSFabrics: overlapping tiles\strut
\end{minipage} &
\begin{minipage}[t]{0.22\columnwidth}\raggedright
−0.008, not stable to refits\strut
\end{minipage} &
\begin{minipage}[t]{0.22\columnwidth}\raggedright
small, unreliable\strut
\end{minipage} &
\begin{minipage}[t]{0.22\columnwidth}\raggedright
registered (Q1)\strut
\end{minipage}\tabularnewline
\begin{minipage}[t]{0.22\columnwidth}\raggedright
Larger tiles, same bank
(RAW-FABRID)\strut
\end{minipage} &
\begin{minipage}[t]{0.22\columnwidth}\raggedright
−0.050, −0.024, −0.010 at 128, 256, 512
px\strut
\end{minipage} &
\begin{minipage}[t]{0.22\columnwidth}\raggedright
larger tiles cost less\strut
\end{minipage} &
\begin{minipage}[t]{0.22\columnwidth}\raggedright
pre-registered exploratory (Q4)\strut
\end{minipage}\tabularnewline
\begin{minipage}[t]{0.22\columnwidth}\raggedright
DINOv2, tile-fitted bank used on whole
frames\strut
\end{minipage} &
\begin{minipage}[t]{0.22\columnwidth}\raggedright
apparent gain +0.207\strut
\end{minipage} &
\begin{minipage}[t]{0.22\columnwidth}\raggedright
bank mismatch\strut
\end{minipage} &
\begin{minipage}[t]{0.22\columnwidth}\raggedright
P5; Q4; E2\strut
\end{minipage}\tabularnewline
\begin{minipage}[t]{0.22\columnwidth}\raggedright
Each layout with its own bank\strut
\end{minipage} &
\begin{minipage}[t]{0.22\columnwidth}\raggedright
Q4 intervals all include zero; E2 and Q2
differ in both directions\strut
\end{minipage} &
\begin{minipage}[t]{0.22\columnwidth}\raggedright
depends on bank construction\strut
\end{minipage} &
\begin{minipage}[t]{0.22\columnwidth}\raggedright
Q2, Q4; E2\strut
\end{minipage}\tabularnewline
\begin{minipage}[t]{0.22\columnwidth}\raggedright
Whole frame downscaled to 256 × 256
(anomalib)\strut
\end{minipage} &
\begin{minipage}[t]{0.22\columnwidth}\raggedright
RAW-FABRID: −0.162 against tiles;
TSFabrics, AITEX: uncertain\strut
\end{minipage} &
\begin{minipage}[t]{0.22\columnwidth}\raggedright
tiles beat downscaling on RAW-FABRID
only\strut
\end{minipage} &
\begin{minipage}[t]{0.22\columnwidth}\raggedright
descriptive\strut
\end{minipage}\tabularnewline
\begin{minipage}[t]{0.22\columnwidth}\raggedright
Faint, large defects (TSFabrics C2,
C9)\strut
\end{minipage} &
\begin{minipage}[t]{0.22\columnwidth}\raggedright
native WRN-50 failed under both layouts;
coarser scales did better\strut
\end{minipage} &
\begin{minipage}[t]{0.22\columnwidth}\raggedright
scale and features matter more\strut
\end{minipage} &
\begin{minipage}[t]{0.22\columnwidth}\raggedright
descriptive\strut
\end{minipage}\tabularnewline
\bottomrule
\end{longtable}}

\emph{Table 9. When tiling helps and
when it hurts. Pixel AP (OLP:
fabric-pooled), tiled minus full frame.
Evidence status as in Table 1.}

From this we draw four rules.

\begin{enumerate}
\def\labelenumi{\arabic{enumi}.}
\tightlist
\item
  \textbf{With a CNN memory-bank
  detector, we found no reason to prefer
  tiling.} With one bank for both
  layouts, tiling lowered AP on
  RAW-FABRID and on most OLP fabrics and
  never raised it by more than 0.01 at
  dataset level, and it saved no time
  (Section 7.2). With a bank fitted on
  each layout, Q4 and E2 disagree in
  sign, so neither pipeline can be
  recommended on accuracy; the choice
  then rests on memory and cost.
\item
  \textbf{If memory forces tiling, use
  the largest tile that fits, and test
  the scale on your own defects.} The
  fixed-bank loss fell fivefold from 128
  to 512 pixels. On RAW-FABRID,
  downscaling the whole frame instead
  erased thin defects; on faint, large
  TSFabrics defects a coarser scale did
  better.
\item
  \textbf{Fit the bank on the layout
  used at inspection.} A bank fitted on
  one layout and used on another can
  create or hide a difference of 0.2 AP,
  as with DINOv2.
\item
  \textbf{Check that the detector and
  scale suit your defects before tuning
  the layout.} Where AP stayed low under
  both layouts (several OLP fabrics,
  TSFabrics C2 and C9), the layout
  hardly mattered.
\end{enumerate}

Rules 1 and 2 rest on Protocol 5 and Q1
and on pre-registered exploratory
results (Q4, OLP); the edge mechanism is
exploratory. Table S11 turns the rules
into eight checks with their evidence
and cost.

\hypertarget{what-tiling-costs}{%
\subsection{What tiling
costs}\label{what-tiling-costs}}

Table 10 collects the compute cost of
each layout from timings recorded during
the scoring runs; no run was repeated
for it.

{\footnotesize\begin{longtable}[]{@{}>{\raggedright\arraybackslash}p{\dimexpr(\linewidth-8\tabcolsep)/4\relax}>{\raggedright\arraybackslash}p{\dimexpr(\linewidth-8\tabcolsep)/4\relax}>{\raggedright\arraybackslash}p{\dimexpr(\linewidth-8\tabcolsep)/4\relax}>{\raggedright\arraybackslash}p{\dimexpr(\linewidth-8\tabcolsep)/4\relax}@{}}
\toprule
\begin{minipage}[b]{0.22\columnwidth}\raggedright
Cost item\strut
\end{minipage} &
\begin{minipage}[b]{0.22\columnwidth}\raggedright
Full frame (R1)\strut
\end{minipage} &
\begin{minipage}[b]{0.22\columnwidth}\raggedright
Tiled, 256 px (R2)\strut
\end{minipage} &
\begin{minipage}[b]{0.22\columnwidth}\raggedright
Setting\strut
\end{minipage}\tabularnewline
\midrule
\endhead
\begin{minipage}[t]{0.22\columnwidth}\raggedright
WRN-50 feature extraction, per frame
(peak tensor memory 0.11 GiB both
layouts)\strut
\end{minipage} &
\begin{minipage}[t]{0.22\columnwidth}\raggedright
1.19 s\strut
\end{minipage} &
\begin{minipage}[t]{0.22\columnwidth}\raggedright
1.15 s\strut
\end{minipage} &
\begin{minipage}[t]{0.22\columnwidth}\raggedright
RAW-FABRID 1792 × 1024, Apple M1
(MPS)\strut
\end{minipage}\tabularnewline
\begin{minipage}[t]{0.22\columnwidth}\raggedright
WRN-50 nearest-neighbour scoring, per
frame and bank\strut
\end{minipage} &
\begin{minipage}[t]{0.22\columnwidth}\raggedright
1.25 s\strut
\end{minipage} &
\begin{minipage}[t]{0.22\columnwidth}\raggedright
1.30 s\strut
\end{minipage} &
\begin{minipage}[t]{0.22\columnwidth}\raggedright
same\strut
\end{minipage}\tabularnewline
\begin{minipage}[t]{0.22\columnwidth}\raggedright
DINOv2 feature extraction, per
frame\strut
\end{minipage} &
\begin{minipage}[t]{0.22\columnwidth}\raggedright
3.84 s\strut
\end{minipage} &
\begin{minipage}[t]{0.22\columnwidth}\raggedright
1.29 s\strut
\end{minipage} &
\begin{minipage}[t]{0.22\columnwidth}\raggedright
same\strut
\end{minipage}\tabularnewline
\begin{minipage}[t]{0.22\columnwidth}\raggedright
DINOv2 scoring, per frame and bank\strut
\end{minipage} &
\begin{minipage}[t]{0.22\columnwidth}\raggedright
0.12 s\strut
\end{minipage} &
\begin{minipage}[t]{0.22\columnwidth}\raggedright
0.15 s\strut
\end{minipage} &
\begin{minipage}[t]{0.22\columnwidth}\raggedright
same\strut
\end{minipage}\tabularnewline
\begin{minipage}[t]{0.22\columnwidth}\raggedright
WRN-50, features plus 3 fits × 2
scorers, per image (median)\strut
\end{minipage} &
\begin{minipage}[t]{0.22\columnwidth}\raggedright
3.07 s\strut
\end{minipage} &
\begin{minipage}[t]{0.22\columnwidth}\raggedright
3.37 s (90 overlapping windows)\strut
\end{minipage} &
\begin{minipage}[t]{0.22\columnwidth}\raggedright
OLP 2448 × 2050, Tesla T4, 5,453 images;
both layouts use the tile-fitted
bank\strut
\end{minipage}\tabularnewline
\begin{minipage}[t]{0.22\columnwidth}\raggedright
WRN-50, all 5,453 OLP images\strut
\end{minipage} &
\begin{minipage}[t]{0.22\columnwidth}\raggedright
4.6 h\strut
\end{minipage} &
\begin{minipage}[t]{0.22\columnwidth}\raggedright
5.0 h\strut
\end{minipage} &
\begin{minipage}[t]{0.22\columnwidth}\raggedright
same\strut
\end{minipage}\tabularnewline
\begin{minipage}[t]{0.22\columnwidth}\raggedright
Bank fitting, WRN-50 (median of 21
banks)\strut
\end{minipage} &
\begin{minipage}[t]{0.22\columnwidth}\raggedright
67 s, bank fitted on full frames
(matched pipeline only)\strut
\end{minipage} &
\begin{minipage}[t]{0.22\columnwidth}\raggedright
108 s, bank fitted on 256-px tiles\strut
\end{minipage} &
\begin{minipage}[t]{0.22\columnwidth}\raggedright
RAW-FABRID, Apple M1 (Q4)\strut
\end{minipage}\tabularnewline
\begin{minipage}[t]{0.22\columnwidth}\raggedright
Bank fitting, DINOv2 (median of 21
banks)\strut
\end{minipage} &
\begin{minipage}[t]{0.22\columnwidth}\raggedright
94 s\strut
\end{minipage} &
\begin{minipage}[t]{0.22\columnwidth}\raggedright
112 s\strut
\end{minipage} &
\begin{minipage}[t]{0.22\columnwidth}\raggedright
same\strut
\end{minipage}\tabularnewline
\begin{minipage}[t]{0.22\columnwidth}\raggedright
DINOv2 on OLP frames\strut
\end{minipage} &
\begin{minipage}[t]{0.22\columnwidth}\raggedright
not run: projected to exceed the
available memory (about 25,700 tokens);
not attempted\strut
\end{minipage} &
\begin{minipage}[t]{0.22\columnwidth}\raggedright
not run\strut
\end{minipage} &
\begin{minipage}[t]{0.22\columnwidth}\raggedright
OLP protocol\strut
\end{minipage}\tabularnewline
\bottomrule
\end{longtable}}

\emph{Table 10. Compute cost by layout.
Per-image OLP times include map fusion
and histogramming for both scorers. Bank
fitting uses a fixed budget of 128,000
candidate features, so times reflect
window loading and coreset selection.}

For WRN-50, tiling bought nothing: times
were the same within 0.05 s on
RAW-FABRID, the OLP run took about 10\%
longer tiled (its overlapping grid
covers about 1.18 times the frame area),
and a full-frame bank was no slower to
build. For DINOv2 the trade-off is real:
full-frame features took about three
times as long, so tiling with a
tile-fitted bank is the practical
choice. Timings should be re-measured on
the target hardware.

\hypertarget{a-reporting-checklist-for-crop-tiling-and-memory-bank-choices}{%
\subsection{A reporting checklist for
crop, tiling and memory-bank
choices}\label{a-reporting-checklist-for-crop-tiling-and-memory-bank-choices}}

Each item in Table 11 moved a measured
score in this study and is cheap to
state; we suggest that high-resolution
anomaly-localization studies report all
of them.

{\footnotesize\begin{longtable}[]{@{}>{\raggedright\arraybackslash}p{\dimexpr(\linewidth-6\tabcolsep)/3\relax}>{\raggedright\arraybackslash}p{\dimexpr(\linewidth-6\tabcolsep)/3\relax}>{\raggedright\arraybackslash}p{\dimexpr(\linewidth-6\tabcolsep)/3\relax}@{}}
\toprule
\begin{minipage}[b]{0.30\columnwidth}\raggedright
\#\strut
\end{minipage} &
\begin{minipage}[b]{0.30\columnwidth}\raggedright
Report\strut
\end{minipage} &
\begin{minipage}[b]{0.30\columnwidth}\raggedright
Why it matters here\strut
\end{minipage}\tabularnewline
\midrule
\endhead
\begin{minipage}[t]{0.30\columnwidth}\raggedright
1\strut
\end{minipage} &
\begin{minipage}[t]{0.30\columnwidth}\raggedright
Native frame size and detector input
size (resize factor)\strut
\end{minipage} &
\begin{minipage}[t]{0.30\columnwidth}\raggedright
downscaling RAW-FABRID frames lost 0.162
AP against native tiles\strut
\end{minipage}\tabularnewline
\begin{minipage}[t]{0.30\columnwidth}\raggedright
2\strut
\end{minipage} &
\begin{minipage}[t]{0.30\columnwidth}\raggedright
Window rule (blind grid, overlap,
defect-aware crops) and what label
knowledge placed the windows\strut
\end{minipage} &
\begin{minipage}[t]{0.30\columnwidth}\raggedright
label-informed crops left 7.39\% of
defect pixels unseen\strut
\end{minipage}\tabularnewline
\begin{minipage}[t]{0.30\columnwidth}\raggedright
3\strut
\end{minipage} &
\begin{minipage}[t]{0.30\columnwidth}\raggedright
Share of marked defect pixels inside at
least one evaluated window\strut
\end{minipage} &
\begin{minipage}[t]{0.30\columnwidth}\raggedright
restoring coverage raised AP on every
roll\strut
\end{minipage}\tabularnewline
\begin{minipage}[t]{0.30\columnwidth}\raggedright
4\strut
\end{minipage} &
\begin{minipage}[t]{0.30\columnwidth}\raggedright
How tile outputs are fused, and the
counting unit (unique native pixels,
patches or images)\strut
\end{minipage} &
\begin{minipage}[t]{0.30\columnwidth}\raggedright
53\% of AITEX ``defect'' patches were
under 1\% defect\strut
\end{minipage}\tabularnewline
\begin{minipage}[t]{0.30\columnwidth}\raggedright
5\strut
\end{minipage} &
\begin{minipage}[t]{0.30\columnwidth}\raggedright
What the bank was fitted on: layout,
window size, images, selection method,
size\strut
\end{minipage} &
\begin{minipage}[t]{0.30\columnwidth}\raggedright
bank layout alone changed DINOv2's
result by 0.2 AP\strut
\end{minipage}\tabularnewline
\begin{minipage}[t]{0.30\columnwidth}\raggedright
6\strut
\end{minipage} &
\begin{minipage}[t]{0.30\columnwidth}\raggedright
Whether bank and test layouts match;
when layouts are compared, the
matched-pipeline result\strut
\end{minipage} &
\begin{minipage}[t]{0.30\columnwidth}\raggedright
fixed-bank and matched contrasts
differed in sign and size\strut
\end{minipage}\tabularnewline
\begin{minipage}[t]{0.30\columnwidth}\raggedright
7\strut
\end{minipage} &
\begin{minipage}[t]{0.30\columnwidth}\raggedright
Number of independent bank fits and the
spread between them\strut
\end{minipage} &
\begin{minipage}[t]{0.30\columnwidth}\raggedright
TSFabrics' single-fit result did not
survive five refits\strut
\end{minipage}\tabularnewline
\begin{minipage}[t]{0.30\columnwidth}\raggedright
8\strut
\end{minipage} &
\begin{minipage}[t]{0.30\columnwidth}\raggedright
Resampling unit for intervals and
whether units are independent
acquisitions\strut
\end{minipage} &
\begin{minipage}[t]{0.30\columnwidth}\raggedright
seven rolls give a smallest possible
sign-flip p of 0.016\strut
\end{minipage}\tabularnewline
\begin{minipage}[t]{0.30\columnwidth}\raggedright
9\strut
\end{minipage} &
\begin{minipage}[t]{0.30\columnwidth}\raggedright
Per-image AP beside pooled AP, and the
largest single image's share of defect
pixels\strut
\end{minipage} &
\begin{minipage}[t]{0.30\columnwidth}\raggedright
one AITEX strip held 48\% of defect
pixels\strut
\end{minipage}\tabularnewline
\begin{minipage}[t]{0.30\columnwidth}\raggedright
10\strut
\end{minipage} &
\begin{minipage}[t]{0.30\columnwidth}\raggedright
Time and memory per frame for each
layout, with the hardware\strut
\end{minipage} &
\begin{minipage}[t]{0.30\columnwidth}\raggedright
DINOv2 full-frame features took 3 times
as long\strut
\end{minipage}\tabularnewline
\begin{minipage}[t]{0.30\columnwidth}\raggedright
11\strut
\end{minipage} &
\begin{minipage}[t]{0.30\columnwidth}\raggedright
Which analyses were fixed before the
results and which were exploratory\strut
\end{minipage} &
\begin{minipage}[t]{0.30\columnwidth}\raggedright
several explanations here are post
hoc\strut
\end{minipage}\tabularnewline
\bottomrule
\end{longtable}}

\emph{Table 11. Reporting checklist for
high-resolution anomaly localization.
Items 1 to 6 are specific to crop,
tiling and bank choices; 7 to 11 apply
to any localization benchmark.}

\hypertarget{limitations}{%
\section{Limitations}\label{limitations}}

RAW-FABRID offers seven rolls of one
fabric construction under one
acquisition setup, and its
leave-one-roll-out banks share reference
material. Our detectors are our own
implementations; the off-the-shelf check
covers one library, one fit and default
settings. Intervals resample rolls,
strips, clusters or fabrics and, in Q1,
Q4 and OLP, bank fits, but not the
choice of datasets. Clean evaluation
sets are small, so we make no
false-alarm-rate claim. The tile-edge,
contrast and AITEX-strip analyses are
post hoc correlations, and the DINOv2
explanation does not separate image
context from token position or padding.
Matched-pipeline comparisons depend on
how the full-frame bank is built. Timing
comes from one laptop and one cloud GPU
type. The OLP fabrics are categories of
one dataset rather than independent
acquisitions, many have AP near zero,
and OLP tested only WRN-50 features with
a shared tile-fitted bank; per scan the
picture is more mixed.

\hypertarget{conclusion}{%
\section{Conclusion}\label{conclusion}}

How frames are cut and what the memory
bank is fitted on changed measured
defect localization by amounts
comparable to the choice of detector: on
RAW-FABRID, 0.022 to 0.032 AP for
coverage and 0.024 for tiling, against
0.047 between the two WRN-50 scorers,
and about 0.2 AP for a bank fitted on
the wrong layout. Tiling with a fixed
bank cost a WRN-50 detector AP on every
roll, stably across refits, mostly where
tile edges cut defects; on 21 OLP
fabrics it cost 0.011 AP on average.
With each bank fitted on its own layout,
the sign of the difference between the
tiled and full-frame pipelines depended
on how the full-frame bank was built,
and a transformer
detector's apparent tiling advantage
disappeared. For a CNN memory-bank
detector we found no reason to prefer
tiling; for a transformer detector,
tiling is a speed and memory measure,
best paired with a tile-fitted bank. The
label-only audit, the rules in Section 7
and the checklist in Table 11 let an
engineer check these choices on their
own line before trusting a benchmark
number.

\hypertarget{data-and-code-availability}{%
\section*{Data and code
availability}\label{data-and-code-availability}}
\addcontentsline{toc}{section}{Data and
code availability}

Protocols, manifests, code and analysis
files are available at
\url{https://github.com/Tinonturja/raw-fabrid-study}
and archived on Zenodo (version 1.1.0,
\url{https://doi.org/10.5281/zenodo.24968150};
the concept DOI
\url{https://doi.org/10.5281/zenodo.24459807}
resolves to the latest version).
Per-image score histograms with SHA-256
checksums are attached to GitHub
releases v1.0.1 (Protocol 5 analyses)
and v1.1.0 (revision analyses). The
revision protocol is registered at
\url{https://osf.io/3xhvj}. Source images are
available from their custodians under
their licences: RAW-FABRID (CC BY 4.0),
AITEX, TSFabrics, VisA (CC BY-NC-SA 4.0)
and OLP (CC BY-NC-SA 4.0).

\hypertarget{declaration-of-generative-ai-and-ai-assisted-technologies-in-the-writing-process}{%
\section*{Declaration of generative AI
and AI-assisted technologies in the
writing
process}\label{declaration-of-generative-ai-and-ai-assisted-technologies-in-the-writing-process}}
\addcontentsline{toc}{section}{Declaration
of generative AI and AI-assisted
technologies in the writing process}

During the preparation of this work the
authors used Claude (Anthropic) to help
draft and edit the manuscript text and
to check the reported analyses and
numbers against the result files. After
using this tool, the authors reviewed
and edited the content as needed and
take full responsibility for the content
of the publication.

\hypertarget{credit-authorship-contribution-statement}{%
\section*{CRediT authorship contribution
statement}\label{credit-authorship-contribution-statement}}
\addcontentsline{toc}{section}{CRediT
authorship contribution statement}

Tinon Turja Majumder: Conceptualization,
Methodology, Software, Investigation,
Formal analysis, Visualization, Writing
-- original draft. Mohammad Forhad
Hossain: Conceptualization (textile
domain knowledge and dataset selection),
Writing -- review and editing. Mohammad
Nurul Huda: Supervision, Writing --
review and editing.

\hypertarget{funding}{%
\section*{Funding}\label{funding}}
\addcontentsline{toc}{section}{Funding}

This research was funded by the
Institute for Advanced Research (IAR),
United International University,
Dhaka, Bangladesh.

\hypertarget{declaration-of-competing-interest}{%
\section*{Declaration of competing
interest}\label{declaration-of-competing-interest}}
\addcontentsline{toc}{section}{Declaration
of competing interest}

The authors declare no competing
interests.


\begin{thebibliography}{27}
\bibitem{r1} Roth K, Pemula L, Zepeda J, Schölkopf B,
Brox T, Gehler P. Towards Total Recall
in Industrial Anomaly Detection.
\emph{CVPR} (2022).
\url{https://doi.org/10.1109/CVPR52688.2022.01392}
\bibitem{r2} Pérez-Llorens R, Albero-Albero T,
Silvestre-Blanes J. A Dataset of Raw
Fabric Grayscale Images for Defect
Detection. \emph{Data} (2026).
\url{https://doi.org/10.3390/data11050116}
\bibitem{r3} Silvestre-Blanes J, Albero-Albero T,
Miralles I, Pérez-Llorens R, Moreno J. A
Public Fabric Database for Defect
Detection Methods and Results.
\emph{AUTEX Research Journal} (2019).
\url{https://doi.org/10.2478/aut-2019-0035}
\bibitem{r4} Ni Y-Q, Huang P-K, Wang W-J, Liang D,
Lin C-Y. TSFabrics: A Time-Series Fabric
Dataset for Real-Time Defect Detection
on Circular Knitting Machines.
\emph{Scientific Data} 13, 379 (2026).
\url{https://doi.org/10.1038/s41597-026-06748-9}
\bibitem{r5} Zou Y, Jeong J, Pemula L, Zhang D,
Dabeer O. SPot-the-Difference
Self-Supervised Pre-training for Anomaly
Detection and Segmentation. \emph{ECCV}
(2022). arXiv:2207.14315
\bibitem{r6} Rippel O, Zwinge C, Merhof D. Increasing
the Generalization of Supervised Fabric
Anomaly Detection Methods to Unseen
Fabrics. \emph{Sensors} (2022).
\url{https://doi.org/10.3390/s22134750}
\bibitem{r7} Pang G, Ding C, Shen C, van den Hengel
A. Explainable Deep Few-shot Anomaly
Detection with Deviation Networks.
arXiv:2108.00462 (2021).
\bibitem{r8} Ding C, Pang G, Shen C. Catching Both
Gray and Black Swans: Open-Set
Supervised Anomaly Detection.
\emph{CVPR} (2022).
\url{https://doi.org/10.1109/CVPR52688.2022.00724}
\bibitem{r9} Thomine S, Snoussi H. Distillation-based
fabric anomaly detection. \emph{Textile
Research Journal} (2023).
\url{https://doi.org/10.1177/00405175231206820}
\bibitem{r10} Carrilho R, Rashidunnabi M, Proença H.
LUSITANOv2: A Real-World Dataset for
Fabric Defect Detection in Active
Textile Production. \emph{Electronics}
(2026).
\url{https://doi.org/10.3390/electronics15194403}
\bibitem{r11} Zhu H. Position-Calibrated Dual Readout
for PatchCore-Based Tiled Fabric Anomaly
Inspection. Software repository, commit
37dc53b (2026).
\url{https://github.com/haoxuan-zhu/Position-Calibrated-Tiled-Fabric-Inspection}
\bibitem{r12} Cohen N, Hoshen Y. Sub-Image Anomaly
Detection with Deep Pyramid
Correspondences. arXiv:2005.02357
(2020).
\bibitem{r13} Defard T, Setkov A, Loesch A, Audigier
R. PaDiM: a Patch Distribution Modeling
Framework for Anomaly Detection and
Localization. arXiv:2011.08785 (2020).
\bibitem{r14} Bergmann P, Fauser M, Sattlegger D,
Steger C. MVTec AD: A Comprehensive
Real-World Dataset for Unsupervised
Anomaly Detection. \emph{CVPR} (2019).
\url{https://openaccess.thecvf.com/content_CVPR_2019/papers/Bergmann_MVTec_AD_--_A_Comprehensive_Real-World_Dataset_for_Unsupervised_Anomaly_CVPR_2019_paper.pdf}
\bibitem{r15} Rolih B, Ameln D, Vaidya A, Akcay S.
Divide and Conquer: High-Resolution
Industrial Anomaly Detection via Memory
Efficient Tiled Ensemble. \emph{CVPR
Workshops} (2024).
\url{https://doi.org/10.1109/CVPRW63382.2024.00391}
\bibitem{r16} Akyon FC, Altinuc SO, Temizel A. Slicing
Aided Hyper Inference and Fine-tuning
for Small Object Detection. \emph{IEEE
International Conference on Image
Processing (ICIP)} (2022).
\url{https://doi.org/10.1109/ICIP46576.2022.9897990}
\bibitem{r17} Zhang X, Xu M, Zhou X. Towards
High-Resolution Industrial Image Anomaly
Detection (HiAD). arXiv:2508.12931
(2025).
\bibitem{r18} Baitieva A, Bouaouni Y, Briot A, Ameln
D, Khalfaoui S, Akcay S. Beyond Academic
Benchmarks: Critical Analysis and Best
Practices for Visual Industrial Anomaly
Detection. \emph{CVPR Workshops (VAND)}
(2025). arXiv:2503.23451
\bibitem{r19} Hönel S, Nordqvist J. From Lab to
Factory: Pitfalls and Guidelines for
Self-/Unsupervised Defect Detection on
Low-Quality Industrial Images.
arXiv:2506.16890 (2025).
\bibitem{r20} Krassnig PJ, Gruber DP. ISP-AD: A
Large-Scale Real-World Dataset for
Advancing Industrial Anomaly Detection
with Synthetic and Real Defects.
arXiv:2503.04997 (2025).
\bibitem{r21} Bertoldo JPC, Ameln D, Vaidya A, Akcay
S. AUPIMO: Redefining Anomaly
Localization Benchmarks with High Speed
and Low Tolerance. \emph{BMVC} (2024).
arXiv:2401.01984
\bibitem{r22} Heckler-Kram L, Neudeck J-H, Scheler U,
König R, Steger C. The MVTec AD 2
Dataset: Advanced Scenarios for
Unsupervised Anomaly Detection.
\emph{International Journal of Computer
Vision} 134, 175 (2026).
\url{https://doi.org/10.1007/s11263-026-02743-0}
\bibitem{r23} Chae J, Wang R, Qin P. What Remains
Normal? Clean Images Miss Useful
Near-Defect Normal Patches for Anomaly
Detection. arXiv:2608.23299 (2026).
\bibitem{r24} Zagoruyko S, Komodakis N. Wide Residual
Networks. \emph{BMVC} (2016).
arXiv:1605.07146
\bibitem{r25} Oquab M, et al.~DINOv2: Learning Robust
Visual Features without Supervision.
\emph{Transactions on Machine Learning
Research} (2024). arXiv:2304.07193
\bibitem{r26} Damm S, Laszkiewicz M, Lederer J,
Fischer A. AnomalyDINO: Boosting
Patch-Based Few-Shot Anomaly Detection
with DINOv2. \emph{WACV} (2025).
arXiv:2405.14529
\bibitem{r27} Akcay S, Ameln D, Vaidya A, Lakshmanan
B, Ahuja N, Genc U. Anomalib: A Deep
Learning Library for Anomaly Detection.
\emph{IEEE International Conference on
Image Processing (ICIP)}, 1706-1710
(2022).
\url{https://doi.org/10.1109/ICIP46576.2022.9897283}
\end{thebibliography}
\end{document}

\section*{Supplementary material}
\textbf{Hidden evaluation choices in
high-resolution anomaly localization}

Tinon Turja Majumder, Mohammad Forhad
Hossain, Mohammad Nurul Huda

All AP values are whole-frame pixel AP
on native pixels unless stated.
``Exploratory'' marks analyses designed
after the results they follow were
known; ``pre-registered exploratory''
marks Q2 to Q4 and OLP, whose design was
fixed in the registered revision
protocol but which carry no decision
rule. OLP results are in Section S10.

\hypertarget{s1.-related-work-in-detail}{%
\section*{S1. Related work in
detail}\label{s1.-related-work-in-detail}}
\addcontentsline{toc}{section}{S1.
Related work in detail}

{\footnotesize\begin{longtable}[]{@{}>{\raggedright\arraybackslash}p{\dimexpr(\linewidth-8\tabcolsep)/4\relax}>{\raggedright\arraybackslash}p{\dimexpr(\linewidth-8\tabcolsep)/4\relax}>{\raggedright\arraybackslash}p{\dimexpr(\linewidth-8\tabcolsep)/4\relax}>{\raggedright\arraybackslash}p{\dimexpr(\linewidth-8\tabcolsep)/4\relax}@{}}
\toprule
\begin{minipage}[b]{0.22\columnwidth}\raggedright
Study\strut
\end{minipage} &
\begin{minipage}[b]{0.22\columnwidth}\raggedright
What it varies\strut
\end{minipage} &
\begin{minipage}[b]{0.22\columnwidth}\raggedright
Data\strut
\end{minipage} &
\begin{minipage}[b]{0.22\columnwidth}\raggedright
What this study adds\strut
\end{minipage}\tabularnewline
\midrule
\endhead
\begin{minipage}[t]{0.22\columnwidth}\raggedright
Rolih et al.~{[}15{]}\strut
\end{minipage} &
\begin{minipage}[t]{0.22\columnwidth}\raggedright
tiling, overlap, seams, single vs
ensemble\strut
\end{minipage} &
\begin{minipage}[t]{0.22\columnwidth}\raggedright
MVTec AD, VisA\strut
\end{minipage} &
\begin{minipage}[t]{0.22\columnwidth}\raggedright
released-crop audit; unique-pixel
grading; bank fitting\strut
\end{minipage}\tabularnewline
\begin{minipage}[t]{0.22\columnwidth}\raggedright
HiAD {[}17{]}\strut
\end{minipage} &
\begin{minipage}[t]{0.22\columnwidth}\raggedright
high-resolution inference; tiling vs
context\strut
\end{minipage} &
\begin{minipage}[t]{0.22\columnwidth}\raggedright
industrial images\strut
\end{minipage} &
\begin{minipage}[t]{0.22\columnwidth}\raggedright
cutting treated as part of the
measurement\strut
\end{minipage}\tabularnewline
\begin{minipage}[t]{0.22\columnwidth}\raggedright
Baitieva et al.~{[}18{]}\strut
\end{minipage} &
\begin{minipage}[t]{0.22\columnwidth}\raggedright
academic vs production data; no centre
crop\strut
\end{minipage} &
\begin{minipage}[t]{0.22\columnwidth}\raggedright
industrial benchmarks\strut
\end{minipage} &
\begin{minipage}[t]{0.22\columnwidth}\raggedright
label-informed released crops and their
coverage cost\strut
\end{minipage}\tabularnewline
\begin{minipage}[t]{0.22\columnwidth}\raggedright
AUPIMO {[}21{]}\strut
\end{minipage} &
\begin{minipage}[t]{0.22\columnwidth}\raggedright
per-image metric, low false-positive
tolerance\strut
\end{minipage} &
\begin{minipage}[t]{0.22\columnwidth}\raggedright
MVTec AD, VisA\strut
\end{minipage} &
\begin{minipage}[t]{0.22\columnwidth}\raggedright
counting unit varied with predictions
fixed\strut
\end{minipage}\tabularnewline
\begin{minipage}[t]{0.22\columnwidth}\raggedright
PCDR repository {[}11{]}\strut
\end{minipage} &
\begin{minipage}[t]{0.22\columnwidth}\raggedright
point position within fixed or shifted
grids\strut
\end{minipage} &
\begin{minipage}[t]{0.22\columnwidth}\raggedright
RAW-FABRID\strut
\end{minipage} &
\begin{minipage}[t]{0.22\columnwidth}\raggedright
coverage audit of released crops;
controlled repair\strut
\end{minipage}\tabularnewline
\begin{minipage}[t]{0.22\columnwidth}\raggedright
DevNet, DRA {[}7, 8{]}; {[}9{]}\strut
\end{minipage} &
\begin{minipage}[t]{0.22\columnwidth}\raggedright
detectors on AITEX 16-patch
relabelling\strut
\end{minipage} &
\begin{minipage}[t]{0.22\columnwidth}\raggedright
AITEX\strut
\end{minipage} &
\begin{minipage}[t]{0.22\columnwidth}\raggedright
label-only audit of that protocol\strut
\end{minipage}\tabularnewline
\begin{minipage}[t]{0.22\columnwidth}\raggedright
LUSITANOv2 {[}10{]}\strut
\end{minipage} &
\begin{minipage}[t]{0.22\columnwidth}\raggedright
resolution, cross-dataset transfer\strut
\end{minipage} &
\begin{minipage}[t]{0.22\columnwidth}\raggedright
production fabric\strut
\end{minipage} &
\begin{minipage}[t]{0.22\columnwidth}\raggedright
boundary and coverage effects
measured\strut
\end{minipage}\tabularnewline
\bottomrule
\end{longtable}}

\emph{Table S1. Closest related work.}

\hypertarget{s2.-label-only-audit-all-datasets}{%
\section*{S2. Label-only audit, all
datasets}\label{s2.-label-only-audit-all-datasets}}
\addcontentsline{toc}{section}{S2.
Label-only audit, all datasets}

{\footnotesize\begin{longtable}[]{@{}>{\raggedright\arraybackslash}p{\dimexpr(\linewidth-12\tabcolsep)/6\relax}>{\raggedright\arraybackslash}p{\dimexpr(\linewidth-12\tabcolsep)/6\relax}>{\raggedright\arraybackslash}p{\dimexpr(\linewidth-12\tabcolsep)/6\relax}>{\raggedright\arraybackslash}p{\dimexpr(\linewidth-12\tabcolsep)/6\relax}>{\raggedright\arraybackslash}p{\dimexpr(\linewidth-12\tabcolsep)/6\relax}>{\raggedright\arraybackslash}p{\dimexpr(\linewidth-12\tabcolsep)/6\relax}@{}}
\toprule
\begin{minipage}[b]{0.14\columnwidth}\raggedright
Measure\strut
\end{minipage} &
\begin{minipage}[b]{0.14\columnwidth}\raggedright
RAW-FABRID A (released)\strut
\end{minipage} &
\begin{minipage}[b]{0.14\columnwidth}\raggedright
RAW-FABRID B (grid)\strut
\end{minipage} &
\begin{minipage}[b]{0.14\columnwidth}\raggedright
AITEX B\strut
\end{minipage} &
\begin{minipage}[b]{0.14\columnwidth}\raggedright
VisA B\strut
\end{minipage} &
\begin{minipage}[b]{0.14\columnwidth}\raggedright
MVTec AD 2 Fabric B\strut
\end{minipage}\tabularnewline
\midrule
\endhead
\begin{minipage}[t]{0.14\columnwidth}\raggedright
Marked pixels never inside any
patch\strut
\end{minipage} &
\begin{minipage}[t]{0.14\columnwidth}\raggedright
7.39\%\strut
\end{minipage} &
\begin{minipage}[t]{0.14\columnwidth}\raggedright
0\%\strut
\end{minipage} &
\begin{minipage}[t]{0.14\columnwidth}\raggedright
0\%\strut
\end{minipage} &
\begin{minipage}[t]{0.14\columnwidth}\raggedright
0\%\strut
\end{minipage} &
\begin{minipage}[t]{0.14\columnwidth}\raggedright
0\%\strut
\end{minipage}\tabularnewline
\begin{minipage}[t]{0.14\columnwidth}\raggedright
Defect regions no patch shows
whole\strut
\end{minipage} &
\begin{minipage}[t]{0.14\columnwidth}\raggedright
19.4\%\strut
\end{minipage} &
\begin{minipage}[t]{0.14\columnwidth}\raggedright
41.0\%\strut
\end{minipage} &
\begin{minipage}[t]{0.14\columnwidth}\raggedright
12.0\%\strut
\end{minipage} &
\begin{minipage}[t]{0.14\columnwidth}\raggedright
23.0\%\strut
\end{minipage} &
\begin{minipage}[t]{0.14\columnwidth}\raggedright
28.1\%\strut
\end{minipage}\tabularnewline
\begin{minipage}[t]{0.14\columnwidth}\raggedright
``Defect'' patches under 1\%
defect\strut
\end{minipage} &
\begin{minipage}[t]{0.14\columnwidth}\raggedright
22.1\%\strut
\end{minipage} &
\begin{minipage}[t]{0.14\columnwidth}\raggedright
24.6\%\strut
\end{minipage} &
\begin{minipage}[t]{0.14\columnwidth}\raggedright
53.0\%\strut
\end{minipage} &
\begin{minipage}[t]{0.14\columnwidth}\raggedright
34.0\%\strut
\end{minipage} &
\begin{minipage}[t]{0.14\columnwidth}\raggedright
44.6\%\strut
\end{minipage}\tabularnewline
\begin{minipage}[t]{0.14\columnwidth}\raggedright
Median defect share of a ``defect''
patch\strut
\end{minipage} &
\begin{minipage}[t]{0.14\columnwidth}\raggedright
4.0\%\strut
\end{minipage} &
\begin{minipage}[t]{0.14\columnwidth}\raggedright
3.5\%\strut
\end{minipage} &
\begin{minipage}[t]{0.14\columnwidth}\raggedright
0.8\%\strut
\end{minipage} &
\begin{minipage}[t]{0.14\columnwidth}\raggedright
2.3\%\strut
\end{minipage} &
\begin{minipage}[t]{0.14\columnwidth}\raggedright
1.7\%\strut
\end{minipage}\tabularnewline
\bottomrule
\end{longtable}}

\emph{Table S2. Label-only audit on all datasets, no detector involved. A: released (defect-aware) crops; B: blind 256-pixel grid. A patch is ``defect'' if it holds at least one marked pixel; regions are 8-connected.}

AITEX guided crops (floor-division
centring) missed 150 of 485,027 marked
pixels (0.031\%). On VisA and MVTec AD 2
Fabric the defect-aware rule tested left
no marked pixel uncovered, because their
grids already overlap.

\textbf{Fragmentation (8-connected
regions).} Of regions that fit a
256-pixel window, the blind grid split
6.1\% on AITEX (10 of 164), 27.2\% on
RAW-FABRID and 21.2\% on VisA; split
regions carried 23\%, 44\% and 74\% of
the fitting defect pixels. Released
RAW-FABRID crops split 2.7\% but left
six fitting regions unseen.

\begin{figure}
\centering
\includegraphics[width=0.95\textwidth,height=0.45\textheight,keepaspectratio]{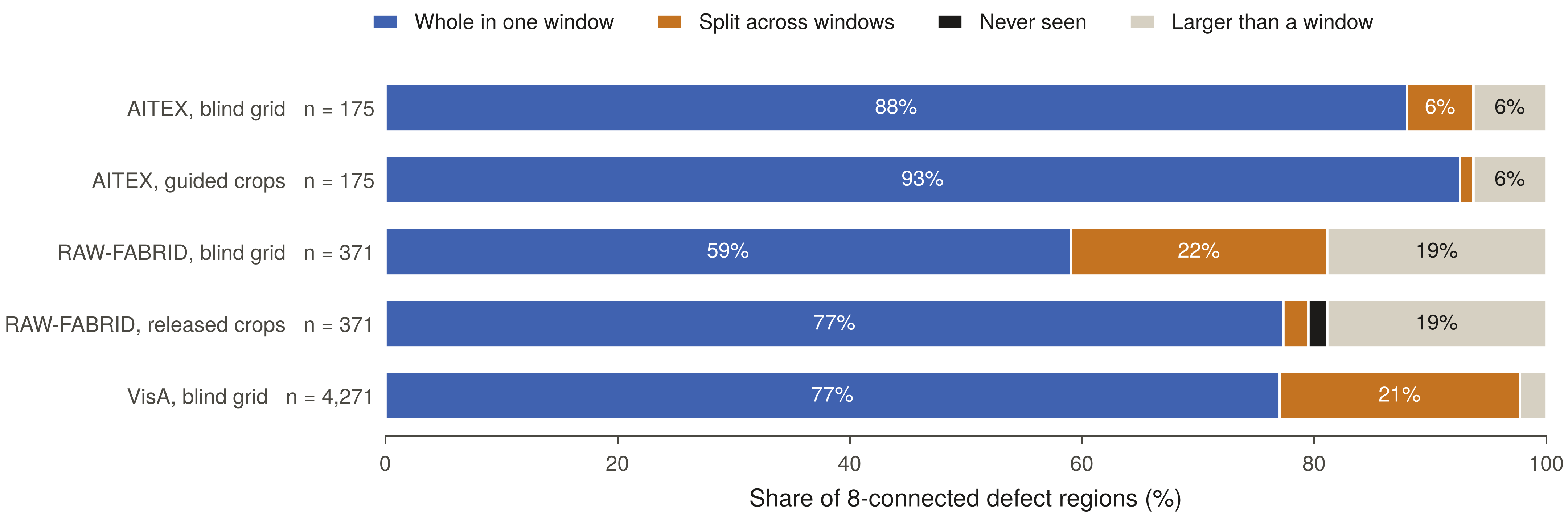}
\caption{What each layout does to the
8-connected defect regions (label-only).
``Split'': seen in part but never whole
in one window. ``Never seen'': no window
covers any of it. ``Larger than a
window'': cannot fit in one 256-pixel
window. Bars are shares of all regions;
split shares among regions that fit are
given in the text above (22\% of all
RAW-FABRID regions is 27.2\% of those
that fit).}
\end{figure}

\hypertarget{s3.-coverage-controls-on-raw-fabrid}{%
\section*{S3. Coverage controls on
RAW-FABRID}\label{s3.-coverage-controls-on-raw-fabrid}}
\addcontentsline{toc}{section}{S3.
Coverage controls on RAW-FABRID}

{\footnotesize\begin{longtable}[]{@{}>{\raggedright\arraybackslash}p{\dimexpr(\linewidth-8\tabcolsep)/4\relax}>{\raggedright\arraybackslash}p{\dimexpr(\linewidth-8\tabcolsep)/4\relax}>{\raggedright\arraybackslash}p{\dimexpr(\linewidth-8\tabcolsep)/4\relax}>{\raggedright\arraybackslash}p{\dimexpr(\linewidth-8\tabcolsep)/4\relax}@{}}
\toprule
\begin{minipage}[b]{0.22\columnwidth}\raggedright
Layout\strut
\end{minipage} &
\begin{minipage}[b]{0.22\columnwidth}\raggedright
Original R18\strut
\end{minipage} &
\begin{minipage}[b]{0.22\columnwidth}\raggedright
R18 native\strut
\end{minipage} &
\begin{minipage}[b]{0.22\columnwidth}\raggedright
WRN-50\strut
\end{minipage}\tabularnewline
\midrule
\endhead
\begin{minipage}[t]{0.22\columnwidth}\raggedright
Released (28 windows)\strut
\end{minipage} &
\begin{minipage}[t]{0.22\columnwidth}\raggedright
0.1731\strut
\end{minipage} &
\begin{minipage}[t]{0.22\columnwidth}\raggedright
0.2620\strut
\end{minipage} &
\begin{minipage}[t]{0.22\columnwidth}\raggedright
0.3063\strut
\end{minipage}\tabularnewline
\begin{minipage}[t]{0.22\columnwidth}\raggedright
Fixed grid (28)\strut
\end{minipage} &
\begin{minipage}[t]{0.22\columnwidth}\raggedright
0.1727\strut
\end{minipage} &
\begin{minipage}[t]{0.22\columnwidth}\raggedright
0.2782\strut
\end{minipage} &
\begin{minipage}[t]{0.22\columnwidth}\raggedright
0.3169\strut
\end{minipage}\tabularnewline
\begin{minipage}[t]{0.22\columnwidth}\raggedright
Gap-fill (28 + 2.05, roll mean)\strut
\end{minipage} &
\begin{minipage}[t]{0.22\columnwidth}\raggedright
0.1947\strut
\end{minipage} &
\begin{minipage}[t]{0.22\columnwidth}\raggedright
0.2941\strut
\end{minipage} &
\begin{minipage}[t]{0.22\columnwidth}\raggedright
0.3359\strut
\end{minipage}\tabularnewline
\begin{minipage}[t]{0.22\columnwidth}\raggedright
N: released + nearby extra looks\strut
\end{minipage} &
\begin{minipage}[t]{0.22\columnwidth}\raggedright
0.1759\strut
\end{minipage} &
\begin{minipage}[t]{0.22\columnwidth}\raggedright
0.2662\strut
\end{minipage} &
\begin{minipage}[t]{0.22\columnwidth}\raggedright
0.3090\strut
\end{minipage}\tabularnewline
\begin{minipage}[t]{0.22\columnwidth}\raggedright
U: released + random extra looks\strut
\end{minipage} &
\begin{minipage}[t]{0.22\columnwidth}\raggedright
0.1743\strut
\end{minipage} &
\begin{minipage}[t]{0.22\columnwidth}\raggedright
0.2635\strut
\end{minipage} &
\begin{minipage}[t]{0.22\columnwidth}\raggedright
0.3075\strut
\end{minipage}\tabularnewline
\begin{minipage}[t]{0.22\columnwidth}\raggedright
Overlapping scan (91)\strut
\end{minipage} &
\begin{minipage}[t]{0.22\columnwidth}\raggedright
n/a\strut
\end{minipage} &
\begin{minipage}[t]{0.22\columnwidth}\raggedright
0.2921\strut
\end{minipage} &
\begin{minipage}[t]{0.22\columnwidth}\raggedright
0.3307\strut
\end{minipage}\tabularnewline
\bottomrule
\end{longtable}}

\emph{Table S3. Mean of seven held-out
rolls.}

Control M revisited 96.1\% of gap-fill's
seen defect pixels on average (lowest
roll 87.0\%); on already-seen pixels
alone gap-fill and M no longer differed
significantly (+0.0026, p = 0.30;
+0.0036, p = 0.063). A label-free second
pass of seven score-selected windows
beat seven random windows by +0.0084 and
+0.0097 (p = 0.016 and 0.031); with two
windows it did not meet the pre-declared
margin.

\hypertarget{s4.-protocol-5-contrasts-on-all-datasets-and-e1e2}{%
\section*{S4. Protocol 5 contrasts on
all datasets, and
E1/E2}\label{s4.-protocol-5-contrasts-on-all-datasets-and-e1e2}}
\addcontentsline{toc}{section}{S4.
Protocol 5 contrasts on all datasets,
and E1/E2}

{\footnotesize\begin{longtable}[]{@{}>{\raggedright\arraybackslash}p{\dimexpr(\linewidth-8\tabcolsep)/4\relax}>{\raggedright\arraybackslash}p{\dimexpr(\linewidth-8\tabcolsep)/4\relax}>{\raggedright\arraybackslash}p{\dimexpr(\linewidth-8\tabcolsep)/4\relax}>{\raggedright\arraybackslash}p{\dimexpr(\linewidth-8\tabcolsep)/4\relax}@{}}
\toprule
\begin{minipage}[b]{0.22\columnwidth}\raggedright
Dataset\strut
\end{minipage} &
\begin{minipage}[b]{0.22\columnwidth}\raggedright
PatchCore-style R2 − R1\strut
\end{minipage} &
\begin{minipage}[b]{0.22\columnwidth}\raggedright
Shared Gaussian\strut
\end{minipage} &
\begin{minipage}[b]{0.22\columnwidth}\raggedright
DINOv2\strut
\end{minipage}\tabularnewline
\midrule
\endhead
\begin{minipage}[t]{0.22\columnwidth}\raggedright
RAW-FABRID (7 rolls)\strut
\end{minipage} &
\begin{minipage}[t]{0.22\columnwidth}\raggedright
−0.0282 (−0.0422, −0.0185)\strut
\end{minipage} &
\begin{minipage}[t]{0.22\columnwidth}\raggedright
−0.0195 (−0.0293, −0.0114)\strut
\end{minipage} &
\begin{minipage}[t]{0.22\columnwidth}\raggedright
+0.2068 (+0.1104, +0.3144)\strut
\end{minipage}\tabularnewline
\begin{minipage}[t]{0.22\columnwidth}\raggedright
VisA (12 categories)\strut
\end{minipage} &
\begin{minipage}[t]{0.22\columnwidth}\raggedright
−0.0268 (−0.0310, −0.0230)\strut
\end{minipage} &
\begin{minipage}[t]{0.22\columnwidth}\raggedright
−0.0182 (−0.0213, −0.0155)\strut
\end{minipage} &
\begin{minipage}[t]{0.22\columnwidth}\raggedright
+0.2043 (+0.1830, +0.2258)\strut
\end{minipage}\tabularnewline
\begin{minipage}[t]{0.22\columnwidth}\raggedright
TSFabrics (7 clusters)\strut
\end{minipage} &
\begin{minipage}[t]{0.22\columnwidth}\raggedright
−0.0112 (−0.0199, −0.0011)\strut
\end{minipage} &
\begin{minipage}[t]{0.22\columnwidth}\raggedright
−0.0102 (−0.0191, −0.0007)\strut
\end{minipage} &
\begin{minipage}[t]{0.22\columnwidth}\raggedright
+0.1868 (+0.1090, +0.3068)\strut
\end{minipage}\tabularnewline
\begin{minipage}[t]{0.22\columnwidth}\raggedright
AITEX (pooled strips)\strut
\end{minipage} &
\begin{minipage}[t]{0.22\columnwidth}\raggedright
−0.0003 (−0.0025, +0.0010)\strut
\end{minipage} &
\begin{minipage}[t]{0.22\columnwidth}\raggedright
−0.0008 (−0.0029, −0.0002)\strut
\end{minipage} &
\begin{minipage}[t]{0.22\columnwidth}\raggedright
−0.0171 (−0.0474, +0.0768)\strut
\end{minipage}\tabularnewline
\begin{minipage}[t]{0.22\columnwidth}\raggedright
MVTec AD 2 Fabric (secondary)\strut
\end{minipage} &
\begin{minipage}[t]{0.22\columnwidth}\raggedright
−0.0023 (no interval claim)\strut
\end{minipage} &
\begin{minipage}[t]{0.22\columnwidth}\raggedright
−0.0031\strut
\end{minipage} &
\begin{minipage}[t]{0.22\columnwidth}\raggedright
+0.0212\strut
\end{minipage}\tabularnewline
\bottomrule
\end{longtable}}

\emph{Table S4. Protocol 5 (single fit,
frozen rule). Intervals as in Section
4.4 of the main text.}

{\footnotesize\begin{longtable}[]{@{}>{\raggedright\arraybackslash}p{\dimexpr(\linewidth-10\tabcolsep)/5\relax}>{\raggedright\arraybackslash}p{\dimexpr(\linewidth-10\tabcolsep)/5\relax}>{\raggedright\arraybackslash}p{\dimexpr(\linewidth-10\tabcolsep)/5\relax}>{\raggedright\arraybackslash}p{\dimexpr(\linewidth-10\tabcolsep)/5\relax}>{\raggedright\arraybackslash}p{\dimexpr(\linewidth-10\tabcolsep)/5\relax}@{}}
\toprule
\begin{minipage}[b]{0.17\columnwidth}\raggedright
AITEX, Protocol 5\strut
\end{minipage} &
\begin{minipage}[b]{0.17\columnwidth}\raggedright
R1 native\strut
\end{minipage} &
\begin{minipage}[b]{0.17\columnwidth}\raggedright
R2 tiled\strut
\end{minipage} &
\begin{minipage}[b]{0.17\columnwidth}\raggedright
A guided crops\strut
\end{minipage} &
\begin{minipage}[b]{0.17\columnwidth}\raggedright
C4 ×4 downscale\strut
\end{minipage}\tabularnewline
\midrule
\endhead
\begin{minipage}[t]{0.17\columnwidth}\raggedright
PatchCore-style\strut
\end{minipage} &
\begin{minipage}[t]{0.17\columnwidth}\raggedright
0.0363\strut
\end{minipage} &
\begin{minipage}[t]{0.17\columnwidth}\raggedright
0.0360\strut
\end{minipage} &
\begin{minipage}[t]{0.17\columnwidth}\raggedright
0.0368\strut
\end{minipage} &
\begin{minipage}[t]{0.17\columnwidth}\raggedright
0.0273\strut
\end{minipage}\tabularnewline
\begin{minipage}[t]{0.17\columnwidth}\raggedright
Shared Gaussian\strut
\end{minipage} &
\begin{minipage}[t]{0.17\columnwidth}\raggedright
0.0265\strut
\end{minipage} &
\begin{minipage}[t]{0.17\columnwidth}\raggedright
0.0257\strut
\end{minipage} &
\begin{minipage}[t]{0.17\columnwidth}\raggedright
0.0264\strut
\end{minipage} &
\begin{minipage}[t]{0.17\columnwidth}\raggedright
0.0555\strut
\end{minipage}\tabularnewline
\begin{minipage}[t]{0.17\columnwidth}\raggedright
DINOv2-token kNN\strut
\end{minipage} &
\begin{minipage}[t]{0.17\columnwidth}\raggedright
0.2147\strut
\end{minipage} &
\begin{minipage}[t]{0.17\columnwidth}\raggedright
0.1976\strut
\end{minipage} &
\begin{minipage}[t]{0.17\columnwidth}\raggedright
0.1788\strut
\end{minipage} &
\begin{minipage}[t]{0.17\columnwidth}\raggedright
0.0223\strut
\end{minipage}\tabularnewline
\bottomrule
\end{longtable}}

\emph{Table S4b. AITEX absolute AP, 134
test strips.}

\textbf{E1 (exploratory, six VisA
categories, 240 images).} A DINOv2 bank
built from whole frames raised
native-frame macro AP from 0.092 to
0.477 (+0.385, 0.337 to 0.438). With
matched banks AP rose with window size
(0.256, 0.329, 0.373, 0.477 at 256, 512,
768 px and full frame). (Figure S2).

\textbf{E2 (exploratory, paired 2 × 2,
RAW-FABRID and 12 VisA categories, three
seeds).} Full-frame bank effect on
DINOv2 native AP: +0.131 (0.106 to
0.160) on RAW-FABRID, +0.223 (0.198 to
0.256) on VisA. WRN-50 matched layout
(full frame with full-frame bank minus
tiles with tile bank): +0.024 (0.017 to
0.035) on RAW-FABRID, +0.083 on VisA.
(Figure S3). Detector rankings under
each layout are in Figure S4.

\begin{figure}
\centering
\includegraphics[width=0.95\textwidth,height=0.45\textheight,keepaspectratio]{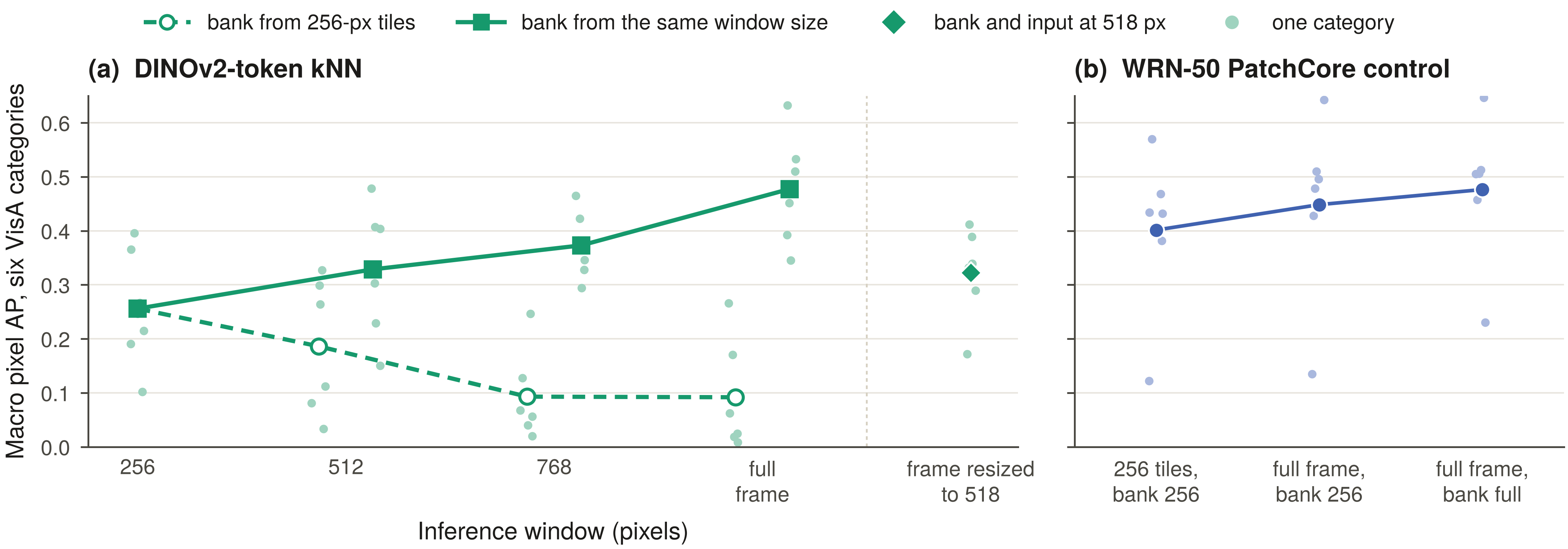}
\caption{Analysis E1 on six VisA
categories (240 test images). (a)
DINOv2-token kNN: macro pixel AP against
the inference window, with the bank
built from 256-pixel tiles (open
circles, dashed) or from windows of the
input's size (filled squares); the
diamond is bank and input both resized
to 518 pixels. (b) WRN-50 PatchCore
control. Large markers are macro means;
small dots are categories. Banks are
seeded random subsamples of 10,240
normal vectors. Exploratory.}
\end{figure}

\begin{figure}
\centering
\includegraphics[width=0.95\textwidth,height=0.45\textheight,keepaspectratio]{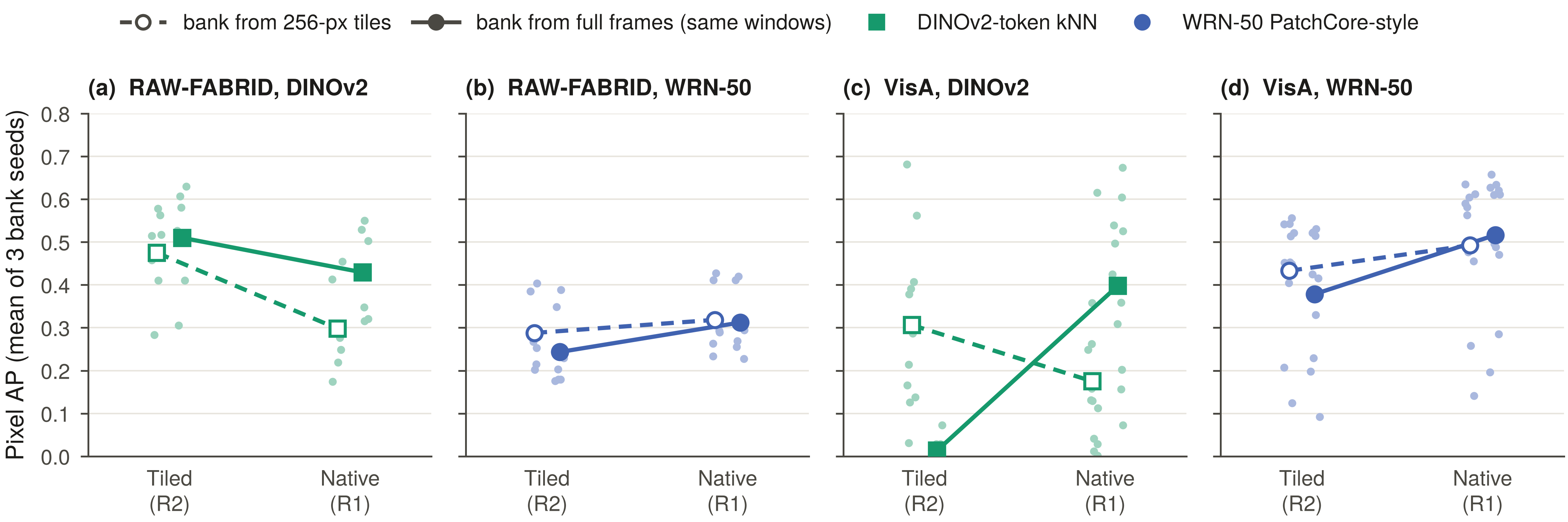}
\caption{Analysis E2: memory-bank origin
crossed with inference layout, with both
banks built from the same reference
windows. Open markers and dashed lines:
bank from features of 256-pixel tiles;
filled markers and solid lines: bank
from features computed on the whole
source image, kept only inside the same
windows. Squares: DINOv2-token kNN;
circles: WRN-50 PatchCore-style. Large
markers are means over units (7
RAW-FABRID rolls, 12 VisA categories);
small dots are units. AP is averaged
over three bank seeds; banks are seeded
random subsamples of 10,240 vectors, so
absolute values are not comparable with
the main-text tables. Exploratory.}
\end{figure}

\begin{figure}
\centering
\includegraphics[width=0.95\textwidth,height=0.45\textheight,keepaspectratio]{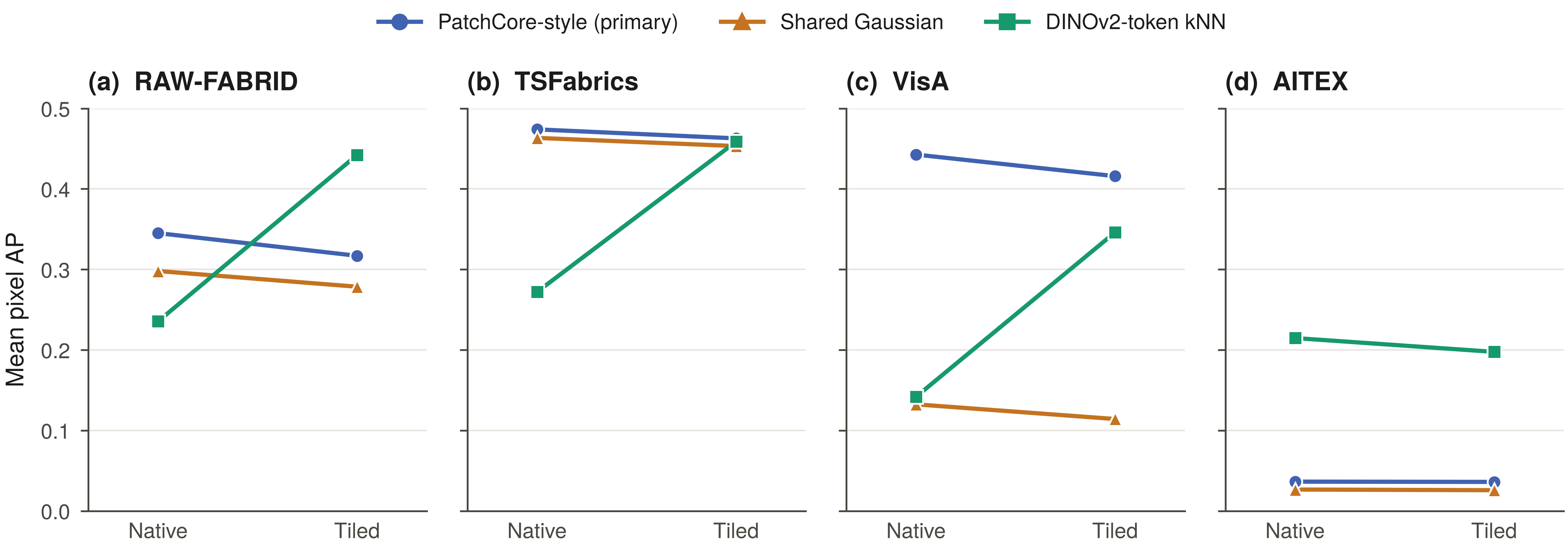}
\caption{Mean pixel AP of each detector
under native full-frame (R1) and tiled
(R2) prediction. Crossing lines show a
change in detector order. All panels
share one y axis starting at zero.
Exploratory.}
\end{figure}

\hypertarget{s5.-q1-bank-refits-per-unit}{%
\section*{S5. Q1 bank refits, per
unit}\label{s5.-q1-bank-refits-per-unit}}
\addcontentsline{toc}{section}{S5. Q1
bank refits, per unit}

{\footnotesize\begin{longtable}[]{@{}>{\raggedright\arraybackslash}p{\dimexpr(\linewidth-6\tabcolsep)/3\relax}>{\raggedright\arraybackslash}p{\dimexpr(\linewidth-6\tabcolsep)/3\relax}>{\raggedright\arraybackslash}p{\dimexpr(\linewidth-6\tabcolsep)/3\relax}@{}}
\toprule
\begin{minipage}[b]{0.30\columnwidth}\raggedright
Unit\strut
\end{minipage} &
\begin{minipage}[b]{0.30\columnwidth}\raggedright
PatchCore-style fit mean\strut
\end{minipage} &
\begin{minipage}[b]{0.30\columnwidth}\raggedright
Shared Gaussian fit mean\strut
\end{minipage}\tabularnewline
\midrule
\endhead
\begin{minipage}[t]{0.30\columnwidth}\raggedright
Rollo1A\strut
\end{minipage} &
\begin{minipage}[t]{0.30\columnwidth}\raggedright
−0.0132\strut
\end{minipage} &
\begin{minipage}[t]{0.30\columnwidth}\raggedright
−0.0044\strut
\end{minipage}\tabularnewline
\begin{minipage}[t]{0.30\columnwidth}\raggedright
Rollo2A\strut
\end{minipage} &
\begin{minipage}[t]{0.30\columnwidth}\raggedright
−0.0132\strut
\end{minipage} &
\begin{minipage}[t]{0.30\columnwidth}\raggedright
−0.0134\strut
\end{minipage}\tabularnewline
\begin{minipage}[t]{0.30\columnwidth}\raggedright
Rollo3A\strut
\end{minipage} &
\begin{minipage}[t]{0.30\columnwidth}\raggedright
−0.0255\strut
\end{minipage} &
\begin{minipage}[t]{0.30\columnwidth}\raggedright
−0.0122\strut
\end{minipage}\tabularnewline
\begin{minipage}[t]{0.30\columnwidth}\raggedright
Rollo4A\strut
\end{minipage} &
\begin{minipage}[t]{0.30\columnwidth}\raggedright
−0.0194\strut
\end{minipage} &
\begin{minipage}[t]{0.30\columnwidth}\raggedright
−0.0163\strut
\end{minipage}\tabularnewline
\begin{minipage}[t]{0.30\columnwidth}\raggedright
Rollo5A\strut
\end{minipage} &
\begin{minipage}[t]{0.30\columnwidth}\raggedright
−0.0165\strut
\end{minipage} &
\begin{minipage}[t]{0.30\columnwidth}\raggedright
−0.0172\strut
\end{minipage}\tabularnewline
\begin{minipage}[t]{0.30\columnwidth}\raggedright
Rollo6A\strut
\end{minipage} &
\begin{minipage}[t]{0.30\columnwidth}\raggedright
−0.0217\strut
\end{minipage} &
\begin{minipage}[t]{0.30\columnwidth}\raggedright
−0.0260\strut
\end{minipage}\tabularnewline
\begin{minipage}[t]{0.30\columnwidth}\raggedright
Rollo7A\strut
\end{minipage} &
\begin{minipage}[t]{0.30\columnwidth}\raggedright
−0.0569\strut
\end{minipage} &
\begin{minipage}[t]{0.30\columnwidth}\raggedright
−0.0469\strut
\end{minipage}\tabularnewline
\begin{minipage}[t]{0.30\columnwidth}\raggedright
\textbf{RAW-FABRID}\strut
\end{minipage} &
\begin{minipage}[t]{0.30\columnwidth}\raggedright
\textbf{−0.0238 (−0.0352,
−0.0158)}\strut
\end{minipage} &
\begin{minipage}[t]{0.30\columnwidth}\raggedright
\textbf{−0.0195 (−0.0292,
−0.0113)}\strut
\end{minipage}\tabularnewline
\begin{minipage}[t]{0.30\columnwidth}\raggedright
TSFabrics C1\strut
\end{minipage} &
\begin{minipage}[t]{0.30\columnwidth}\raggedright
−0.0259\strut
\end{minipage} &
\begin{minipage}[t]{0.30\columnwidth}\raggedright
−0.0219\strut
\end{minipage}\tabularnewline
\begin{minipage}[t]{0.30\columnwidth}\raggedright
C2\strut
\end{minipage} &
\begin{minipage}[t]{0.30\columnwidth}\raggedright
−0.0155\strut
\end{minipage} &
\begin{minipage}[t]{0.30\columnwidth}\raggedright
−0.0271\strut
\end{minipage}\tabularnewline
\begin{minipage}[t]{0.30\columnwidth}\raggedright
C4\strut
\end{minipage} &
\begin{minipage}[t]{0.30\columnwidth}\raggedright
−0.0014\strut
\end{minipage} &
\begin{minipage}[t]{0.30\columnwidth}\raggedright
+0.0085\strut
\end{minipage}\tabularnewline
\begin{minipage}[t]{0.30\columnwidth}\raggedright
C5\strut
\end{minipage} &
\begin{minipage}[t]{0.30\columnwidth}\raggedright
+0.0160\strut
\end{minipage} &
\begin{minipage}[t]{0.30\columnwidth}\raggedright
−0.0008\strut
\end{minipage}\tabularnewline
\begin{minipage}[t]{0.30\columnwidth}\raggedright
C6\strut
\end{minipage} &
\begin{minipage}[t]{0.30\columnwidth}\raggedright
−0.0165\strut
\end{minipage} &
\begin{minipage}[t]{0.30\columnwidth}\raggedright
−0.0100\strut
\end{minipage}\tabularnewline
\begin{minipage}[t]{0.30\columnwidth}\raggedright
C7\strut
\end{minipage} &
\begin{minipage}[t]{0.30\columnwidth}\raggedright
−0.0142\strut
\end{minipage} &
\begin{minipage}[t]{0.30\columnwidth}\raggedright
−0.0189\strut
\end{minipage}\tabularnewline
\begin{minipage}[t]{0.30\columnwidth}\raggedright
C9\strut
\end{minipage} &
\begin{minipage}[t]{0.30\columnwidth}\raggedright
−0.0015\strut
\end{minipage} &
\begin{minipage}[t]{0.30\columnwidth}\raggedright
−0.0013\strut
\end{minipage}\tabularnewline
\begin{minipage}[t]{0.30\columnwidth}\raggedright
\textbf{TSFabrics}\strut
\end{minipage} &
\begin{minipage}[t]{0.30\columnwidth}\raggedright
\textbf{−0.0084 (−0.0175, +0.0017); p =
0.14}\strut
\end{minipage} &
\begin{minipage}[t]{0.30\columnwidth}\raggedright
\textbf{−0.0102 (−0.0191, −0.0009); p =
0.078}\strut
\end{minipage}\tabularnewline
\begin{minipage}[t]{0.30\columnwidth}\raggedright
\textbf{AITEX (pooled)}\strut
\end{minipage} &
\begin{minipage}[t]{0.30\columnwidth}\raggedright
\textbf{−0.0005 (−0.0031,
+0.0010)}\strut
\end{minipage} &
\begin{minipage}[t]{0.30\columnwidth}\raggedright
\textbf{−0.0008 (−0.0029,
−0.0002)}\strut
\end{minipage}\tabularnewline
\bottomrule
\end{longtable}}

\emph{Table S5. Q1, R2 − R1 averaged
over five refits; two-stage intervals
(units, then fits). Within-unit fit SD:
RAW-FABRID PatchCore-style 0.003,
TSFabrics 0.006; between-unit SD 0.015
and 0.014. By the pre-stated reading,
TSFabrics PatchCore-style is not stable
to bank refitting; the Gaussian row does
not replace that reading.}

\hypertarget{s6.-q4-window-size-all-contrasts}{%
\section*{S6. Q4 window size, all
contrasts}\label{s6.-q4-window-size-all-contrasts}}
\addcontentsline{toc}{section}{S6. Q4
window size, all contrasts}

{\footnotesize\begin{longtable}[]{@{}>{\raggedright\arraybackslash}p{\dimexpr(\linewidth-10\tabcolsep)/5\relax}>{\raggedright\arraybackslash}p{\dimexpr(\linewidth-10\tabcolsep)/5\relax}>{\raggedright\arraybackslash}p{\dimexpr(\linewidth-10\tabcolsep)/5\relax}>{\raggedright\arraybackslash}p{\dimexpr(\linewidth-10\tabcolsep)/5\relax}>{\raggedright\arraybackslash}p{\dimexpr(\linewidth-10\tabcolsep)/5\relax}@{}}
\toprule
\begin{minipage}[b]{0.17\columnwidth}\raggedright
RAW-FABRID\strut
\end{minipage} &
\begin{minipage}[b]{0.17\columnwidth}\raggedright
Contrast\strut
\end{minipage} &
\begin{minipage}[b]{0.17\columnwidth}\raggedright
128\strut
\end{minipage} &
\begin{minipage}[b]{0.17\columnwidth}\raggedright
256\strut
\end{minipage} &
\begin{minipage}[b]{0.17\columnwidth}\raggedright
512\strut
\end{minipage}\tabularnewline
\midrule
\endhead
\begin{minipage}[t]{0.17\columnwidth}\raggedright
WRN-50\strut
\end{minipage} &
\begin{minipage}[t]{0.17\columnwidth}\raggedright
fixed-bank window size: R2\emph{g}
(B256) − R2 256 (B256)\strut
\end{minipage} &
\begin{minipage}[t]{0.17\columnwidth}\raggedright
−0.0295 (−0.0390, −0.0212)\strut
\end{minipage} &
\begin{minipage}[t]{0.17\columnwidth}\raggedright
0 by construction\strut
\end{minipage} &
\begin{minipage}[t]{0.17\columnwidth}\raggedright
+0.0138 (+0.0090, +0.0213)\strut
\end{minipage}\tabularnewline
\begin{minipage}[t]{0.17\columnwidth}\raggedright
DINOv2\strut
\end{minipage} &
\begin{minipage}[t]{0.17\columnwidth}\raggedright
fixed-bank window size\strut
\end{minipage} &
\begin{minipage}[t]{0.17\columnwidth}\raggedright
−0.0697 (−0.1504, −0.0207)\strut
\end{minipage} &
\begin{minipage}[t]{0.17\columnwidth}\raggedright
0\strut
\end{minipage} &
\begin{minipage}[t]{0.17\columnwidth}\raggedright
−0.0831 (−0.1212, −0.0449)\strut
\end{minipage}\tabularnewline
\bottomrule
\end{longtable}}

{\footnotesize\begin{longtable}[]{@{}>{\raggedright\arraybackslash}p{\dimexpr(\linewidth-10\tabcolsep)/5\relax}>{\raggedright\arraybackslash}p{\dimexpr(\linewidth-10\tabcolsep)/5\relax}>{\raggedright\arraybackslash}p{\dimexpr(\linewidth-10\tabcolsep)/5\relax}>{\raggedright\arraybackslash}p{\dimexpr(\linewidth-10\tabcolsep)/5\relax}>{\raggedright\arraybackslash}p{\dimexpr(\linewidth-10\tabcolsep)/5\relax}@{}}
\toprule
\begin{minipage}[b]{0.17\columnwidth}\raggedright
AITEX (one unit, 3 fits)\strut
\end{minipage} &
\begin{minipage}[b]{0.17\columnwidth}\raggedright
Contrast\strut
\end{minipage} &
\begin{minipage}[b]{0.17\columnwidth}\raggedright
256 × 128\strut
\end{minipage} &
\begin{minipage}[b]{0.17\columnwidth}\raggedright
256 × 256\strut
\end{minipage} &
\begin{minipage}[b]{0.17\columnwidth}\raggedright
256 × 512\strut
\end{minipage}\tabularnewline
\midrule
\endhead
\begin{minipage}[t]{0.17\columnwidth}\raggedright
WRN-50\strut
\end{minipage} &
\begin{minipage}[t]{0.17\columnwidth}\raggedright
fixed-bank layout\strut
\end{minipage} &
\begin{minipage}[t]{0.17\columnwidth}\raggedright
−0.0030 (−0.0163, −0.0013)\strut
\end{minipage} &
\begin{minipage}[t]{0.17\columnwidth}\raggedright
−0.0004 (−0.0027, +0.0013)\strut
\end{minipage} &
\begin{minipage}[t]{0.17\columnwidth}\raggedright
−0.0006 (−0.0030, +0.0012)\strut
\end{minipage}\tabularnewline
\begin{minipage}[t]{0.17\columnwidth}\raggedright
WRN-50\strut
\end{minipage} &
\begin{minipage}[t]{0.17\columnwidth}\raggedright
matched pipelines\strut
\end{minipage} &
\begin{minipage}[t]{0.17\columnwidth}\raggedright
+0.0155 (−0.0026, +0.0695)\strut
\end{minipage} &
\begin{minipage}[t]{0.17\columnwidth}\raggedright
+0.0157 (+0.0039, +0.0665)\strut
\end{minipage} &
\begin{minipage}[t]{0.17\columnwidth}\raggedright
+0.0142 (+0.0026, +0.0675)\strut
\end{minipage}\tabularnewline
\begin{minipage}[t]{0.17\columnwidth}\raggedright
DINOv2\strut
\end{minipage} &
\begin{minipage}[t]{0.17\columnwidth}\raggedright
fixed-bank layout\strut
\end{minipage} &
\begin{minipage}[t]{0.17\columnwidth}\raggedright
+0.0612 (+0.0021, +0.1693)\strut
\end{minipage} &
\begin{minipage}[t]{0.17\columnwidth}\raggedright
−0.0257 (−0.0589, +0.0762)\strut
\end{minipage} &
\begin{minipage}[t]{0.17\columnwidth}\raggedright
−0.0401 (−0.0726, +0.0375)\strut
\end{minipage}\tabularnewline
\begin{minipage}[t]{0.17\columnwidth}\raggedright
DINOv2\strut
\end{minipage} &
\begin{minipage}[t]{0.17\columnwidth}\raggedright
matched pipelines\strut
\end{minipage} &
\begin{minipage}[t]{0.17\columnwidth}\raggedright
+0.0163 (−0.0281, +0.1186)\strut
\end{minipage} &
\begin{minipage}[t]{0.17\columnwidth}\raggedright
−0.0010 (−0.0255, +0.0814)\strut
\end{minipage} &
\begin{minipage}[t]{0.17\columnwidth}\raggedright
−0.0355 (−0.0535, +0.0073)\strut
\end{minipage}\tabularnewline
\bottomrule
\end{longtable}}

\emph{Table S6. Q4 (pre-registered
exploratory). RAW-FABRID layout and
matched-pipeline rows are in main Table
6. AITEX pooled AP is dominated by one
strip (Section S9).}

\hypertarget{s7.-off-the-shelf-anomalib-patchcore-descriptive-unregistered}{%
\section*{S7. Off-the-shelf anomalib
PatchCore (descriptive,
unregistered)}\label{s7.-off-the-shelf-anomalib-patchcore-descriptive-unregistered}}
\addcontentsline{toc}{section}{S7.
Off-the-shelf anomalib PatchCore
(descriptive, unregistered)}

{\footnotesize\begin{longtable}[]{@{}>{\raggedright\arraybackslash}p{\dimexpr(\linewidth-12\tabcolsep)/6\relax}>{\raggedright\arraybackslash}p{\dimexpr(\linewidth-12\tabcolsep)/6\relax}>{\raggedright\arraybackslash}p{\dimexpr(\linewidth-12\tabcolsep)/6\relax}>{\raggedright\arraybackslash}p{\dimexpr(\linewidth-12\tabcolsep)/6\relax}>{\raggedright\arraybackslash}p{\dimexpr(\linewidth-12\tabcolsep)/6\relax}>{\raggedright\arraybackslash}p{\dimexpr(\linewidth-12\tabcolsep)/6\relax}@{}}
\toprule
\begin{minipage}[b]{0.14\columnwidth}\raggedright
Unit (test frames, defective)\strut
\end{minipage} &
\begin{minipage}[b]{0.14\columnwidth}\raggedright
Default AP\strut
\end{minipage} &
\begin{minipage}[b]{0.14\columnwidth}\raggedright
Tiled AP\strut
\end{minipage} &
\begin{minipage}[b]{0.14\columnwidth}\raggedright
Default AUROC\strut
\end{minipage} &
\begin{minipage}[b]{0.14\columnwidth}\raggedright
Tiled AUROC\strut
\end{minipage} &
\begin{minipage}[b]{0.14\columnwidth}\raggedright
Our R1 AP (Q1)\strut
\end{minipage}\tabularnewline
\midrule
\endhead
\begin{minipage}[t]{0.14\columnwidth}\raggedright
Rollo1A (28, 21)\strut
\end{minipage} &
\begin{minipage}[t]{0.14\columnwidth}\raggedright
0.113\strut
\end{minipage} &
\begin{minipage}[t]{0.14\columnwidth}\raggedright
0.213\strut
\end{minipage} &
\begin{minipage}[t]{0.14\columnwidth}\raggedright
0.837\strut
\end{minipage} &
\begin{minipage}[t]{0.14\columnwidth}\raggedright
0.878\strut
\end{minipage} &
\begin{minipage}[t]{0.14\columnwidth}\raggedright
0.275\strut
\end{minipage}\tabularnewline
\begin{minipage}[t]{0.14\columnwidth}\raggedright
Rollo2A (33, 27)\strut
\end{minipage} &
\begin{minipage}[t]{0.14\columnwidth}\raggedright
0.120\strut
\end{minipage} &
\begin{minipage}[t]{0.14\columnwidth}\raggedright
0.265\strut
\end{minipage} &
\begin{minipage}[t]{0.14\columnwidth}\raggedright
0.895\strut
\end{minipage} &
\begin{minipage}[t]{0.14\columnwidth}\raggedright
0.951\strut
\end{minipage} &
\begin{minipage}[t]{0.14\columnwidth}\raggedright
0.336\strut
\end{minipage}\tabularnewline
\begin{minipage}[t]{0.14\columnwidth}\raggedright
Rollo3A (9, 7)\strut
\end{minipage} &
\begin{minipage}[t]{0.14\columnwidth}\raggedright
0.169\strut
\end{minipage} &
\begin{minipage}[t]{0.14\columnwidth}\raggedright
0.208\strut
\end{minipage} &
\begin{minipage}[t]{0.14\columnwidth}\raggedright
0.929\strut
\end{minipage} &
\begin{minipage}[t]{0.14\columnwidth}\raggedright
0.786\strut
\end{minipage} &
\begin{minipage}[t]{0.14\columnwidth}\raggedright
0.317\strut
\end{minipage}\tabularnewline
\begin{minipage}[t]{0.14\columnwidth}\raggedright
Rollo4A (87, 78)\strut
\end{minipage} &
\begin{minipage}[t]{0.14\columnwidth}\raggedright
0.110\strut
\end{minipage} &
\begin{minipage}[t]{0.14\columnwidth}\raggedright
0.306\strut
\end{minipage} &
\begin{minipage}[t]{0.14\columnwidth}\raggedright
0.886\strut
\end{minipage} &
\begin{minipage}[t]{0.14\columnwidth}\raggedright
0.954\strut
\end{minipage} &
\begin{minipage}[t]{0.14\columnwidth}\raggedright
0.360\strut
\end{minipage}\tabularnewline
\begin{minipage}[t]{0.14\columnwidth}\raggedright
Rollo5A (17, 15)\strut
\end{minipage} &
\begin{minipage}[t]{0.14\columnwidth}\raggedright
0.102\strut
\end{minipage} &
\begin{minipage}[t]{0.14\columnwidth}\raggedright
0.348\strut
\end{minipage} &
\begin{minipage}[t]{0.14\columnwidth}\raggedright
0.933\strut
\end{minipage} &
\begin{minipage}[t]{0.14\columnwidth}\raggedright
1.000\strut
\end{minipage} &
\begin{minipage}[t]{0.14\columnwidth}\raggedright
0.417\strut
\end{minipage}\tabularnewline
\begin{minipage}[t]{0.14\columnwidth}\raggedright
Rollo6A (38, 28)\strut
\end{minipage} &
\begin{minipage}[t]{0.14\columnwidth}\raggedright
0.140\strut
\end{minipage} &
\begin{minipage}[t]{0.14\columnwidth}\raggedright
0.380\strut
\end{minipage} &
\begin{minipage}[t]{0.14\columnwidth}\raggedright
0.889\strut
\end{minipage} &
\begin{minipage}[t]{0.14\columnwidth}\raggedright
0.900\strut
\end{minipage} &
\begin{minipage}[t]{0.14\columnwidth}\raggedright
0.420\strut
\end{minipage}\tabularnewline
\begin{minipage}[t]{0.14\columnwidth}\raggedright
Rollo7A (43, 26)\strut
\end{minipage} &
\begin{minipage}[t]{0.14\columnwidth}\raggedright
0.120\strut
\end{minipage} &
\begin{minipage}[t]{0.14\columnwidth}\raggedright
0.289\strut
\end{minipage} &
\begin{minipage}[t]{0.14\columnwidth}\raggedright
0.744\strut
\end{minipage} &
\begin{minipage}[t]{0.14\columnwidth}\raggedright
0.876\strut
\end{minipage} &
\begin{minipage}[t]{0.14\columnwidth}\raggedright
0.246\strut
\end{minipage}\tabularnewline
\begin{minipage}[t]{0.14\columnwidth}\raggedright
RAW-FABRID mean\strut
\end{minipage} &
\begin{minipage}[t]{0.14\columnwidth}\raggedright
0.125\strut
\end{minipage} &
\begin{minipage}[t]{0.14\columnwidth}\raggedright
0.287\strut
\end{minipage} &
\begin{minipage}[t]{0.14\columnwidth}\raggedright
0.873\strut
\end{minipage} &
\begin{minipage}[t]{0.14\columnwidth}\raggedright
0.906\strut
\end{minipage} &
\begin{minipage}[t]{0.14\columnwidth}\raggedright
0.339\strut
\end{minipage}\tabularnewline
\begin{minipage}[t]{0.14\columnwidth}\raggedright
AITEX pooled (134, 103)\strut
\end{minipage} &
\begin{minipage}[t]{0.14\columnwidth}\raggedright
0.125\strut
\end{minipage} &
\begin{minipage}[t]{0.14\columnwidth}\raggedright
0.110\strut
\end{minipage} &
\begin{minipage}[t]{0.14\columnwidth}\raggedright
0.826\strut
\end{minipage} &
\begin{minipage}[t]{0.14\columnwidth}\raggedright
0.812\strut
\end{minipage} &
\begin{minipage}[t]{0.14\columnwidth}\raggedright
0.035\strut
\end{minipage}\tabularnewline
\begin{minipage}[t]{0.14\columnwidth}\raggedright
TSFabrics C1\strut
\end{minipage} &
\begin{minipage}[t]{0.14\columnwidth}\raggedright
0.129\strut
\end{minipage} &
\begin{minipage}[t]{0.14\columnwidth}\raggedright
0.351\strut
\end{minipage} &
\begin{minipage}[t]{0.14\columnwidth}\raggedright
0.991\strut
\end{minipage} &
\begin{minipage}[t]{0.14\columnwidth}\raggedright
0.976\strut
\end{minipage} &
\begin{minipage}[t]{0.14\columnwidth}\raggedright
0.539\strut
\end{minipage}\tabularnewline
\begin{minipage}[t]{0.14\columnwidth}\raggedright
C2\strut
\end{minipage} &
\begin{minipage}[t]{0.14\columnwidth}\raggedright
0.349\strut
\end{minipage} &
\begin{minipage}[t]{0.14\columnwidth}\raggedright
0.008\strut
\end{minipage} &
\begin{minipage}[t]{0.14\columnwidth}\raggedright
0.793\strut
\end{minipage} &
\begin{minipage}[t]{0.14\columnwidth}\raggedright
0.310\strut
\end{minipage} &
\begin{minipage}[t]{0.14\columnwidth}\raggedright
0.048\strut
\end{minipage}\tabularnewline
\begin{minipage}[t]{0.14\columnwidth}\raggedright
C4\strut
\end{minipage} &
\begin{minipage}[t]{0.14\columnwidth}\raggedright
0.151\strut
\end{minipage} &
\begin{minipage}[t]{0.14\columnwidth}\raggedright
0.288\strut
\end{minipage} &
\begin{minipage}[t]{0.14\columnwidth}\raggedright
0.970\strut
\end{minipage} &
\begin{minipage}[t]{0.14\columnwidth}\raggedright
0.886\strut
\end{minipage} &
\begin{minipage}[t]{0.14\columnwidth}\raggedright
0.451\strut
\end{minipage}\tabularnewline
\begin{minipage}[t]{0.14\columnwidth}\raggedright
C5\strut
\end{minipage} &
\begin{minipage}[t]{0.14\columnwidth}\raggedright
0.154\strut
\end{minipage} &
\begin{minipage}[t]{0.14\columnwidth}\raggedright
0.714\strut
\end{minipage} &
\begin{minipage}[t]{0.14\columnwidth}\raggedright
0.949\strut
\end{minipage} &
\begin{minipage}[t]{0.14\columnwidth}\raggedright
1.000\strut
\end{minipage} &
\begin{minipage}[t]{0.14\columnwidth}\raggedright
0.821\strut
\end{minipage}\tabularnewline
\begin{minipage}[t]{0.14\columnwidth}\raggedright
C6\strut
\end{minipage} &
\begin{minipage}[t]{0.14\columnwidth}\raggedright
0.133\strut
\end{minipage} &
\begin{minipage}[t]{0.14\columnwidth}\raggedright
0.410\strut
\end{minipage} &
\begin{minipage}[t]{0.14\columnwidth}\raggedright
0.985\strut
\end{minipage} &
\begin{minipage}[t]{0.14\columnwidth}\raggedright
0.993\strut
\end{minipage} &
\begin{minipage}[t]{0.14\columnwidth}\raggedright
0.609\strut
\end{minipage}\tabularnewline
\begin{minipage}[t]{0.14\columnwidth}\raggedright
C7\strut
\end{minipage} &
\begin{minipage}[t]{0.14\columnwidth}\raggedright
0.280\strut
\end{minipage} &
\begin{minipage}[t]{0.14\columnwidth}\raggedright
0.627\strut
\end{minipage} &
\begin{minipage}[t]{0.14\columnwidth}\raggedright
1.000\strut
\end{minipage} &
\begin{minipage}[t]{0.14\columnwidth}\raggedright
1.000\strut
\end{minipage} &
\begin{minipage}[t]{0.14\columnwidth}\raggedright
0.691\strut
\end{minipage}\tabularnewline
\begin{minipage}[t]{0.14\columnwidth}\raggedright
C9\strut
\end{minipage} &
\begin{minipage}[t]{0.14\columnwidth}\raggedright
0.403\strut
\end{minipage} &
\begin{minipage}[t]{0.14\columnwidth}\raggedright
0.046\strut
\end{minipage} &
\begin{minipage}[t]{0.14\columnwidth}\raggedright
0.806\strut
\end{minipage} &
\begin{minipage}[t]{0.14\columnwidth}\raggedright
0.519\strut
\end{minipage} &
\begin{minipage}[t]{0.14\columnwidth}\raggedright
0.020\strut
\end{minipage}\tabularnewline
\begin{minipage}[t]{0.14\columnwidth}\raggedright
TSFabrics mean\strut
\end{minipage} &
\begin{minipage}[t]{0.14\columnwidth}\raggedright
0.228\strut
\end{minipage} &
\begin{minipage}[t]{0.14\columnwidth}\raggedright
0.349\strut
\end{minipage} &
\begin{minipage}[t]{0.14\columnwidth}\raggedright
0.928\strut
\end{minipage} &
\begin{minipage}[t]{0.14\columnwidth}\raggedright
0.812\strut
\end{minipage} &
\begin{minipage}[t]{0.14\columnwidth}\raggedright
0.454\strut
\end{minipage}\tabularnewline
\bottomrule
\end{longtable}}

\emph{Table S7. anomalib 2.8.0
PatchCore, default settings, one fit,
Kaggle T4. Tiled minus default:
RAW-FABRID +0.162 (roll bootstrap +0.110
to +0.212; 7/7); AITEX −0.015 (−0.042 to
+0.067); TSFabrics +0.121 (−0.121 to
+0.340; 5/7). Design hashed before
scoring; enters no decision rule.}

\hypertarget{s8.-q2-bank-layout-on-aitex-and-tsfabrics-pre-registered-exploratory}{%
\section*{S8. Q2 bank × layout on AITEX
and TSFabrics (pre-registered
exploratory)}\label{s8.-q2-bank-layout-on-aitex-and-tsfabrics-pre-registered-exploratory}}
\addcontentsline{toc}{section}{S8. Q2
bank × layout on AITEX and TSFabrics
(pre-registered exploratory)}

{\footnotesize\begin{longtable}[]{@{}>{\raggedright\arraybackslash}p{\dimexpr(\linewidth-8\tabcolsep)/4\relax}>{\raggedright\arraybackslash}p{\dimexpr(\linewidth-8\tabcolsep)/4\relax}>{\raggedright\arraybackslash}p{\dimexpr(\linewidth-8\tabcolsep)/4\relax}>{\raggedright\arraybackslash}p{\dimexpr(\linewidth-8\tabcolsep)/4\relax}@{}}
\toprule
\begin{minipage}[b]{0.22\columnwidth}\raggedright
Contrast (seed-averaged)\strut
\end{minipage} &
\begin{minipage}[b]{0.22\columnwidth}\raggedright
AITEX DINOv2\strut
\end{minipage} &
\begin{minipage}[b]{0.22\columnwidth}\raggedright
AITEX WRN-50\strut
\end{minipage} &
\begin{minipage}[b]{0.22\columnwidth}\raggedright
TSFabrics DINOv2, cluster banks\strut
\end{minipage}\tabularnewline
\midrule
\endhead
\begin{minipage}[t]{0.22\columnwidth}\raggedright
Bank effect, full-frame layout\strut
\end{minipage} &
\begin{minipage}[t]{0.22\columnwidth}\raggedright
+0.082 (+0.014, +0.128)\strut
\end{minipage} &
\begin{minipage}[t]{0.22\columnwidth}\raggedright
within ±0.003, all CIs include 0\strut
\end{minipage} &
\begin{minipage}[t]{0.22\columnwidth}\raggedright
+0.009 (−0.046, +0.050)\strut
\end{minipage}\tabularnewline
\begin{minipage}[t]{0.22\columnwidth}\raggedright
Bank effect, tile layout\strut
\end{minipage} &
\begin{minipage}[t]{0.22\columnwidth}\raggedright
−0.104 (−0.214, −0.004)\strut
\end{minipage} &
\begin{minipage}[t]{0.22\columnwidth}\raggedright
as above\strut
\end{minipage} &
\begin{minipage}[t]{0.22\columnwidth}\raggedright
−0.002 (−0.062, +0.094)\strut
\end{minipage}\tabularnewline
\begin{minipage}[t]{0.22\columnwidth}\raggedright
Layout effect, matched bank (full frame
with full-frame bank minus tiles with
tile bank; negative = tiled pipeline
better)\strut
\end{minipage} &
\begin{minipage}[t]{0.22\columnwidth}\raggedright
+0.051 (−0.016, +0.075)\strut
\end{minipage} &
\begin{minipage}[t]{0.22\columnwidth}\raggedright
as above\strut
\end{minipage} &
\begin{minipage}[t]{0.22\columnwidth}\raggedright
−0.123 (−0.226, −0.065); 7/7
negative\strut
\end{minipage}\tabularnewline
\begin{minipage}[t]{0.22\columnwidth}\raggedright
Layout effect, tile bank (tiles minus
full frame, both with the tile bank;
positive = tiling better)\strut
\end{minipage} &
\begin{minipage}[t]{0.22\columnwidth}\raggedright
+0.031 (+0.003, +0.096)\strut
\end{minipage} &
\begin{minipage}[t]{0.22\columnwidth}\raggedright
as above\strut
\end{minipage} &
\begin{minipage}[t]{0.22\columnwidth}\raggedright
+0.132 (+0.090, +0.192); 0/7
negative\strut
\end{minipage}\tabularnewline
\bottomrule
\end{longtable}}

\emph{Table S8. Sign conventions follow
E2 and differ between the two layout
rows, as stated in each row; the main
text uses R2 − R1 (positive = tiling
better), so the TSFabrics DINOv2 matched
value of −0.123 means the tiled pipeline
was better by 0.123. WRN-50 on
TSFabrics: all contrasts within about
±0.011; two cluster-bank layout
contrasts have intervals just excluding
zero (+0.011 and −0.011). In the
condition-held-out (``group'')
comparison on C1, C4, C5, C6 and C7,
DINOv2 layout effects shrink to +0.002
and +0.055 (−0.001, +0.152). Reading:
WRN-50 is insensitive to bank and layout
on these datasets; DINOv2 is sensitive,
but which factor matters, and in which
direction, differs by dataset.}

\hypertarget{s9.-tsfabrics-and-aitex-scope-details}{%
\section*{S9. TSFabrics and AITEX scope
details}\label{s9.-tsfabrics-and-aitex-scope-details}}
\addcontentsline{toc}{section}{S9.
TSFabrics and AITEX scope details}

{\footnotesize\begin{longtable}[]{@{}>{\raggedright\arraybackslash}p{\dimexpr(\linewidth-16\tabcolsep)/8\relax}>{\raggedright\arraybackslash}p{\dimexpr(\linewidth-16\tabcolsep)/8\relax}>{\raggedright\arraybackslash}p{\dimexpr(\linewidth-16\tabcolsep)/8\relax}>{\raggedright\arraybackslash}p{\dimexpr(\linewidth-16\tabcolsep)/8\relax}>{\raggedright\arraybackslash}p{\dimexpr(\linewidth-16\tabcolsep)/8\relax}>{\raggedright\arraybackslash}p{\dimexpr(\linewidth-16\tabcolsep)/8\relax}>{\raggedright\arraybackslash}p{\dimexpr(\linewidth-16\tabcolsep)/8\relax}>{\raggedright\arraybackslash}p{\dimexpr(\linewidth-16\tabcolsep)/8\relax}@{}}
\toprule
\begin{minipage}[b]{0.10\columnwidth}\raggedright
TSFabrics cluster\strut
\end{minipage} &
\begin{minipage}[b]{0.10\columnwidth}\raggedright
Frames (defective)\strut
\end{minipage} &
\begin{minipage}[b]{0.10\columnwidth}\raggedright
P5 PatchCore R1\strut
\end{minipage} &
\begin{minipage}[b]{0.10\columnwidth}\raggedright
P5 R2\strut
\end{minipage} &
\begin{minipage}[b]{0.10\columnwidth}\raggedright
P5 R2 − R1\strut
\end{minipage} &
\begin{minipage}[b]{0.10\columnwidth}\raggedright
P5 DINOv2 R1 → R2\strut
\end{minipage} &
\begin{minipage}[b]{0.10\columnwidth}\raggedright
P5 parent AUROC (R1)\strut
\end{minipage} &
\begin{minipage}[b]{0.10\columnwidth}\raggedright
Q1 R2 − R1 (5 fits)\strut
\end{minipage}\tabularnewline
\midrule
\endhead
\begin{minipage}[t]{0.10\columnwidth}\raggedright
C1\strut
\end{minipage} &
\begin{minipage}[t]{0.10\columnwidth}\raggedright
650 (300)\strut
\end{minipage} &
\begin{minipage}[t]{0.10\columnwidth}\raggedright
0.538\strut
\end{minipage} &
\begin{minipage}[t]{0.10\columnwidth}\raggedright
0.513\strut
\end{minipage} &
\begin{minipage}[t]{0.10\columnwidth}\raggedright
−0.0247\strut
\end{minipage} &
\begin{minipage}[t]{0.10\columnwidth}\raggedright
0.268 → 0.376\strut
\end{minipage} &
\begin{minipage}[t]{0.10\columnwidth}\raggedright
0.994\strut
\end{minipage} &
\begin{minipage}[t]{0.10\columnwidth}\raggedright
−0.0259\strut
\end{minipage}\tabularnewline
\begin{minipage}[t]{0.10\columnwidth}\raggedright
C2\strut
\end{minipage} &
\begin{minipage}[t]{0.10\columnwidth}\raggedright
110 (30)\strut
\end{minipage} &
\begin{minipage}[t]{0.10\columnwidth}\raggedright
0.060\strut
\end{minipage} &
\begin{minipage}[t]{0.10\columnwidth}\raggedright
0.039\strut
\end{minipage} &
\begin{minipage}[t]{0.10\columnwidth}\raggedright
−0.0213\strut
\end{minipage} &
\begin{minipage}[t]{0.10\columnwidth}\raggedright
0.173 → 0.335\strut
\end{minipage} &
\begin{minipage}[t]{0.10\columnwidth}\raggedright
0.365\strut
\end{minipage} &
\begin{minipage}[t]{0.10\columnwidth}\raggedright
−0.0155\strut
\end{minipage}\tabularnewline
\begin{minipage}[t]{0.10\columnwidth}\raggedright
C4\strut
\end{minipage} &
\begin{minipage}[t]{0.10\columnwidth}\raggedright
356 (153)\strut
\end{minipage} &
\begin{minipage}[t]{0.10\columnwidth}\raggedright
0.441\strut
\end{minipage} &
\begin{minipage}[t]{0.10\columnwidth}\raggedright
0.445\strut
\end{minipage} &
\begin{minipage}[t]{0.10\columnwidth}\raggedright
+0.0048\strut
\end{minipage} &
\begin{minipage}[t]{0.10\columnwidth}\raggedright
0.428 → 0.502\strut
\end{minipage} &
\begin{minipage}[t]{0.10\columnwidth}\raggedright
0.950\strut
\end{minipage} &
\begin{minipage}[t]{0.10\columnwidth}\raggedright
−0.0014\strut
\end{minipage}\tabularnewline
\begin{minipage}[t]{0.10\columnwidth}\raggedright
C5\strut
\end{minipage} &
\begin{minipage}[t]{0.10\columnwidth}\raggedright
62 (6)\strut
\end{minipage} &
\begin{minipage}[t]{0.10\columnwidth}\raggedright
0.916\strut
\end{minipage} &
\begin{minipage}[t]{0.10\columnwidth}\raggedright
0.922\strut
\end{minipage} &
\begin{minipage}[t]{0.10\columnwidth}\raggedright
+0.0054\strut
\end{minipage} &
\begin{minipage}[t]{0.10\columnwidth}\raggedright
0.002 → 0.527\strut
\end{minipage} &
\begin{minipage}[t]{0.10\columnwidth}\raggedright
1.000\strut
\end{minipage} &
\begin{minipage}[t]{0.10\columnwidth}\raggedright
+0.0160\strut
\end{minipage}\tabularnewline
\begin{minipage}[t]{0.10\columnwidth}\raggedright
C6\strut
\end{minipage} &
\begin{minipage}[t]{0.10\columnwidth}\raggedright
650 (300)\strut
\end{minipage} &
\begin{minipage}[t]{0.10\columnwidth}\raggedright
0.641\strut
\end{minipage} &
\begin{minipage}[t]{0.10\columnwidth}\raggedright
0.617\strut
\end{minipage} &
\begin{minipage}[t]{0.10\columnwidth}\raggedright
−0.0244\strut
\end{minipage} &
\begin{minipage}[t]{0.10\columnwidth}\raggedright
0.328 → 0.429\strut
\end{minipage} &
\begin{minipage}[t]{0.10\columnwidth}\raggedright
0.998\strut
\end{minipage} &
\begin{minipage}[t]{0.10\columnwidth}\raggedright
−0.0165\strut
\end{minipage}\tabularnewline
\begin{minipage}[t]{0.10\columnwidth}\raggedright
C7\strut
\end{minipage} &
\begin{minipage}[t]{0.10\columnwidth}\raggedright
650 (300)\strut
\end{minipage} &
\begin{minipage}[t]{0.10\columnwidth}\raggedright
0.699\strut
\end{minipage} &
\begin{minipage}[t]{0.10\columnwidth}\raggedright
0.684\strut
\end{minipage} &
\begin{minipage}[t]{0.10\columnwidth}\raggedright
−0.0158\strut
\end{minipage} &
\begin{minipage}[t]{0.10\columnwidth}\raggedright
0.312 → 0.512\strut
\end{minipage} &
\begin{minipage}[t]{0.10\columnwidth}\raggedright
1.000\strut
\end{minipage} &
\begin{minipage}[t]{0.10\columnwidth}\raggedright
−0.0142\strut
\end{minipage}\tabularnewline
\begin{minipage}[t]{0.10\columnwidth}\raggedright
C9\strut
\end{minipage} &
\begin{minipage}[t]{0.10\columnwidth}\raggedright
200 (75)\strut
\end{minipage} &
\begin{minipage}[t]{0.10\columnwidth}\raggedright
0.022\strut
\end{minipage} &
\begin{minipage}[t]{0.10\columnwidth}\raggedright
0.020\strut
\end{minipage} &
\begin{minipage}[t]{0.10\columnwidth}\raggedright
−0.0021\strut
\end{minipage} &
\begin{minipage}[t]{0.10\columnwidth}\raggedright
0.393 → 0.531\strut
\end{minipage} &
\begin{minipage}[t]{0.10\columnwidth}\raggedright
0.438\strut
\end{minipage} &
\begin{minipage}[t]{0.10\columnwidth}\raggedright
−0.0015\strut
\end{minipage}\tabularnewline
\begin{minipage}[t]{0.10\columnwidth}\raggedright
Mean\strut
\end{minipage} &
\begin{minipage}[t]{0.10\columnwidth}\raggedright
2,678 (1,164)\strut
\end{minipage} &
\begin{minipage}[t]{0.10\columnwidth}\raggedright
\strut
\end{minipage} &
\begin{minipage}[t]{0.10\columnwidth}\raggedright
\strut
\end{minipage} &
\begin{minipage}[t]{0.10\columnwidth}\raggedright
−0.0112 (−0.0199, −0.0011); p =
0.11\strut
\end{minipage} &
\begin{minipage}[t]{0.10\columnwidth}\raggedright
\strut
\end{minipage} &
\begin{minipage}[t]{0.10\columnwidth}\raggedright
\strut
\end{minipage} &
\begin{minipage}[t]{0.10\columnwidth}\raggedright
−0.0084 (−0.0175, +0.0017)\strut
\end{minipage}\tabularnewline
\bottomrule
\end{longtable}}

\emph{Table S9. TSFabrics per cluster.
C5 has only six defective frames.}

\textbf{Exploratory, post hoc scope
analysis} (saved outputs and masks only;
no model run).

{\footnotesize\begin{longtable}[]{@{}>{\raggedright\arraybackslash}p{\dimexpr(\linewidth-8\tabcolsep)/4\relax}>{\raggedright\arraybackslash}p{\dimexpr(\linewidth-8\tabcolsep)/4\relax}>{\raggedright\arraybackslash}p{\dimexpr(\linewidth-8\tabcolsep)/4\relax}>{\raggedright\arraybackslash}p{\dimexpr(\linewidth-8\tabcolsep)/4\relax}@{}}
\toprule
\begin{minipage}[b]{0.22\columnwidth}\raggedright
Measure\strut
\end{minipage} &
\begin{minipage}[b]{0.22\columnwidth}\raggedright
RAW-FABRID\strut
\end{minipage} &
\begin{minipage}[b]{0.22\columnwidth}\raggedright
AITEX\strut
\end{minipage} &
\begin{minipage}[b]{0.22\columnwidth}\raggedright
TSFabrics\strut
\end{minipage}\tabularnewline
\midrule
\endhead
\begin{minipage}[t]{0.22\columnwidth}\raggedright
Per-image ρ(R2 − R1, defect share near
internal tile edge)\strut
\end{minipage} &
\begin{minipage}[t]{0.22\columnwidth}\raggedright
−0.55 (partial −0.53)\strut
\end{minipage} &
\begin{minipage}[t]{0.22\columnwidth}\raggedright
−0.39 (partial −0.32)\strut
\end{minipage} &
\begin{minipage}[t]{0.22\columnwidth}\raggedright
−0.56 (partial −0.46)\strut
\end{minipage}\tabularnewline
\begin{minipage}[t]{0.22\columnwidth}\raggedright
Mean per-image R2 − R1, edge cuts defect
/ does not\strut
\end{minipage} &
\begin{minipage}[t]{0.22\columnwidth}\raggedright
−0.065 / −0.009\strut
\end{minipage} &
\begin{minipage}[t]{0.22\columnwidth}\raggedright
−0.045 / −0.004\strut
\end{minipage} &
\begin{minipage}[t]{0.22\columnwidth}\raggedright
−0.057 / −0.0015\strut
\end{minipage}\tabularnewline
\begin{minipage}[t]{0.22\columnwidth}\raggedright
Defective images where an edge cuts a
defect\strut
\end{minipage} &
\begin{minipage}[t]{0.22\columnwidth}\raggedright
61\%\strut
\end{minipage} &
\begin{minipage}[t]{0.22\columnwidth}\raggedright
20\%\strut
\end{minipage} &
\begin{minipage}[t]{0.22\columnwidth}\raggedright
31\%\strut
\end{minipage}\tabularnewline
\begin{minipage}[t]{0.22\columnwidth}\raggedright
Mean exposed share of defect
pixels\strut
\end{minipage} &
\begin{minipage}[t]{0.22\columnwidth}\raggedright
0.208\strut
\end{minipage} &
\begin{minipage}[t]{0.22\columnwidth}\raggedright
0.145\strut
\end{minipage} &
\begin{minipage}[t]{0.22\columnwidth}\raggedright
0.088\strut
\end{minipage}\tabularnewline
\begin{minipage}[t]{0.22\columnwidth}\raggedright
Frame area in an exposed edge band\strut
\end{minipage} &
\begin{minipage}[t]{0.22\columnwidth}\raggedright
19.1\%\strut
\end{minipage} &
\begin{minipage}[t]{0.22\columnwidth}\raggedright
11.7\%\strut
\end{minipage} &
\begin{minipage}[t]{0.22\columnwidth}\raggedright
12.6\% (28.6\% without overlap)\strut
\end{minipage}\tabularnewline
\begin{minipage}[t]{0.22\columnwidth}\raggedright
Median defect size\strut
\end{minipage} &
\begin{minipage}[t]{0.22\columnwidth}\raggedright
3,185 px\strut
\end{minipage} &
\begin{minipage}[t]{0.22\columnwidth}\raggedright
95 px\strut
\end{minipage} &
\begin{minipage}[t]{0.22\columnwidth}\raggedright
1,073 px\strut
\end{minipage}\tabularnewline
\bottomrule
\end{longtable}}

TSFabrics C2 and C9: median grey-level
defect contrast 0.41 and 0.16 ring
standard deviations, against 0.71 to
2.20 in other clusters (C4 1.63); large
defects (≥ 6,000 px) scored mean
per-image R1 AP 0.83 outside C2/C9 (n =
239) and 0.43 inside (n = 62); ρ(R1 AP,
contrast) = 0.55; ρ(area, contrast) =
−0.63. The failure is present without
tiling (per-image R1 AP 0.18 and 0.40)
but is specific to native-resolution
WRN-50 features: under Protocol 5, ×4
downscaling gave PatchCore-style AP
0.232 (C2) and 0.211 (C9), DINOv2 gave
0.406 (C2, downscaled) and 0.393 to
0.640 (C9), and the anomalib default
(resize) arm gave 0.349 and 0.403. C2
and C9 hold large defects (median 18,880
and 6,710 px), and among large defects
across TSFabrics, low-contrast ones
scored higher than high-contrast ones
(mean R1 AP 0.76, n = 265, against 0.66,
n = 36), so contrast is not a sufficient
description.

AITEX: strip 0080\_036\_01 holds 233,253
of 485,027 defect pixels (48\%) and 46\%
to 82\% of every scorer's top 0.1\% of
pixels. Without it, pooled AP is 0.019
(our scorer), 0.027 (anomalib tiled) and
0.006 (anomalib default). Mean per-image
AP over defective strips: 0.092, 0.078
and 0.027. Clean strips contribute 0\%
to 1\% of top pixels.

\hypertarget{s10.-olp-extension}{%
\section*{S10. OLP
extension}\label{s10.-olp-extension}}
\addcontentsline{toc}{section}{S10. OLP
extension}

Registered in the revision protocol
(section 10) as an exploratory,
descriptive extension, reported
separately, not pooled with any other
dataset, and outside every decision
rule. Design: Section 4.5 of the main
text. Eligible fabrics have at least two
scans and at least two scans containing
defects; the 17 single-scan fabrics were
not used, because a bank from the same
scan would contain contiguous neighbours
of the test images. Three scans of
Textile 6 (3, 4, 6) contain no defect
and contribute negatives only. Masks are
the union of each image's instance
segmentations, checked against the
stored areas. The edge-aligned 256-pixel
grid needs 10 × 9 = 90 windows per 2448
× 2050 frame, so its last column and row
overlap their neighbours (about 1.18
times the frame area is processed when
tiled). All 77 held-out scans passed the
frozen validation (checksums, labels,
image hashes against the canonical
manifest, assigned platform, Mac-built
banks, unchanged code during the run)
before any contrast was computed.

{\footnotesize\setlength{\tabcolsep}{4pt}\begin{longtable}[]{@{}lrrrrrrrrr@{}}
\toprule
& & & & \multicolumn{3}{c}{PatchCore-style} & \multicolumn{3}{c}{Gaussian}\tabularnewline
\cmidrule(lr){5-7}\cmidrule(l){8-10}
Fabric & Scans & Images & \begin{tabular}[b]{@{}r@{}}With\\defects\end{tabular} & R1 & R2 & R2 − R1 & R1 & R2 & R2 − R1\tabularnewline
\midrule
\endhead
Textile 1 &
6 &
484 &
14 &
0.309 &
0.306 &
−0.0022 &
0.157 &
0.145 &
−0.0123\tabularnewline
Textile 2 &
3 &
247 &
5 &
0.006 &
0.013 &
+0.0073 &
0.003 &
0.004 &
+0.0017\tabularnewline
Textile 3 &
3 &
224 &
44 &
0.386 &
0.335 &
−0.0506 &
0.214 &
0.171 &
−0.0430\tabularnewline
Textile 4 &
3 &
248 &
19 &
0.006 &
0.006 &
+0.0000 &
0.005 &
0.005 &
−0.0002\tabularnewline
Textile 5 &
3 &
236 &
9 &
0.017 &
0.012 &
−0.0046 &
0.003 &
0.002 &
−0.0011\tabularnewline
Textile 6 &
9 &
606 &
23 &
0.068 &
0.067 &
−0.0010 &
0.027 &
0.026 &
−0.0014\tabularnewline
Textile 7 &
7 &
537 &
24 &
0.004 &
0.004 &
−0.0004 &
0.003 &
0.003 &
−0.0002\tabularnewline
Textile 8 &
2 &
165 &
6 &
0.057 &
0.040 &
−0.0172 &
0.002 &
0.002 &
−0.0005\tabularnewline
Textile 9 &
2 &
144 &
26 &
0.801 &
0.752 &
−0.0496 &
0.663 &
0.621 &
−0.0421\tabularnewline
Textile 12 &
2 &
147 &
35 &
0.709 &
0.680 &
−0.0283 &
0.406 &
0.369 &
−0.0372\tabularnewline
Textile 13 &
2 &
120 &
25 &
0.020 &
0.018 &
−0.0022 &
0.015 &
0.014 &
−0.0011\tabularnewline
Textile 14 &
3 &
214 &
13 &
0.005 &
0.004 &
−0.0006 &
0.002 &
0.002 &
−0.0002\tabularnewline
Textile 16 &
4 &
325 &
20 &
0.115 &
0.110 &
−0.0043 &
0.066 &
0.061 &
−0.0048\tabularnewline
Textile 18 &
6 &
434 &
45 &
0.254 &
0.240 &
−0.0139 &
0.142 &
0.136 &
−0.0066\tabularnewline
Textile 21 &
4 &
252 &
39 &
0.305 &
0.287 &
−0.0182 &
0.178 &
0.171 &
−0.0062\tabularnewline
Textile 23 &
4 &
230 &
14 &
0.050 &
0.044 &
−0.0060 &
0.033 &
0.027 &
−0.0054\tabularnewline
Textile 24 &
3 &
180 &
9 &
0.011 &
0.011 &
+0.0002 &
0.007 &
0.009 &
+0.0016\tabularnewline
Textile 28 &
2 &
120 &
21 &
0.720 &
0.701 &
−0.0194 &
0.676 &
0.657 &
−0.0188\tabularnewline
Textile 29 &
2 &
120 &
16 &
0.188 &
0.175 &
−0.0129 &
0.141 &
0.123 &
−0.0177\tabularnewline
Textile 31 &
3 &
180 &
34 &
0.132 &
0.127 &
−0.0045 &
0.111 &
0.111 &
−0.0000\tabularnewline
Textile 38 &
4 &
240 &
14 &
0.008 &
0.008 &
+0.0001 &
0.016 &
0.017 &
+0.0010\tabularnewline
\textbf{Mean of 21} &
77 &
5,453 &
455 &
0.199 &
0.188 &
\textbf{−0.0109} &
0.137 &
0.127 &
\textbf{−0.0093}\tabularnewline
\bottomrule
\end{longtable}}

\emph{Table S10. OLP fabric-pooled pixel
AP, mean of three bank fits,
leave-one-scan-out banks fitted on
256-pixel tiles and shared by both
layouts. Two-stage 95\% intervals for
the means: −0.0165 to +0.0003
(PatchCore-style) and −0.0155 to −0.0021
(Gaussian); exact sign-flip p across
fabrics (descriptive) 0.0006 and 0.0009.
Per scan (74 scans with defects,
PatchCore-style, descriptive), R2 − R1
was negative on 50, ranging from −0.138
(Textile 18, scan 4) to +0.081 (Textile
1, scan 2).}

\textbf{Deviations from the registered
procedure (transport only; the bank
route was approved by the first author
before use).} (1) The protocol named
Google Drive for moving banks from the
Mac to Kaggle; no Drive credential
existed, so each fabric's banks were
uploaded as a private Kaggle dataset and
checked against their recorded SHA-256
on load, as the frozen loader does.
Local copies were deleted only after a
download-back hash check. (2) The frozen
fetch script read images with one
connection (about 0.1 MB/s); images were
fetched with eight threads and still
checked against the canonical manifest.
(3) On Kaggle, the package's protocol
hash file was copied to the path the
frozen code reads; no code was changed.
Compute: 231 banks (77 scans × 3 fits)
built on the Mac; scoring in four Kaggle
T4 sessions.

\textbf{Further departures and events.}
(4) The two-platform agreement check of
protocol section 12.2 was to be repeated
on the frozen code ``before any
scoring''. Its Kaggle half ran on the
frozen code before any scoring; its Mac
half ran on 6 December, after Q1 to Q4
scoring had started but before any OLP
scoring, which is the only analysis it
governs. It passed (bank SHA-256 equal,
minimum field Spearman 0.9999). (5) The
protocol asked that the bytes archived
with the OSF registration be verified
before freezing. The registration's
Files tab showed no file and the OSF API
returned an error, so the first author
decided to freeze with this as an open
item; on 5 December, after the freeze,
the protocol file linked from the
registration was downloaded and found
byte-identical to the frozen protocol
(SHA-256 31dbf990\ldots). (6) On 5
December the Q4 RAW-FABRID run stopped
without an error after three of 14
units; the frozen resume path then
failed on a type error. Without changing
code, the three finished units were
moved aside and Q4 RAW-FABRID was rerun
from the start with the same seeds; the
recomputed outputs of those units were
byte-identical to the preserved ones.
(7) Partial analyses of Q1 (RAW-FABRID
and AITEX) and Q2 (AITEX) were run on 5
December while TSFabrics was still being
scored on Kaggle, to prepare an interim
summary; the reported Q1 and Q2 results
come from the later full analyses over
every expected unit. (8) The frozen
protocol file keeps its pre-freeze
header (``draft, not frozen''), because
editing it would change the registered
hash.

\hypertarget{s11.-compute}{%
\section*{S11.
Compute}\label{s11.-compute}}
\addcontentsline{toc}{section}{S11.
Compute}

Mac (Apple M1, 8 GB, MPS) for all bank
builds, including the 231 OLP banks;
Kaggle T4 for TSFabrics and OLP scoring,
the anomalib check and figure-map
rebuilds. Per-image timings by stage are
in the code and results repository.
Figure maps rebuilt on Kaggle were
accepted only if per-image AP matched
the saved value within 0.005; one
RAW-FABRID frame failed and is not
drawn.

\hypertarget{s12.-additional-figures-and-engineering-checks}{%
\section*{S12. Additional figures and
engineering
checks}\label{s12.-additional-figures-and-engineering-checks}}
\addcontentsline{toc}{section}{S12.
Additional figures and engineering
checks}

These figures and the table of
engineering checks support the main
text.

\begin{figure}
\centering
\includegraphics[width=0.95\textwidth,height=0.45\textheight,keepaspectratio]{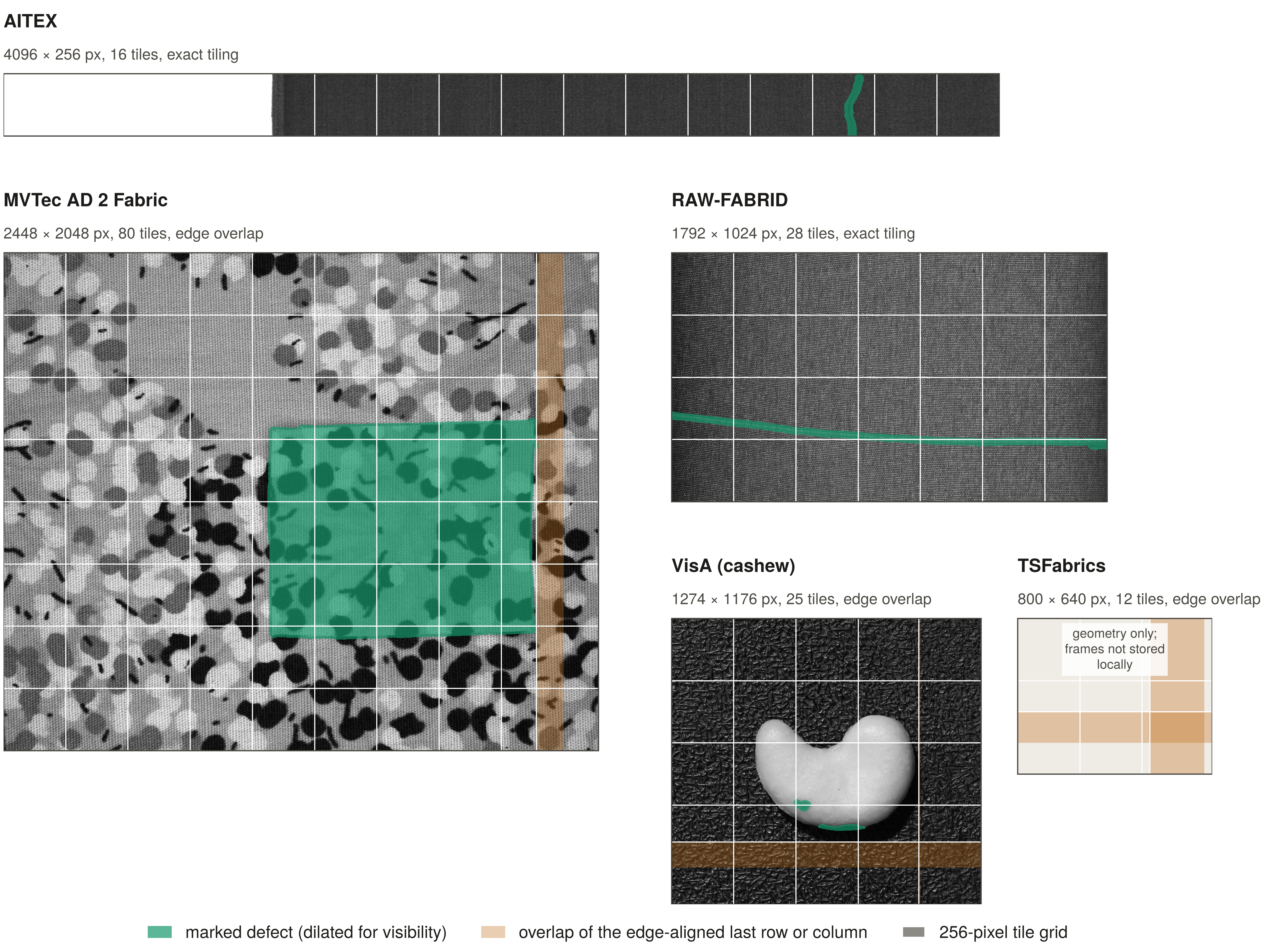}
\caption{One defective image per
Protocol 5 dataset at a common pixel
scale, with the edge-aligned 256-pixel
grid (white). Copper: band where the
last row or column overlaps its
neighbour. Green: marked defect, dilated
for visibility. TSFabrics is drawn as
geometry only.}
\end{figure}

\begin{figure}
\centering
\includegraphics[width=0.95\textwidth,height=0.45\textheight,keepaspectratio]{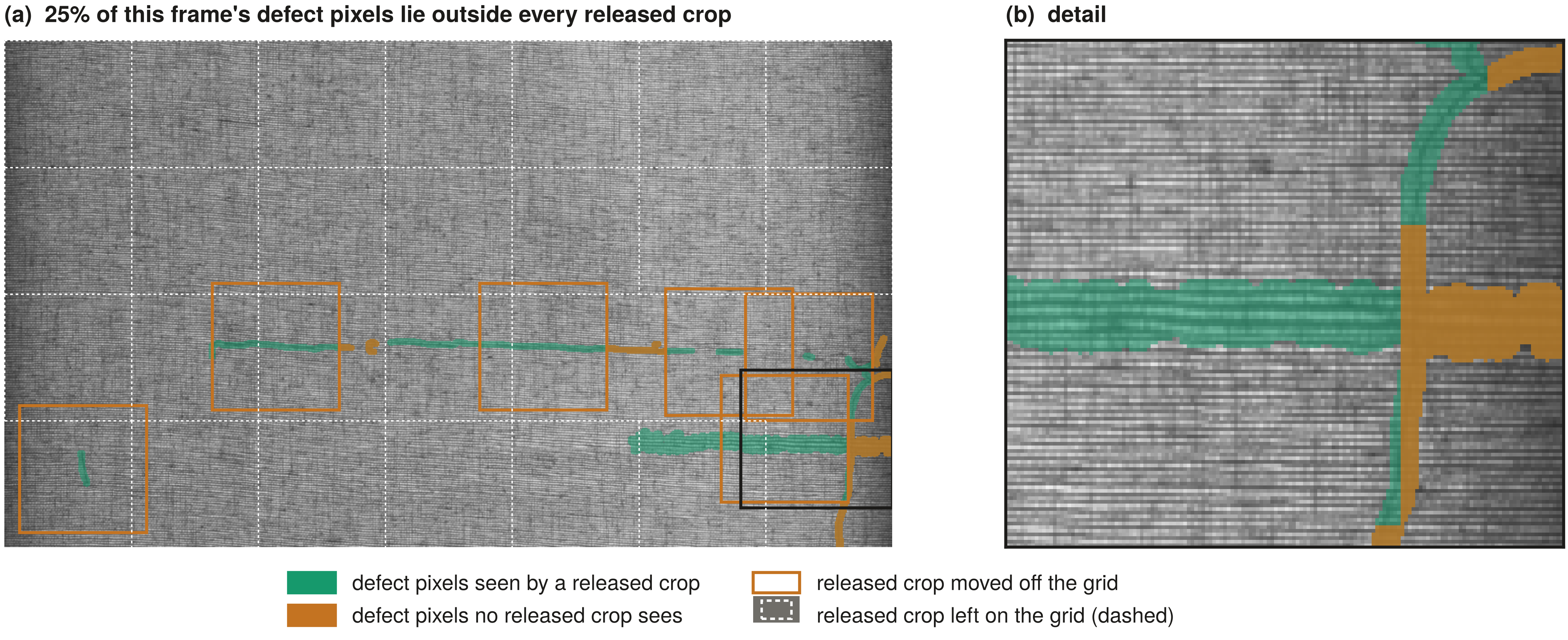}
\caption{The frame with the most
uncovered defect pixels (chosen by that
rule): 11,106 of its 44,085 marked
pixels (25\%) lie outside every released
crop. (a) Whole frame. (b) Detail:
moving crops towards one defect leaves
the adjacent vertical defect unseen.}
\end{figure}

\begin{figure}
\centering
\includegraphics[width=0.95\textwidth,height=0.45\textheight,keepaspectratio]{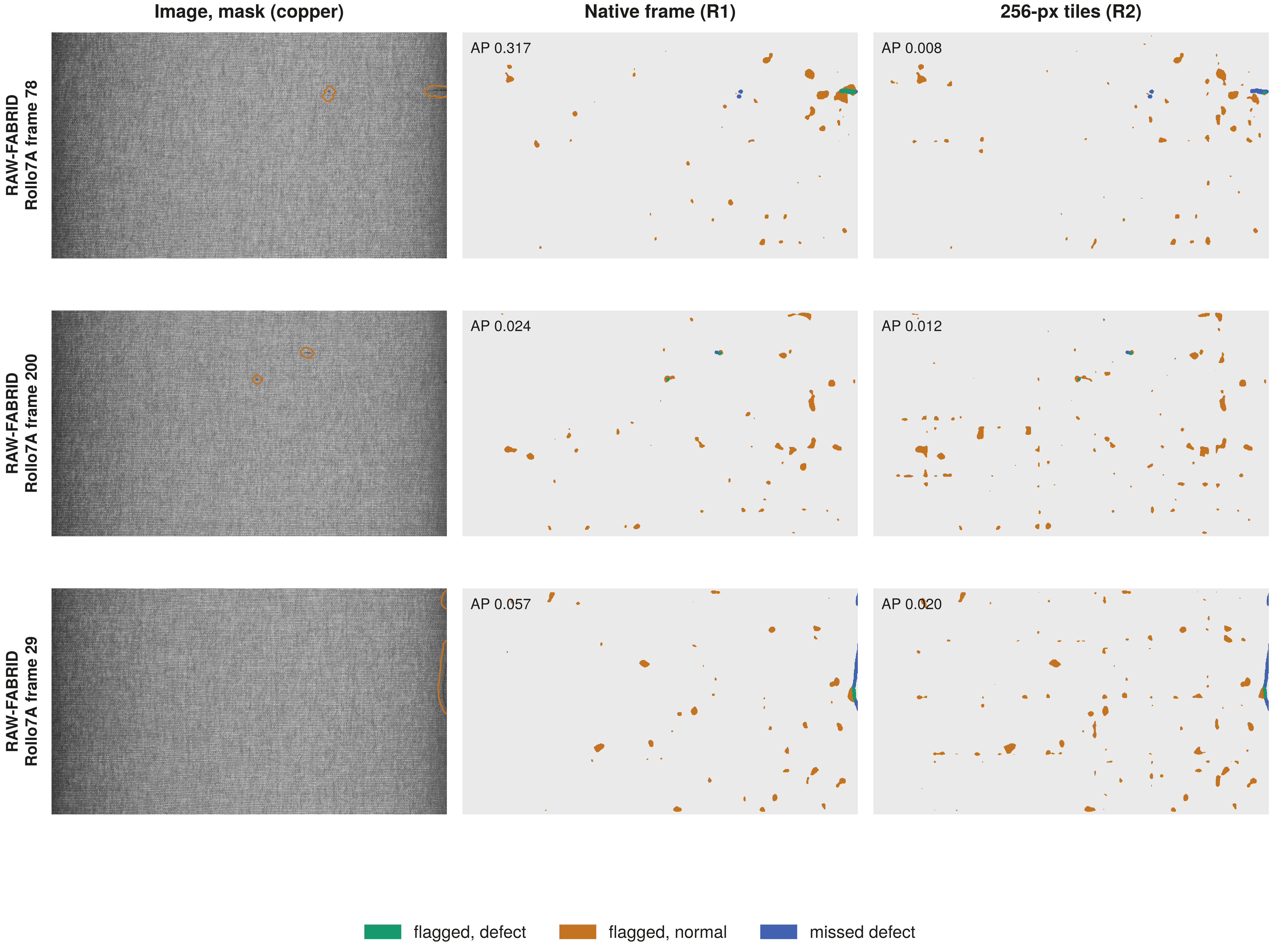}
\caption{The three RAW-FABRID frames
with the lowest tiled AP (all Rollo7A;
rule fixed before drawing). Pixels above
each image's R1 99th-percentile score
are coloured as true positive, false
positive or missed defect, for R1 and
R2.}
\end{figure}

\textbf{Checks before trusting a
number.} Table S11 lists checks for
anyone building or evaluating a
whole-roll inspection system, following
the rules of main-text Section 7.1.

{\footnotesize\begin{longtable}[]{@{}>{\raggedright\arraybackslash}p{\dimexpr(\linewidth-8\tabcolsep)/4\relax}>{\raggedright\arraybackslash}p{\dimexpr(\linewidth-8\tabcolsep)/4\relax}>{\raggedright\arraybackslash}p{\dimexpr(\linewidth-8\tabcolsep)/4\relax}>{\raggedright\arraybackslash}p{\dimexpr(\linewidth-8\tabcolsep)/4\relax}@{}}
\toprule
\begin{minipage}[b]{0.22\columnwidth}\raggedright
\#\strut
\end{minipage} &
\begin{minipage}[b]{0.22\columnwidth}\raggedright
Check\strut
\end{minipage} &
\begin{minipage}[b]{0.22\columnwidth}\raggedright
Evidence here\strut
\end{minipage} &
\begin{minipage}[b]{0.22\columnwidth}\raggedright
Cost\strut
\end{minipage}\tabularnewline
\midrule
\endhead
\begin{minipage}[t]{0.22\columnwidth}\raggedright
1\strut
\end{minipage} &
\begin{minipage}[t]{0.22\columnwidth}\raggedright
Audit window coverage against the masks
before training\strut
\end{minipage} &
\begin{minipage}[t]{0.22\columnwidth}\raggedright
7.39\% of RAW-FABRID defect pixels were
never inside a released crop\strut
\end{minipage} &
\begin{minipage}[t]{0.22\columnwidth}\raggedright
seconds; labels only\strut
\end{minipage}\tabularnewline
\begin{minipage}[t]{0.22\columnwidth}\raggedright
2\strut
\end{minipage} &
\begin{minipage}[t]{0.22\columnwidth}\raggedright
Grade on the whole frame, one score per
native pixel\strut
\end{minipage} &
\begin{minipage}[t]{0.22\columnwidth}\raggedright
observed-area grading raised
released-crop AP by 0.023\strut
\end{minipage} &
\begin{minipage}[t]{0.22\columnwidth}\raggedright
none\strut
\end{minipage}\tabularnewline
\begin{minipage}[t]{0.22\columnwidth}\raggedright
3\strut
\end{minipage} &
\begin{minipage}[t]{0.22\columnwidth}\raggedright
Fit the bank on the same layout used at
inspection\strut
\end{minipage} &
\begin{minipage}[t]{0.22\columnwidth}\raggedright
DINOv2 tiling ``gain'' of 0.207 vanished
with matched banks\strut
\end{minipage} &
\begin{minipage}[t]{0.22\columnwidth}\raggedright
one bank per layout\strut
\end{minipage}\tabularnewline
\begin{minipage}[t]{0.22\columnwidth}\raggedright
4\strut
\end{minipage} &
\begin{minipage}[t]{0.22\columnwidth}\raggedright
If tiling for memory, use the largest
tile that fits\strut
\end{minipage} &
\begin{minipage}[t]{0.22\columnwidth}\raggedright
WRN-50 loss 0.050 → 0.024 → 0.010 at 128
→ 256 → 512 px (fixed bank)\strut
\end{minipage} &
\begin{minipage}[t]{0.22\columnwidth}\raggedright
memory\strut
\end{minipage}\tabularnewline
\begin{minipage}[t]{0.22\columnwidth}\raggedright
5\strut
\end{minipage} &
\begin{minipage}[t]{0.22\columnwidth}\raggedright
Expect the loss at tile edges; consider
overlap\strut
\end{minipage} &
\begin{minipage}[t]{0.22\columnwidth}\raggedright
loss concentrated in frames where an
edge cuts a defect (exploratory); on
OLP, tiling lowered AP on 17 of 21
fabrics\strut
\end{minipage} &
\begin{minipage}[t]{0.22\columnwidth}\raggedright
more tiles per frame\strut
\end{minipage}\tabularnewline
\begin{minipage}[t]{0.22\columnwidth}\raggedright
6\strut
\end{minipage} &
\begin{minipage}[t]{0.22\columnwidth}\raggedright
Do not resize a whole-roll frame with
thin defects to the backbone size\strut
\end{minipage} &
\begin{minipage}[t]{0.22\columnwidth}\raggedright
anomalib default resize lost 0.162 AP
against native tiles on RAW-FABRID
(uncertain on TSFabrics)\strut
\end{minipage} &
\begin{minipage}[t]{0.22\columnwidth}\raggedright
none\strut
\end{minipage}\tabularnewline
\begin{minipage}[t]{0.22\columnwidth}\raggedright
7\strut
\end{minipage} &
\begin{minipage}[t]{0.22\columnwidth}\raggedright
Check defect contrast and scale on your
line\strut
\end{minipage} &
\begin{minipage}[t]{0.22\columnwidth}\raggedright
TSFabrics C2 and C9: native-resolution
WRN-50 failed under both layouts;
coarser scales did better\strut
\end{minipage} &
\begin{minipage}[t]{0.22\columnwidth}\raggedright
labels and images\strut
\end{minipage}\tabularnewline
\begin{minipage}[t]{0.22\columnwidth}\raggedright
8\strut
\end{minipage} &
\begin{minipage}[t]{0.22\columnwidth}\raggedright
Report per-image AP beside pooled
AP\strut
\end{minipage} &
\begin{minipage}[t]{0.22\columnwidth}\raggedright
one AITEX strip held 48\% of all defect
pixels\strut
\end{minipage} &
\begin{minipage}[t]{0.22\columnwidth}\raggedright
none\strut
\end{minipage}\tabularnewline
\bottomrule
\end{longtable}}

\emph{Table S11. Checks for inspection
engineers. Items 5 and 7 rest on
exploratory post hoc analyses.}